\documentclass{article}
\usepackage[letterpaper,textwidth=5.9in,textheight=9.08in,centering,footskip=26pt]{geometry}
\usepackage{times,natbib}
\setcitestyle{authoryear,round,citesep={;},aysep={,},yysep={;}}
\makeatletter
\renewcommand{\section}{\@startsection{section}{1}{\z@}{-2.2ex plus -.5ex minus -.2ex}{1.0ex plus .2ex}{\large\bfseries\raggedright}}
\renewcommand{\subsection}{\@startsection{subsection}{2}{\z@}{-1.8ex plus -.4ex minus -.2ex}{.6ex plus .2ex}{\normalsize\bfseries\raggedright}}
\renewcommand{\subsubsection}{\@startsection{subsubsection}{3}{\z@}{-1.5ex plus -.3ex minus -.2ex}{.5ex plus .1ex}{\normalsize\itshape\raggedright}}
\renewcommand{\paragraph}{\@startsection{paragraph}{4}{\z@}{1.2ex plus .3ex minus .1ex}{-.6em}{\normalsize\bfseries}}
\makeatother
\usepackage[T1]{fontenc}
\usepackage{amsmath,amssymb,amsthm}

\usepackage{graphicx}
\usepackage{booktabs}
\usepackage{array}
\usepackage{tabularx}
\usepackage{longtable}
\usepackage{microtype}
\usepackage{placeins}
\usepackage{needspace}
\usepackage{float}
\usepackage[table]{xcolor}
\definecolor{FigInk}{HTML}{1B2B3A}
\definecolor{FigMuted}{HTML}{56636F}
\definecolor{FigBand}{HTML}{F3F6F9}
\definecolor{FigHead}{HTML}{D9E7FB}
\definecolor{FigGreen}{HTML}{17805E}
\newcommand{\ci}[3]{$#1$\,{\scriptsize\color{FigMuted}[$#2,#3$]}}            
\newcommand{\cis}[3]{$\mathbf{#1}$\,{\scriptsize\color{FigInk}[$#2,#3$]}}      
\newcommand{\thead}{\rowcolor{FigHead}}
\newcommand{\tband}{\rowcolor{FigBand}}
\newcommand{\nicetable}{\vspace{3pt}\color{FigInk}\setlength{\aboverulesep}{0pt}\setlength{\belowrulesep}{0pt}\setlength{\heavyrulewidth}{0.9pt}\setlength{\lightrulewidth}{0.5pt}\renewcommand{\arraystretch}{1.3}}
\usepackage{hyperref}
\usepackage{url}
\definecolor{AcademicLinkBlue}{RGB}{20,82,127}
\providecommand{\doi}[1]{doi: \begingroup\urlstyle{rm}\nolinkurl{#1}\endgroup}
\DeclareRobustCommand{\pdfactualtext}[2]{\mbox{#2}}


\hypersetup{
  pdfauthor={Hongyi Wu},
  bookmarksnumbered=true,
  pdftitle={Beyond Oracle Headroom: Evaluating Context Selection in Tabular Foundation Models},
  colorlinks=true,
  linkcolor=AcademicLinkBlue,
  citecolor=AcademicLinkBlue,
  urlcolor=AcademicLinkBlue,
  pdfborder={0 0 0}
}

\title{Beyond Oracle Headroom: Evaluating Context Selection in Tabular Foundation Models}
\author{Hongyi Wu}
\date{}
\makeatletter
\renewcommand{\maketitle}{%
  \begingroup\centering
  {\fontsize{19}{22}\selectfont\bfseries\color{FigInk}Beyond Oracle Headroom:\par
   \fontsize{16}{19}\selectfont Evaluating Context Selection in Tabular Foundation Models\par}
  \vspace{6pt}
  {\large\@author\par}
  {\small\href{mailto:wu.hong.yi@outlook.com}{\texttt{wu.hong.yi@outlook.com}}\par}
  \endgroup\vspace{7pt}}
\makeatother
\renewenvironment{abstract}{\begin{list}{}{\setlength{\leftmargin}{1.3em}\setlength{\rightmargin}{1.3em}\setlength{\topsep}{0pt}}\item\relax\small
{\centering\normalsize\bfseries Abstract\par}\vspace{4pt}\noindent}{\end{list}\vspace{4pt}}

\begin{document}
\maketitle

\begin{abstract}
How much can a tabular foundation model gain by choosing a different context for each query? On five development datasets, an oracle with access to query labels reduced log loss by 0.318 nats on average by choosing among sixteen contexts, relative to the mean loss of three reference candidates. We tested what selectors could recover without query labels across four TabPFN and TabICL backbones. Before inference, a geometric selector improved on a fixed reference more often than random choice on ten held-out datasets but chose the same rule for 99.22\% of queries. We found no clear gain over applying that rule to every query. A learned router's apparent gain from query-specific features did not replicate on twelve further datasets. After inference, selecting the most central prediction reduced mean loss relative to a single-context baseline, yet increased loss on 54.71\% of queries in a supplementary analysis. Selection by centrality and averaging the same predictions were equivalent within prespecified margins in classification at 3,072, 16,384, and 65,536 support rows ($\pm0.01$ nats) and in regression at 1,024, 4,096, and 16,384 rows (2\% of the mean continuous ranked probability score for averaging). In a post hoc comparison, a learned selector that beat the average of a mixed bank on three backbones showed no clear advantage over averaging just its eight stratified random contexts. With complete support rows and synthetically masked queries, retaining only features observed for each query reduced log loss by 0.051 nats relative to full support. On thirteen naturally incomplete datasets, simpler methods met the non-inferiority criterion on both backbones tested.
\end{abstract}

\section{Introduction}\label{sec:introduction}
A tabular foundation model (TFM) predicts a query from a set of labeled examples supplied as context \citep{hollmann2025accurate,qu2025tabicl}. Which examples should it see? Retrieval, localization, distribution matching, and context optimization offer different answers \citep{thomas2024localpfn,koshil2024towards,heredge2026crumb,feuer2024tunetables,chen2026vipcop}. On our development data, an oracle that sees the correct label and chooses the best of sixteen contexts for each query would reduce log loss by about 0.32 nats on average. Doubling the number of candidates in a separate study increased this hindsight gain further, yet we found no corresponding improvement for the policies we tested.

Why might a larger opportunity fail to improve predictions? Suppose a selector almost always retrieves a class-balanced set of nearest neighbors. It can beat random choice even if it never learns which queries would benefit from a different rule. The neighbors already vary with the query. To measure the value of switching rules, we must compare the selector with applying the same strong rule to every query.

The comparison changes once the model has made a prediction for each candidate context. We can now average those predictions at little additional cost. A selector that beats a method using one context may owe its advantage to the extra predictions. Comparing selection with averaging the very same predictions isolates the choice of how to use them. Even then, a lower mean loss leaves open how often individual predictions get worse.

We study these comparisons across four TabPFN and TabICL backbones. On ten held-out datasets, one geometric selector chose class-balanced nearest neighbors for 99.22\% of queries. Its advantage over random choice did not translate into a clear gain over that rule. Adding query-specific features to a learned router also yielded no established gain in a targeted test on twelve further datasets. After inference, selecting the most central prediction and averaging the candidate predictions were equivalent within prespecified margins at larger classification budgets and across the regression budgets we tested.

The comparison with methods that use the entire labeled pool depends on scale. At 1,024 and 2,048 rows, full support outperformed tuned gradient-boosted trees on the same classification data. At 1,024 rows, none of the tested selection policies established such an advantage. At 16,384 rows and above, the comparison between full support and trees varied across datasets and backbones.

These findings raise a more specific question. What information about a query can guide a useful change to its context? When a query has missing features, we know which columns it can use. With complete support rows and synthetically masked queries, adapting the columns to each query reduced log loss by 0.051 nats relative to full support. The benefit did not extend to the primary test on naturally incomplete tables, where simpler methods met the non-inferiority criterion.

Our analysis builds on the distinction between the best possible choice in hindsight and the performance of an algorithm selector \citep{kerschke2019automated}. For TFMs, a single rule can adapt to each query, and multiple contexts can be combined. Both possibilities change how much of the observed improvement we can attribute to selection.

\section{What Can a Selector Gain at Prediction Time?}\label{sec:problem}
A candidate bank is the set of contexts compared for a query. An oracle uses the query outcome to choose the candidate with the lowest realized loss. The Oracle gap is therefore a description of realized losses, not an estimate of what a selector can achieve. It can arise because one rule is generally stronger, because the best rule differs across queries, or because repeated inference would rank candidates differently. These sources call for different evidence.

\begin{figure}[t]\centering
\includegraphics[page=1,trim=0 146bp 0 0,clip,width=\textwidth]{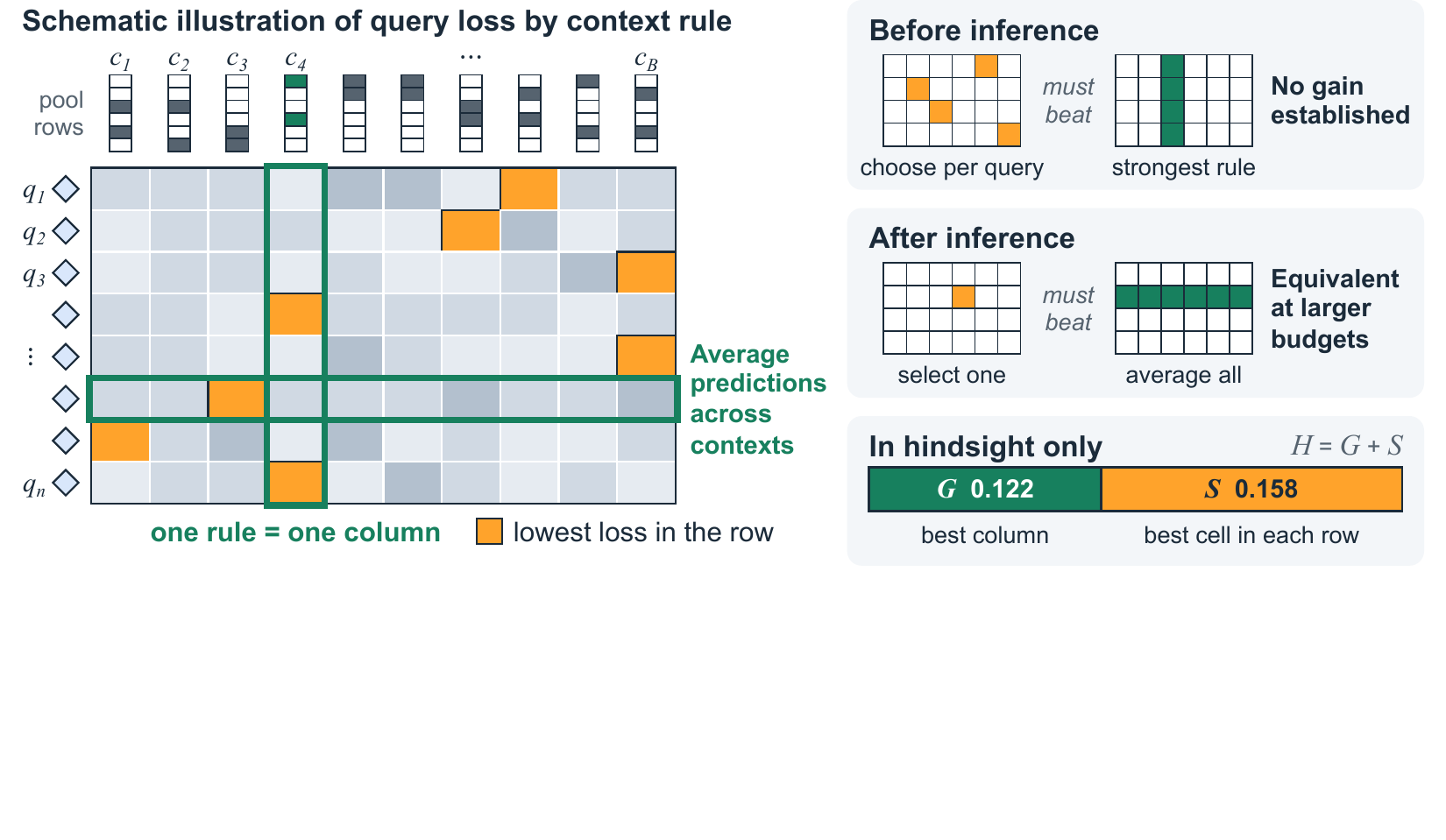}
\caption{Each row represents one query and each column a context construction rule. The oracle uses the label to identify the lowest loss in each row (amber). Before inference, a selector competes with a fixed rule (one column). After inference, it competes with the average of the row's \emph{predictions}. Averaging the losses would instead give the expected loss of random selection. The oracle gap $H$ relative to the mean loss of three reference candidates splits into $G$, moving to the best column, and $S$, switching cells per query (values: TabPFN, development data; Appendix~\ref{app:headroom-decomposition}). A fixed rule may still build a different context for each query.}\label{fig:reconstruction-1}
\end{figure}

The evidence also depends on what is known when the choice is made (Figure~\ref{fig:reconstruction-1}). Before TFM inference, a selector sees the query, the labeled support, and source-side information. Its natural competitor is the strongest single rule applied to all queries; beating random choice is not enough, because a fixed rule may already build query-dependent contexts. After bank inference, all candidate predictions are available, so the competitor becomes their average. Full support is a further alternative whenever the larger context fits the budget. A context constructed per query from its rows or its features must likewise beat the strongest alternative using the same information.

For query loss $L$, the paired gain of method $m$ over comparator $r$ is $g_{m:r}=L_r-L_m$, and its harm is $h_{m:r}=-g_{m:r}$. A positive mean gain is compatible with harm on many individual queries, so we report both.

\section{Experimental Design}\label{sec:design}
\subsection{Models, data, and context budgets}
The original evaluations use fixed TabPFN v2 and TabICL v1 without fine-tuning \citep{hollmann2025accurate,qu2025tabicl}. Each unit separates source-fit, labeled-support, and query partitions, and all methods share its split, classes, and query order. The original formal test uses $B=16$ candidate contexts of $K=64$ support rows drawn from a pool of 128. Prespecified checks with 4, 8, and 32 candidates use nested prefixes of one ordering. Full support places the entire pool in one context. Datasets, construction rules, and seeds are listed in Appendix~\ref{app:dataset-design}.

Later experiments add TabPFN-3.5 and TabICLv2 \citep{jager2026tabpfn35,qu2026tabiclv2}, ten additional CC18 datasets, three high-dimensional datasets, and support pools of 1,024--3,072 rows (Appendix~\ref{app:revision}); pools of 16,384 to 262,144 rows with tuned gradient-boosted trees as a non-TFM competitor (Section~\ref{sec:scale}); a regression study on 26 datasets of the OpenML-CTR23 suite \citep{fischer2023openmlctr23} (Section~\ref{sec:scale}); and a confirmation of the feature-dimension study on 23 further datasets, 13 of them with native missing values (Section~\ref{sec:feature-dimension}). Each later experiment was specified before its own runs but after earlier results were known. The primary larger-budget comparison uses the first seed on 13 datasets and pairs 1,024/$K256$ with 3,072/$K512$, changing two budget factors at once; fixed-pool and fixed-$K$ pairs are reported separately.

\subsection{Methods and the information available when choosing}\label{sec:design-methods}
Pre-inference policies use the current query, labeled support, source-side information, and permitted geometry, never the query outcome. P1 favors proximity; P2 minimizes the worst query-to-nearest-support distance across source classes; P3 follows P2 or falls back to the development-selected reference. Each evaluates only the context it chooses. The development data favored standardized nearest neighbors for TabPFN and a particular random subset rule for TabICL (Appendix~\ref{app:k64-sensitivity}). We also apply class-balanced nearest neighbors (CBKNN) to every query to test whether P2 improves on the rule it chooses most often.

For classification, once bank predictions $p_1,\ldots,p_B$ exist, predictive centrality (PC) selects the candidate closest to the others,
\[
\pi^{\rm PC}=\arg\min_i\frac{1}{B-1}\sum_{j\ne i}\operatorname{JS}(p_i,p_j),
\]
breaking ties by the lower index. Averaging combines the probability vectors before computing loss. The expected loss of choosing uniformly at random is the mean of the individual losses. For regression, we compare distributions using the 1-Wasserstein distance and average them as an equal-weight mixture (Appendix~\ref{app:regression}). CRUMB, the development-selected one-context comparator, builds a single context from an unlabeled query batch \citep{heredge2026crumb}, so it differs from single-query policies in both information and action (Appendix~\ref{app:comparator-definitions}).

Learned comparisons keep the same information boundary: the two routers of Section~\ref{sec:router} see no candidate predictions, and a separate post-bank learner uses them. Equal estimator counts do not imply equal cost.

\subsection{Evaluation chronology and uncertainty}
We used separate data for development, the early null-model checks, exploratory evaluation, and the prespecified reserve (Appendix~\ref{app:fixed-reference-utility}). PC was specified after an exploratory pilot and then evaluated on 18 disjoint CC18 replication datasets \citep{bischl2021openml} and 12 formal-test datasets \citep{erickson2025tabarena}, each with three seeds and 256 queries per unit. Formal methods and comparisons were fixed before outcomes were examined, and predictions and selections were saved before query labels were accessed. Queries in these tests have 15\% of their predictor cells masked completely at random (MCAR15) and imputed from source-fit statistics; the support is not masked.

For a further holdout of ten datasets, we specified the datasets, policies, references, candidates, and two seeds before evaluating outcomes. Its conversion comparison was planned in advance; utility aggregation and bootstrap were specified after inference began and remain supplementary. The learned router's ten-dataset test excludes those datasets from fitting, although their earlier fixed-policy outcomes were known. A later targeted test uses twelve datasets excluded from router fitting (Appendix~\ref{app:router-transfer}).

Classification negative log-likelihood (NLL) uses natural logarithms with probabilities clipped at $10^{-12}$. Methods are compared on matched queries and seeds. In the formal test, paired gains are averaged over seeds within each dataset and then equally over datasets, and 95\% intervals use 10,000 paired dataset-cluster bootstrap draws. Equivalence claims use a prespecified margin and require the 90\% interval to lie inside it; otherwise, an interval that crosses zero establishes neither a direction nor equivalence. Appendix~\ref{app:estimands} gives the headroom references, conversion denominators, historical weighting, and harm estimators.

\section{How Much of the Oracle Gap Requires Switching Rules?}\label{sec:oracle-structure}
On five development datasets, the best of sixteen candidates for each query lowers NLL by 0.318 on average relative to the mean loss of three reference candidates (descriptive 95\% interval [0.200, 0.433]). This estimate weights the 90 development records equally. Candidate losses are correlated, with a mean absolute correlation of about 0.62 and an effective diversity of about 2.3. In a separate four-dataset study, doubling the bank to thirty-two candidates adds 0.019--0.031 NLL of headroom with no corresponding gain for the tested policies (Appendix~\ref{app:raw-oracle-bank-expansion}).

The headroom splits exactly as $H=G+S$, where $G$ is the advantage of the best fixed rule in hindsight over the reference and $S$ is the further gain from switching rules per query. With equal weights for datasets, the mean values of $(H,G,S)$ are $(0.279823,0.121918,0.157905)$ for TabPFN and $(0.346569,0.165215,0.181354)$ for TabICL, with the balance varying by dataset (Appendix~\ref{app:headroom-decomposition}). The part $G$ requires no per-query switching, although identifying a strong fixed rule before deployment is a separate challenge. Only $S$ calls for per-query choice, and $S$ is measured on realized losses, so some of it may not survive a repeated run. The open question is whether information available before inference can guide switching well enough to beat a strong fixed rule.

\section{Can a Selector Identify When to Switch Before Inference?}\label{sec:identifiability}
\subsection{Rule preference and query-specific choice}
\begin{figure}[!htb]\centering
\includegraphics[page=2,trim=0 224bp 0 0,clip,width=\textwidth]{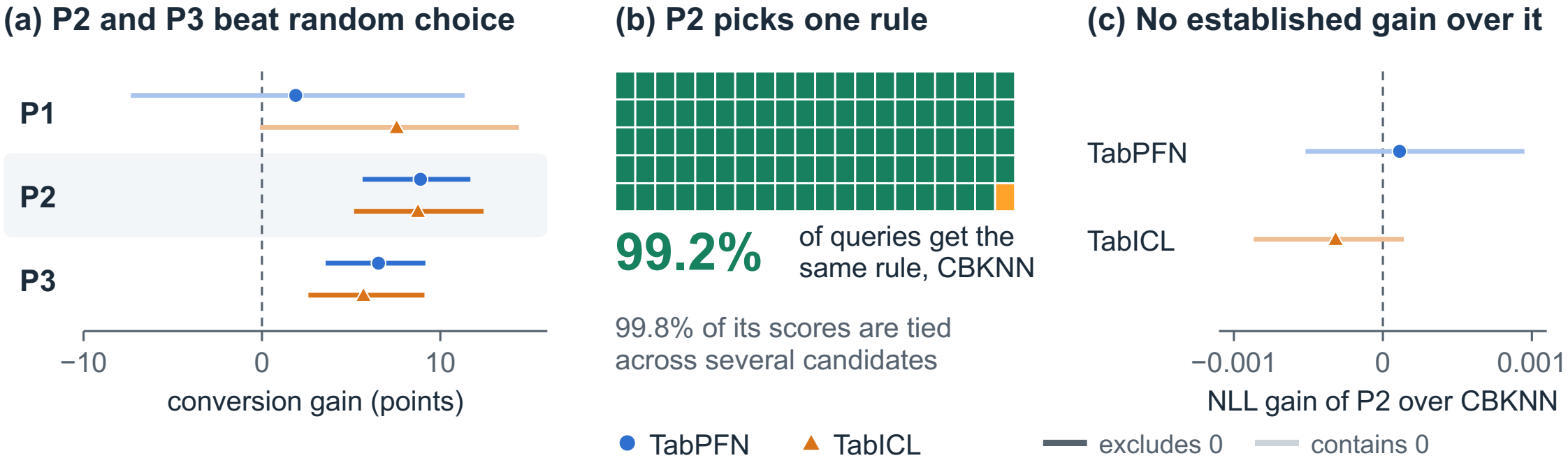}
\caption{The geometric policies on ten fresh-holdout datasets. P2 and P3 convert opportunity more often than random choice (a), but P2 gives 5,080 of 5,120 queries the same rule (b; one square is 1\%), and no NLL gain over using that rule for every query is established (c). Pointwise 95\% dataset-bootstrap intervals; pale bars contain zero.}\label{fig:reconstruction-2}
\end{figure}

Consider queries for which at least one candidate beats the development-selected reference. How often does the policy pick such a candidate? On ten prospectively selected holdout datasets, the geometric policy P2 succeeds more often than uniform random choice on both original backbones. Both intervals for this difference in conversion rates lie above zero (Figure~\ref{fig:reconstruction-2}). But it chooses the same rule, class-balanced nearest neighbors (CBKNN), on 99.22\% of queries. Against simply applying CBKNN to every query, P2 gains $+0.0001$ [$-0.0005,+0.0010$] NLL on TabPFN and $-0.0003$ [$-0.0009,+0.0001$] on TabICL (Appendix~\ref{app:fixed-rule-ties}). CBKNN still builds a different context for each query, so what remains unsupported is the value of assigning queries \emph{across} rules, not of query conditioning within a rule.

Two controls support this reading. Keeping each rule's selection frequency but breaking the link between queries and rules leaves the NLL comparison unresolved in three of four cases and negative in the fourth. The policy's score is tied across candidates on 99.80\% of queries, so its advantage over random choice is largely driven by tie-breaking, a built-in rule preference (Appendices~\ref{app:rule-identity-controls}--\ref{app:fixed-rule-ties}).

\subsection{Can a learned router recover a query-specific increment?}\label{sec:router}
Perhaps the geometric score was simply too weak. We therefore trained two routers on the same development datasets, neither of which sees TFM predictions: an identity-only router (M1) that knows only which candidate it is scoring and basic dataset descriptors, and a query-conditioned router (M2) that additionally sees query--candidate geometry. The difference between them isolates the value of query-specific information. On ten datasets excluded from fitting, M2 beats fixed CBKNN on two backbones, but it beats M1 only on TabICL v1, by $+0.0115$ [$+0.0003,+0.0239$] pointwise (Appendix Table~\ref{tab:router-main}); the signal does not survive a four-backbone multiplicity sensitivity analysis (Appendix~\ref{app:router-fixed-rule}).

A single favorable interval among four invites a repetition. With training data, features, hyperparameters, and decision rules unchanged and fixed before scoring, we evaluated twelve further datasets excluded from fitting. The TabICL v1 increment became $-0.0041$ [$-0.0160,+0.0079$], with two datasets favoring M2 and ten favoring M1. The router did act on query information, since M2 and M1 chose different candidates on 84.77\% of queries, but no gain from doing so was established (Appendix Figure~\ref{fig:router-transfer}). Three of the twelve datasets share source families with earlier project studies (Appendix~\ref{app:router-transfer}).

The router changed its choices without a clear improvement in loss. Would seeing the predictions themselves help it identify a better candidate? Those same predictions also give us a stronger alternative to selection.

\section{Once Predictions Exist, Does Selecting Beat Averaging?}\label{sec:utility-safety}
\subsection{Selection versus the same bank's average}
\begin{figure}[!htbp]\centering
\includegraphics[page=3,trim=0 210bp 0 0,clip,width=\textwidth]{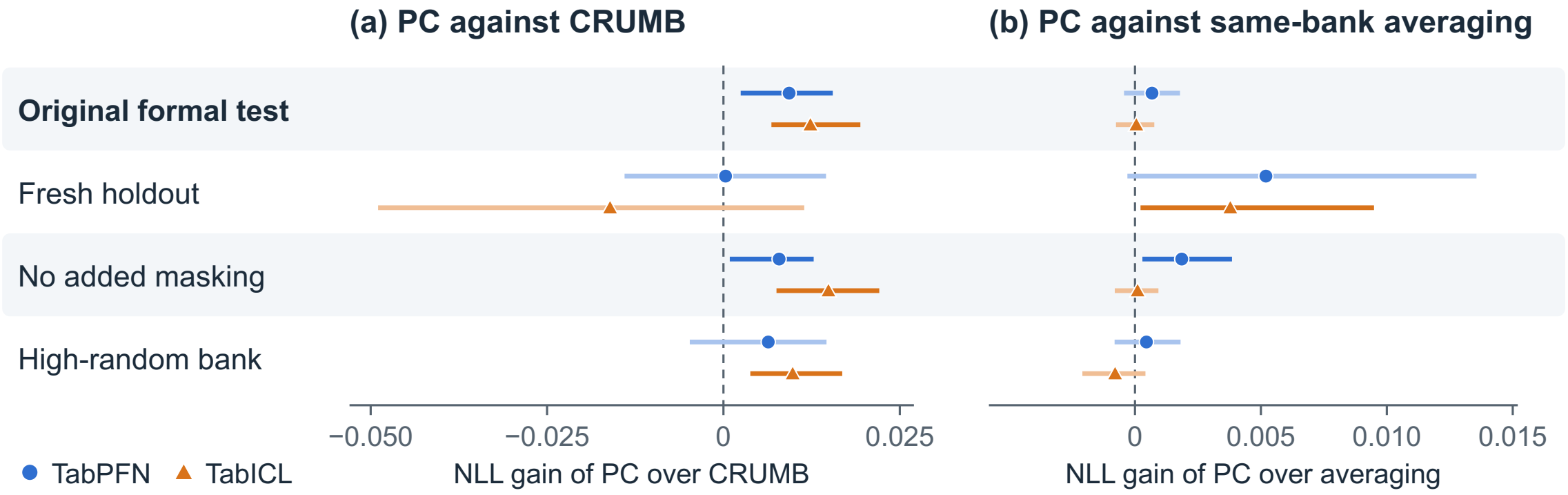}
\caption{PC often beats CRUMB (a) but rarely the average of the same sixteen predictions (b, finer scale). Bars are 95\% intervals; pale bars contain zero. The original formal test retains its specified analysis; the other rows use pointwise dataset-bootstrap intervals.}\label{fig:reconstruction-3}
\end{figure}

In the original twelve-dataset formal test, predictive centrality (PC; Section~\ref{sec:design-methods}) clearly beats CRUMB, which builds one context for a batch of queries: $+0.009$ and $+0.012$ NLL for TabPFN and TabICL ($+0.011$ [$+0.006,+0.016$] pooled). Once all sixteen predictions are available, the comparison changes. PC has no clear advantage over averaging them. Its gain is $+0.0007$ and $+0.0001$ ($+0.0004$ [$-0.0003,+0.0011$] pooled; Figure~\ref{fig:reconstruction-3}). 

The pattern recurs elsewhere. On an eighteen-dataset replication PC's gain over averaging is $-0.0002$; on the fresh holdout its advantage over CRUMB is not reproduced and only TabICL shows a positive interval against averaging; and the two newer backbones show similarly small increments (Appendices~\ref{app:predictive-centrality-design} and~\ref{app:revision}). 

Can a learned selector do better? Across 35 datasets, a selector trained on candidate predictions closes 8--15\% of the gap from the development reference to the oracle, yet shows no clear gain over averaging on any backbone. A positive control illustrates the limits of this finding. On 22 datasets, we constructed eight contexts around cluster centers and eight by stratified random sampling. A learned selector using both predictions and distances to the centers outperformed averaging \emph{within this bank} on three of four backbones in descriptive comparisons with pointwise 95\% intervals. Choosing the nearest center alone showed no such advantage (Appendix~\ref{app:postbank}).

How strong is the average of these sixteen predictions? In a post hoc comparison, simply averaging the eight stratified random contexts reduced NLL by 0.048--0.055 relative to averaging all sixteen. Against this smaller average, the learned selector showed no clear gain on any backbone and was worse on TabICLv2. Reassigning the distances across queries also left the benefit of correctly matched distances unresolved (Appendix~\ref{app:distance-ablation}).

\subsection{Does the picture change with larger budgets and stronger rules?}
With 3,072 support rows and contexts of 512 rows on thirteen datasets (first seed; Table~\ref{tab:large-budget-main}), PC and averaging are equivalent within the prespecified $\pm0.01$ NLL margin on all four backbones (differences 0.0014--0.0030). Averaging is itself hard to distinguish from one strong rule: against the class-balanced context with 64 estimators it is better only on TabICLv2 ($+0.029$ [$+0.005,+0.056$]), short of the three backbones we had required. Placing all 3,072 rows in one context improves on averaging on three backbones, not on TabICLv2; this compares resource uses rather than selection rules, and Section~\ref{sec:scale} shows it does not persist at larger pools. We again find no clear gain for P2 over CBKNN (Appendix~\ref{app:large-budget}).

\begin{table}[!htbp]\centering\small
\caption{Stronger alternatives at pool 3,072/$K512$: the complete primary set of thirteen datasets, first seed. Positive gains favor the first method; intervals are pointwise 95\%, and bold means exclude zero. CB64 uses the class-balanced context with 64 estimators; full support uses all 3,072 rows with four estimators. Equal estimator counts do not imply equal measured compute.}\label{tab:large-budget-main}
\nicetable\begin{tabular}{@{\hspace{5pt}}l@{\hspace{9pt}}c@{\hspace{9pt}}c@{\hspace{9pt}}c@{\hspace{5pt}}}\toprule
\thead\textbf{Backbone} & \textbf{PC $-$ average} & \textbf{Average $-$ CB64} & \textbf{Full $-$ average}\\\midrule
TabPFN v2 & \cis{+0.0030}{+0.0005}{+0.0063} & \ci{+0.0058}{-0.0210}{+0.0312} & \cis{+0.0136}{+0.0026}{+0.0299}\\
\tband TabPFN-3.5 & \ci{+0.0022}{-0.0012}{+0.0059} & \ci{+0.0060}{-0.0123}{+0.0255} & \cis{+0.0166}{+0.0009}{+0.0411}\\
TabICL v1 & \ci{+0.0014}{-0.0013}{+0.0040} & \ci{+0.0132}{-0.0136}{+0.0402} & \cis{+0.0182}{+0.0050}{+0.0347}\\
\tband TabICLv2 & \ci{+0.0021}{-0.0017}{+0.0062} & \cis{+0.0293}{+0.0052}{+0.0557} & \ci{+0.0041}{-0.0099}{+0.0232}\\
\bottomrule\end{tabular}
\end{table}

\subsection{How often does a lower mean loss come at a cost to individual queries?}
A supplementary analysis of the original formal test shows that PC reduced mean NLL relative to CRUMB while increasing loss on 54.71\% of queries. Relative to averaging, PC increased loss on 28.61\% of queries. These descriptive rates pool matched observations across both backbones. The fresh holdout shows similar rates (Appendix~\ref{app:reliability}). 

Can a selector anticipate which queries will fare worse? A conservative router that follows M2 only when its predicted gain is large does reduce harm on all four backbones (from 51.1\% to 9.7\% on TabICL v1), but on that backbone it is worse than falling back at random at the same rate ($-0.0024$ [$-0.0040,-0.0008$]), and it passes this test on only one backbone. Switching less often reduces exposure; it does not show knowledge of which queries are at risk (Appendix~\ref{app:conservative-router}). 

In the original implementation, generating the sixteen predictions for either selection or averaging required about 100 times as many model calls as CRUMB, which could batch queries sharing a context (Appendix~\ref{app:compute}).

If generating more predictions is expensive, a practical alternative is to spend the same labeled data on one larger context. How does that trade-off change as the support pool grows?

\section{How Do Pool Size and Prediction Task Affect the Comparison?}\label{sec:scale}
\begin{figure}[!htbp]\centering
\includegraphics[page=4,trim=0 142bp 0 0,clip,width=\textwidth]{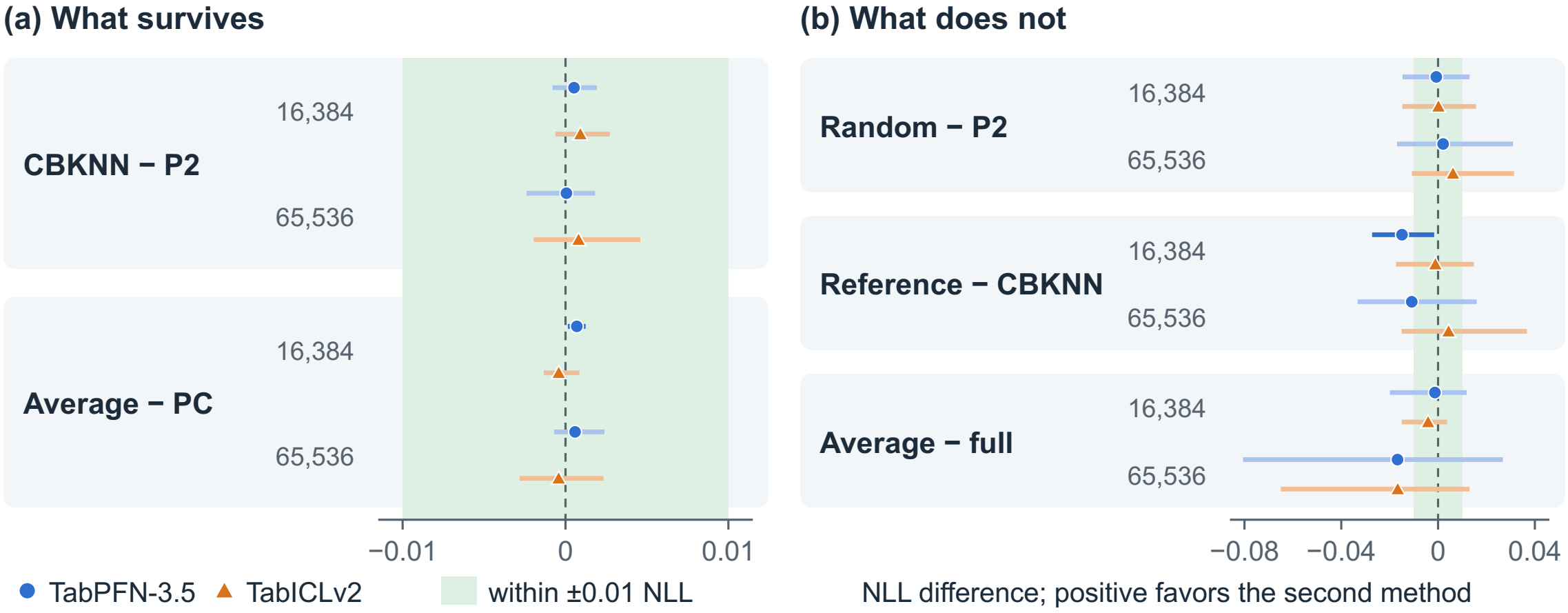}
\caption{The paper's diagnostics at pools of 16,384 rows (11 datasets) and 65,536 rows (5 datasets). The horizontal scale of (a) is about seven times finer than that of (b). Bars are pointwise 95\% dataset-bootstrap intervals; pale bars contain zero. Values are in Table~\ref{tab:scale-main}.}\label{fig:scale}
\end{figure}

\begin{figure}[!htbp]\centering
\includegraphics[page=5,trim=0 162bp 0 0,clip,width=\textwidth]{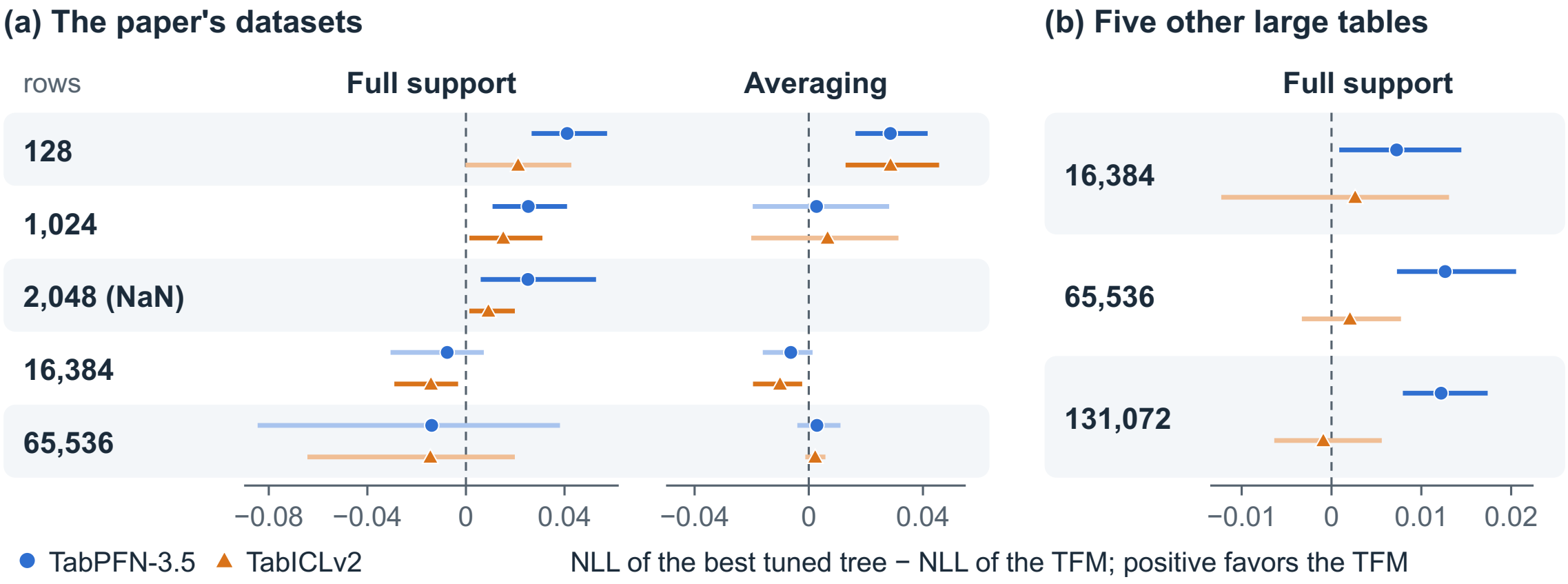}
\caption{The best of three tuned tree learners against TFMs on the same labeled rows and queries. Dataset coverage varies across pool sizes in (a), where NaN denotes native missingness. Panel (b) uses the same five datasets and queries at each size. The 131,072-row comparison is post hoc and descriptive. Pale 95\% intervals contain zero. Values are in Tables~\ref{tab:scale-main} and~\ref{tab:scale-r24}.}\label{fig:trees}
\end{figure}

The pools of 128--3,072 rows used so far could favor TFMs and handicap selection. Two later classification studies, each specified before its own runs, test this (Appendix~\ref{app:scale}), and a third study repeats the main comparisons on regression (Appendix~\ref{app:regression}). The first repeats the diagnostics of Sections~\ref{sec:oracle-structure}--\ref{sec:utility-safety} with support pools of 16,384 rows (eleven datasets) and 65,536 rows (five datasets), keeping each unit's source, queries, and preprocessing and extending only the pool; contexts have $K=1{,}024$ rows. The second fits LightGBM, XGBoost, and CatBoost \citep{ke2017lightgbm,chen2016xgboost,prokhorenkova2018catboost}, each tuned over 30 random configurations by cross-validated log loss on the training rows, on the same support rows as the TFMs and evaluates them on the same queries. The pools range from 128 to 262,144 rows. Figures~\ref{fig:scale} and~\ref{fig:trees} summarize them.

\paragraph{Selection at larger pool sizes.} Two conclusions hold at both pools on both backbones. We find no clear gain for P2 over fixed CBKNN (all intervals within $\pm0.005$), and PC is equivalent to same-bank averaging within the $\pm0.01$ margin, although on TabPFN-3.5 at 16,384 rows it is ahead by a small but statistically detectable $0.0007$ NLL. The Oracle gap also remains large, 0.145--0.210 NLL relative to the reference, and the deployable arms recover at most about 12\% of it.

\paragraph{Random choice and full support.} At both large pools, all four intervals for the mean NLL gain of P2 over random choice contain zero. This comparison uses all queries, whereas Section~\ref{sec:identifiability} reports conversion conditional on an opportunity. Fixing CBKNN is not established to beat the reference policy, and on TabPFN-3.5 at 16,384 rows it is worse ($-0.015$ [$-0.027,-0.002$]). Full support is no longer established to beat averaging. In a post hoc, descriptive reading by dataset, it is better in 20 of the 32 dataset cells but much worse on one dataset (customer satisfaction in airlines), where its loss grows from 16,384 to 65,536 rows (Appendix~\ref{app:scale}).

\paragraph{Tuned trees.} With 128 support rows, both PC and averaging beat the best tuned tree on both backbones. Full support and P2 also beat it on TabPFN-3.5. Since averaging alone beat the tree, this advantage cannot be attributed to selecting one prediction.

At 1,024 rows, only full support clearly beat the tree on the 22 datasets. Neither averaging nor PC differed clearly from the tree on either backbone. P2 and the reference showed no clear difference on TabPFN-3.5 and performed worse than the tree on TabICLv2. On thirteen naturally incomplete tables with 2,048 rows, full support beat the best tree on both backbones.

At larger sizes the comparison depends on the datasets and backbone. On the eleven datasets at 16,384 rows and the five at 65,536 rows, no TFM method established an advantage over the best tree. At 16,384 rows the tree beat full support and averaging on TabICLv2 ($-0.014$ and $-0.010$) and P2 and CBKNN on both backbones. On five other large tables, full support beat the tree at 16,384 and 65,536 rows on TabPFN-3.5 ($+0.007$ and $+0.013$), with no clear advantage on TabICLv2.

\paragraph{Above 100,000 rows.} The same five tables allow a post hoc, descriptive comparison at 131,072 rows. TabPFN-3.5's full support is still ahead of the best tuned tree ($+0.012$ [$+0.008,+0.017$]; 5 of 5 tables) and of retrieving the 1,024 nearest rows for each query ($+0.010$ [$+0.003,+0.015$]; 4 of 5). For TabICLv2, neither difference is established ($-0.0009$ [$-0.0064,+0.0056$] and $-0.0003$ [$-0.0090,+0.0095$]). Doubling the pool from 65,536 rows did not change full support by an established amount on either backbone ($+0.0037$ [$-0.0001,+0.0091$] and $+0.0012$ [$-0.0015,+0.0051$]; Appendix~\ref{app:scale}).

\paragraph{Regression.} The regression study, specified before its data were downloaded, uses 26, 20, and 12 datasets of OpenML-CTR23 \citep{fischer2023openmlctr23} at pools of 1,024, 4,096, and 16,384 rows, with TabPFN-3.5 and TabICLv2. Loss is the continuous ranked probability score (CRPS) in units of the target's standard deviation. In all six combinations of backbone and pool size, PC is equivalent to averaging the same 16-context bank within 2\% of the mean CRPS of averaging. Unlike on the large classification pools, full support is ahead of averaging in all six cells, by 0.005--0.013. Retrieving the 1,024 nearest rows for each query, tested at the two larger pools, is never established ahead of full support: it is behind on TabPFN-3.5 at 16,384 rows ($+0.003$ [$+0.001,+0.005$]), and the other three differences are not established. The hindsight gap stays large, at 0.041--0.071 CRPS (31--41\% of the reference's loss). Only 4--9\% of it comes from a better fixed rule, and neither averaging nor PC recovers any of it. We did not test models trained with retrieval, such as TabDPT \citep{ma2025tabdpt}.

\paragraph{Cost and context size.} Relative costs depend on pool size and the number of queries sharing a pool. Full support reads the whole pool once and then serves every query; retrieval reads only 1,024 rows, but once per query. In the regression study at 16,384 rows, one full-support pass for 200 queries took 8.2 seconds on TabPFN-3.5 and 3.5 on TabICLv2, against about 0.7 seconds for each retrieved query, so full support becomes cheaper after roughly a dozen and five queries, respectively. In the separate classification comparison at 131,072 rows, retrieval is cheaper even for 200 queries: with TabPFN-3.5 it took 1--3 minutes per table, and full support 35--37. The 16-context bank that selection and averaging both need took about 4--5 seconds per regression query. These are wall times on shared cards, so only large differences are meaningful.

\FloatBarrier
\section{When Do a Query's Observed Features Help?}\label{sec:feature-dimension}
So far, we have adapted the context by choosing rows. Under MCAR15, we also know which features of the query were masked. The model receives imputed values as though they were observed, while the support rows receive no additional masking. Could changing the columns of the context prevent the model from relying on these imputed values?

\paragraph{Construction.} For a query with masked features $M_q$, the In-Context Reduced Model (ICRM) sets the support columns in $M_q$ to the imputation constant the query carries, so the context conveys only the features the query observes; queries with the same mask share one forward pass. In TabPFN this is reduced-feature inference \citep{saartsechansky2007handling} carried out in context (Appendix~\ref{app:icrm}).

\paragraph{Complete support and masked queries.} On eleven datasets at pool 1,024, ICRM improves on full support on all four backbones, by 0.048--0.056 NLL ($+0.051$ [$+0.018,+0.096$] over the seven model--seed runs), and recovers 80--84\% of the loss caused by masking. On TabPFN v2 and TabICL v1, masking support columns according to \emph{another} query used the same number of forward passes as ICRM but performed worse than full support ($-0.014$ [$-0.027,-0.007$]). ICRM outperformed this mismatched control by $+0.063$ [$+0.024,+0.117$] NLL. Across the four backbones, ICRM took 16--55 times as much GPU time as full support.

\begin{table}[!htbp]\centering\small
\caption{Where the feature-dimension construction (ICRM) helps: NLL of the control minus NLL of ICRM (positive favors ICRM), dataset-equal means with pointwise 95\% dataset-bootstrap intervals; bold excludes zero. The first row uses the original study. Later rows use new datasets, with nine of ten available for MAR. Native NaN denotes the model's own handling of missing values. The last row uses a larger support within ICRM's time budget. For matched ensembles, the target was at least 0.75 of ICRM's GPU time. Of 208 controls, 26 fell short at the ensemble limit and were retained (Appendix~\ref{app:icrm-confirm}).}\label{tab:icrm-scope}
\setlength{\tabcolsep}{2.8pt}\footnotesize
\nicetable\begin{tabular*}{\textwidth}{@{\extracolsep{\fill}}llcc@{}}\toprule
\thead\textbf{Setting (datasets)} & \textbf{Control} & \textbf{TabPFN-3.5} & \textbf{TabICLv2}\\\midrule
\tband\multicolumn{4}{l}{\textbf{\color{FigGreen}Complete support}}\\
Queries only, MCAR15 (11) & Full, imputed & \cis{+0.056}{+0.018}{+0.112} & \cis{+0.052}{+0.021}{+0.092}\\
Queries only, MCAR 5--30\%, MAR, MNAR (10) & Native NaN, matched & $+0.010$ to $+0.039$ & --\\
\quad MNAR 15\% only & Native NaN, matched & \cis{+0.019}{+0.004}{+0.035} & --\\
\tband\multicolumn{4}{l}{\textbf{\color{FigGreen}Support with missing values}}\\
Support and queries, MCAR15 (10) & Native NaN, matched & \ci{+0.002}{-0.009}{+0.012} & --\\
Native missingness (13) & Native NaN, matched & \ci{-0.017}{-0.036}{+0.001} & \ci{-0.014}{-0.033}{+0.005}\\
Native missingness (11 or 12) & Native NaN, larger pool & \cis{-0.035}{-0.065}{-0.006} & \cis{-0.040}{-0.074}{-0.006}\\
\bottomrule\end{tabular*}
\end{table}

\paragraph{Does the gain extend to naturally missing data?} We tested the scope of this gain in a prespecified confirmation on new datasets (Table~\ref{tab:icrm-scope}; Appendix~\ref{app:icrm-confirm}). In the descriptive synthetic-masking comparison on ten new datasets, point estimates favored ICRM over a cost-matched ensemble using TabPFN-3.5's native missing-value handling. With complete supports, intervals excluded zero for MCAR masking at 5\% and 30\% and for missing not at random (MNAR) masking. The interval for missing at random (MAR) masking on nine datasets crossed zero. Once the support has missing values too, the advantage is no longer established: with both support and query masked it is $+0.002$ [$-0.009,+0.012$]. On thirteen tables with native missingness, the primary test, all four alternatives (median/mode imputation, the same with indicators, iterative imputation, and native NaN handling) had lower point estimates of NLL than ICRM on both backbones. The prespecified non-inferiority criterion ($+0.01$ NLL margin, Bonferroni correction) was met by all four controls on TabPFN-3.5 and two on TabICLv2. In a secondary comparison, using a larger support with native NaN handling within ICRM's time budget reduced NLL relative to ICRM (larger support minus ICRM, $-0.035$ and $-0.040$, respectively). A plausible but untested reading is that a support with missing values lets the model learn in context what missingness means, which ICRM discards.

Restricting the naturally incomplete tables to complete support rows also gave inconclusive results. The clearest benefit therefore concerns a specific mismatch between complete support rows and synthetically masked queries.

\FloatBarrier
\section{Related Work}\label{sec:related-work}
\paragraph{Algorithm selection and oracle evaluation.}
Algorithm selection already distinguishes a virtual best solver from a fixed solver and measures the fraction of their gap a selector recovers \citep{kerschke2019automated,bischl2016aslib}. Selecting minima also induces optimism and complicates inference about winners \citep{cawley2010overfitting,tibshirani2009bias,andrews2024inference}. Our headroom decomposition is an accounting identity, not a solution to these problems. What is specific to TFMs is the set of controls: a fixed rule that already builds query-dependent contexts versus assignment across rules, and selection versus aggregation of identical predictions. Routing among language models likewise separates oracle opportunity from realizable gains \citep{shihab2026opportunity,kumar2026routing}.

\paragraph{Context construction for TFMs.}
Retrieval and localization \citep{thomas2024localpfn,koshil2024towards,guta2026localized}, optimization and sampling \citep{feuer2024tunetables,chen2026vipcop,abdullah2026understanding}, and prototype compression or acquisition \citep{jadid2026baps,treerath2026active,ipas2026lucos} address different constraints; model-attention retrieval selects features and context samples per query \citep{li2026task}. CRUMB matches a context to an unlabeled query batch \citep{heredge2026crumb}, and shift-adaptation methods address other deployment problems \citep{lee2026distpfn,helli2024drift,lee2026bounded}. OligoICP compares selection and averaging for regression \citep{li2025oligoicp}. Predictive gain is not the only purpose of context selection; our comparisons test gains against stated alternatives and resources. Fallback here retains a prediction rather than abstaining \citep{geifman2017selective,geifman2019selectivenet}. Appendix~\ref{app:comparators} lists the implemented comparators.

\paragraph{Tree baselines.}
Tuned gradient-boosted trees remain strong on tabular data \citep{grinsztajn2022why}, and benchmarks compare TFMs with them \citep{erickson2025tabarena}; we use them as the strongest non-TFM alternative for a context-selection claim, on the same rows and queries.

\paragraph{Missing values at prediction time.}
Reduced-feature models handle prediction-time missingness better than imputation at the cost of one model per pattern \citep{saartsechansky2007handling}; missingness shift has also been studied \citep{zhou2023missingness}, and a concurrent preprint reports that TabPFN v2 and TabICLv2 are more sensitive to missing values in query rows than in context rows \citep{cai2026missingness}. ICRM applies the reduced-feature principle in context; it serves here as evidence about where deployable context value lies, not as a new missing-data method.

\section{Limitations and Conclusion}\label{sec:limitations-conclusion}
\subsection{Scope of the evidence}
The evidence is conditional on the evaluated datasets, candidate banks, backbones, and information regimes. Repeated seeds and backbones do not add independent datasets, and pretraining overlap may remain. The large-pool study has eleven datasets at 16,384 rows and five at 65,536, whose intervals are wide; pool and dataset change together across the two sets. Full support, retrieval, and trees were also compared on five other large tables at 131,072 rows and on two of them at 262,144 rows, descriptively. The regression study covers two backbones and pools of up to 16,384 rows, and it tests no geometric or learned policy that chooses among rules before inference. Trees were tuned over 30 random configurations; a larger search could favor them. The targeted router repetition shares three source families with earlier project studies.

The $H=G+S$ decomposition describes realized opportunity, not reproducible or deployable switching value. Incomplete larger-budget cells limit resource comparisons, and query harm is a paired loss increase, not a safety guarantee. The scale, tree, regression, and feature-dimension studies were designed after the main analyses, each specified before its own runs; unmet criteria are reported.

\subsection{Conclusion}
Expanding the bank increased oracle headroom without improving the policies we tested. A geometric selector beat random choice largely by favoring one strong rule. The targeted router test found no clear additional gain from matching queries to rules. In the formal test, predictive centrality improved on a single-context baseline on average but increased loss on more than half of the queries. Its mean advantage largely disappeared against averaging.

The alternatives also depend on scale and task. In classification, the comparisons with a fixed rule and with averaging held at 16,384 and 65,536 support rows. At those sizes, the mean NLL comparisons showed no clear advantage for the geometric policy over random choice or for full support over averaging. Against tuned trees, the clearest gains came from using the full labeled pool at moderate sizes. In regression, predictive centrality was equivalent to averaging within the prespecified margin, while full support outperformed averaging at every pool size tested.

Matching columns to observed features helped when only queries were synthetically masked. On naturally incomplete tables, simpler methods met the non-inferiority criterion. Evaluating selection therefore requires specifying what the selector knows when it acts and what else a predictor could do with that information.
\label{main:end}

\FloatBarrier
\subsection*{AI use statement}

The author led the research questions, conceptual framing, experimental design, figure design, interpretation of results, manuscript organization, and final scientific judgments. Generative AI tools, including ChatGPT and Codex, assisted with methodological brainstorming, code development and debugging, literature search and synthesis, interpretation and presentation of results, drafting portions of the manuscript, and manuscript revision and language editing. Codex also assisted with running and checking the post hoc analysis in Appendix~\ref{app:distance-ablation}. The author takes full responsibility for the experiments, analyses, figures, citations, scientific claims, and conclusions.

\subsection*{Reproducibility statement}

Sections~\hyperref[sec:problem]{2}--\hyperref[sec:design]{3} and Appendices~\hyperref[app:dataset-design]{A}--\hyperref[app:compute]{J} describe the data, models, context construction, selection rules, statistical definitions, and implementation details. Appendices~\ref{app:dataset-design} and~\ref{app:predictive-centrality-design} list the disjoint replication and formal-test datasets, seeds, and order of evaluation. For the original replication and formal evaluations, methods, comparators, metrics, and analysis code were specified before test evaluation; labels were accessed only after predictions and selections were finalized. Post hoc analyses use saved predictions where indicated. 

The fresh-holdout analyses in Appendices~\ref{app:fresh-single-call} and~\ref{app:fresh-pc} use newly generated predictions, with datasets, policies, fixed references, candidate construction, and inference seeds fixed before outcome evaluation. The later P2/P3 utility aggregation and bootstrap summary are reported as supplementary analysis. The later experiments (Appendix~\ref{app:revision}) distinguish comparisons specified before their own evaluation from analyses motivated by earlier results. The targeted learned-router repetition was specified and its choices saved before its query outcomes were scored; it does not replace the original four-backbone comparisons. Historical source-family overlap is stated explicitly. 

The feature-dimension study (Section~\ref{sec:feature-dimension}, Appendix~\ref{app:icrm}) was conducted after the main analyses: the method was designed on two development units, validation rules were fixed before the corresponding ICRM outcomes were evaluated, and the NaN-masking, mismatched-column, cost-matched, and 10,240-row analyses were added afterward, each with its rule fixed before its newly generated outcomes were evaluated, on datasets already used in validation; Appendix~\ref{app:icrm} gives the chronology and marks post-hoc checks. Its confirmation on new datasets (Appendix~\ref{app:icrm-confirm}) and the large-pool and tuned-tree studies (Section~\ref{sec:scale}, Appendix~\ref{app:scale}) were each specified and time-stamped before their own runs, with datasets selected before any model ran on new data. For each new evaluation, outcomes were scored after predictions were saved. Some queries had already been used in earlier comparisons (Appendix~\ref{app:scale}).

The historical null-model diagnostics did not yield qualified evidence about residual structure and are not used as support for any conclusion; Appendix~\ref{app:null-qualification} states why, and their detailed tables are omitted.

\begingroup
\small\hyphenpenalty=10000
\exhyphenpenalty=10000

\endgroup

\clearpage
\appendix

\raggedbottom
\setlength{\LTpre}{\bigskipamount}
\setlength{\LTpost}{\bigskipamount}

\FloatBarrier
\section{Experimental Details and Candidate Construction}
\label{app:dataset-design}\label{app:reproducibility}

\subsection{Datasets, Models, and Partitions}
The evaluations separate rule development, exploratory analysis, and testing: development has 45 units from five datasets, null qualification 30 units from three others, exploratory single-call evaluation 40 units from four datasets, and reserve evaluation 20 units from four datasets. PC replication uses 18 OpenML-CC18 datasets; the formal test and its supplementary deployment analyses use 12 TabArena/OpenML datasets. The older bank-size sensitivity uses four datasets. Tables~\ref{tab:design-development}--\ref{tab:predictive-centrality-datasets} give the complete allocations.

Source-fit observations determine preprocessing and policy-distance parameters; labeled support observations construct contexts. Query labels are accessed for evaluation only after predictions and selections are produced. Replication and formal tests use 128 source-fit rows, 128 support rows, and 256 queries per seed. Replication seeds are 813786334, 2074888709, and 2612954880; formal and supplementary seeds are 2452511701, 4162428205, and 1281371069. Development, qualification, and exploratory seeds are 2620110859, 3047047959, 3143979043, 3353531537, and 4053111363; reserve seeds are 193864969, 3057041973, 3168119444, 4055826012, and 3454006291.

We used TabPFN v2 and TabICL v1 with the following checkpoints.\par{\small\raggedright TabPFN v2 (8.0.8)\quad\texttt{tabpfn-v2-classifier-finetuned-zk73skhh.ckpt}\\TabICL v1 (2.1.1)\quad\texttt{tabicl-classifier-v1-20250208.ckpt}\par} Runtime differences are stated with their comparisons. Dataset separation does not establish absence from backbone pretraining. Formal OpenML 46960 is another repository version of UCI 697 from the older bank-size sensitivity; that sensitivity did not inform PC development, comparator selection, or formal-test design.

\paragraph{Fresh holdout.}\label{app:fresh-design}
Ten OpenML datasets were selected before evaluation and were absent from earlier evaluations \citep{bischl2021openml}. Table~\ref{tab:fresh-datasets} preserves their selected order. Both original backbones use seeds 2026091801/2026091802, 128 source-fit rows, 128 support rows, and 256 queries, with MCAR15/Bank-16/K64. These are our source-fit/support/query splits, not official OpenML task splits. Policies, construction, seeds, and development-selected references (STANDARDIZED\_KNN for TabPFN; RANDOM\_SLOT\_6 for TabICL) were fixed before outcome evaluation. References were not reselected and datasets were not replaced based on results.

\begin{table}[htbp]\centering\small
\caption{Fresh-holdout datasets in prespecified order, reading down the left pair and then the right pair.}\label{tab:fresh-datasets}
\begin{tabular}{rlrl}\toprule
OpenML ID & Dataset & OpenML ID & Dataset\\\midrule
1063 & kc2 & 1480 & ilpd\\
1049 & pc4 & 32 & pendigits\\
1050 & pc3 & 6332 & cylinder-bands\\
469 & analcatdata\_dmft & 40701 & churn\\
54 & vehicle & 28 & optdigits\\
\bottomrule\end{tabular}\end{table}

Dataset sources follow UCI \citep{uci_adult_1996,uci_dry_bean_2020,uci_mushroom_1981,uci_rice_cammeo_osmancik_2019,uci_spambase_1999,uci_credit_default_2009,uci_letter_recognition_1991,uci_magic_gamma_2004,uci_bank_marketing_2014,uci_covertype_1998,uci_online_shoppers_2018,uci_wine_quality_2009,uci_breast_cancer_diagnostic_17,uci_heart_disease_45,uci_phishing_websites_327,uci_raisin_850}; replication and formal identities follow OpenML-CC18 and TabArena \citep{bischl2021openml,erickson2025tabarena}.
\begin{table}[htbp]\centering\footnotesize
\caption{Complete early-evaluation design, with five seeds per listed shift cell and both original backbones. Partitions (source fit / support / queries): development 1,024 / 768--2,048 / 256; qualification 1,024 / 2,048 / 256 or 512; exploratory 1,024 / 2,048 / 256; reserve 128 / 128 / 256. CP, CN, MR, DM, and LH denote class-prior reverse, covariate/nuisance $\delta2$, median reflect, density/mixture reverse, and local central hole (Table~\ref{tab:shift-registry}).}
\label{tab:design-development}\label{tab:design-policy-reserve}
\begin{tabularx}{\textwidth}{@{}l>{\raggedright\arraybackslash}p{0.36\textwidth}X@{}}\toprule
Role & Dataset & Shift cells\\\midrule
Development & Adult & CP; CN\\
 & Dry Bean & MR; DM\\
 & Mushroom & CP; CN\\
 & Rice Cammeo/Osmancik & MR\\
 & Spambase & CN; LH\\\midrule
Qualification & Credit Default & CP; LH\\
 & Letter Recognition & MR; DM\\
 & MAGIC Gamma & DM; LH\\\midrule
Exploratory & Bank Marketing & CN; DM\\
 & Covertype & LH; geographic Area 2\\
 & Online Shoppers & CP; early/late month\\
 & Wine Quality & MR; CN\\\midrule
Reserve & Breast Cancer Diagnostic (UCI 17) & Query-only MCAR15\\
 & Heart Disease Four-Cohort (UCI 45) & Query-only MCAR15\\
 & Phishing Websites (UCI 327) & Query-only MCAR15\\
 & Raisin (UCI 850) & Query-only MCAR15\\
\bottomrule\end{tabularx}\end{table}

\begin{table}[!ht]
\centering
\caption{Datasets used for PC replication and for the formal test held out from rule development and selection. OpenML IDs distinguish datasets with similar names.}
\label{tab:predictive-centrality-datasets}
\footnotesize
\renewcommand{\arraystretch}{1.15}
\setlength{\tabcolsep}{3pt}
\begin{tabularx}{\textwidth}{@{}r>{\raggedright\arraybackslash}p{0.31\textwidth}r>{\raggedright\arraybackslash}X@{}}
\toprule
\multicolumn{2}{c}{Disjoint \pdfactualtext{OpenML-CC18}{OpenML-CC18} replication} & \multicolumn{2}{c}{Formal TabArena/OpenML test} \\
ID & Dataset & ID & Dataset \\
\midrule
11 & balance-scale & 46921 & diabetes \\
14 & mfeat-fourier & 46956 & seismic-bumps \\
23 & cmc & 46938 & Is-this-a-good-customer \\
31 & credit-g & 46922 & Diabetes130US \\
38 & sick & 46960 & students dropout and academic success \\
50 & tic-tac-toe & 46916 & coil2000 insurance policies \\
188 & eucalyptus & 46969 & NATICUSdroid \\
334 & monks-problems-2 & 46911 & Bank Customer Churn \\
1067 & kc1 & 46940 & Marketing Campaign \\
1068 & pc1 & 46941 & maternal health risk \\
1475 & first-order-theorem-proving & 46958 & splice \\
1487 & ozone-level-8hr & 46913 & blood-transfusion-service-center \\
1489 & phoneme & & \\
1494 & qsar-biodeg & & \\
40975 & car & & \\
40983 & wilt & & \\
40984 & segment & & \\
41027 & jungle chess 2pcs raw endgame complete & & \\
\bottomrule
\end{tabularx}
\end{table}

\subsection{Shifts and Candidate Construction}
MCAR15 masks 15\% of query predictor cells. NO\_ADDED\_MCAR removes only this added mask and retains native missingness; contexts use the corresponding query inputs. Table~\ref{tab:shift-registry} states the complete implemented shifts, including departures from the planned density construction.
\begin{table}[htbp]\centering\footnotesize
\caption{Implemented shifts. Parameters and feature choices use source-fit information before inference, not query outcomes or query-fitted statistics. Fixed class quotas are applied during generation.}
\label{tab:shift-registry}
\begin{tabularx}{\textwidth}{@{}>{\raggedright\arraybackslash}p{0.22\textwidth}X@{}}\toprule
Shift & Construction and information boundary\\\midrule
Class-prior reverse & Binary source-fit majority/minority classes: source 80/20, query 20/80. Quotas use source labels; query labels do not fit the parameters.\\
Covariate/nuisance $\delta2$ & Append synthetic nuisance feature after existing columns; source/support target $N(0,1)$, query target $N(2,1)$. Deterministic from unit, seed, row identifier and partition role, without query labels or raw features; included in model input.\\
Median reflect & First three eligible numeric features (lexicographic) with source medians $m_1,m_2,m_3$: reflect feature 1 around $m_1$ if $x_3\le m_3$, otherwise feature 2 around $m_2$. Support unchanged; labels unused.\\
Density/mixture reverse & B if first eligible numeric feature is observed and exceeds its source median, A otherwise; support A/B=80/20, query=20/80. Uses one median indicator, unlike the planned two-indicator rule; no disagreement branch.\\
Local central hole & Source-fit rank of first eligible numeric feature: query $[0.45,0.55]$, support excludes $[0.35,0.65]$; deterministic boundary ties; membership precedes query outcome access.\\
Natural geographic & Covertype Area 2/Neota target, Areas 1,3,4 source; actual wilderness field, fixed second official area; target classes all occur in source.\\
Natural temporal & Online Shoppers: February--August source, September--December target; actual time field, chronological split specified before inference.\\
Reserve MCAR15 & Mask 15\% of query predictor cells after source-fit preprocessing is specified; source/support, IDs, targets, and native missingness preserved.\\
\bottomrule\end{tabularx}\end{table}

Let $B$ count contexts and $K$ count rows per context. B4/B8/B16/B32 are prefixes of the fixed ordering in Table~\ref{tab:candidate-registry}; these differ from the subset constructions used to vary composition. Its B16/B32 references use the same supplementary prediction environment. Construction-subset seeds are 2026091501--2026091510. Full support instead uses the same 128 support rows, in original order, as one B1/K128 context. Canonical slot 0 differs from the development-selected policy reference.
\begin{table}[htbp]\centering\small
\caption{Candidate order and construction. Identities share the backbone/R0 prefix; names below are suffixes. B4, B8, B16, and B32 retain ranks below 4, 8, 16, and 32 respectively. Random contexts are stratified. Detailed geometry and tie handling are given in Appendix~\ref{app:dataset-design}.}
\label{tab:candidate-registry}\label{tab:candidate-registry-extension}
\begin{tabularx}{\textwidth}{@{}l>{\raggedright\arraybackslash}p{0.31\textwidth}X@{}}\toprule
Rank & Identity & Construction / seed\\\midrule
0 & REFERENCE\_SLOT\_0 & Canonical reference, seed 101\\
1 & RANDOM\_SLOT\_0 & Stratified random, seed 401\\
2 & RAW\_KNN & Raw Euclidean nearest $K$ rows\\
3 & STANDARDIZED\_KNN & Support-standardized nearest $K$ rows\\
4 & CLASS\_BALANCED\_KNN & Standardized nearest rows within class; support-order fill\\
5 & LOCAL\_FARTHEST\_FIRST & Nearest $4K$ pool; deterministic farthest-first\\
6 & GLOBAL\_COVERAGE & MiniBatchKMeans with $K$ clusters; nearest unique support rows; offset 7001\\
7 & SINGLETON\_MMD & Standardized singleton-query Gaussian-kernel greedy selection\\
8--9 & REFERENCE\_SLOT\_1--2 & Seeds 211, 307\\
10--15 & RANDOM\_SLOT\_1--6 & Seeds 409, 419, 421, 431, 433, 439\\
16--31 & RANDOM\_SLOT\_7--22 & Seeds in order: 443, 449, 457, 461, 463, 467, 479, 487, 491, 499, 503, 509, 521, 523, 541, 547\\
\bottomrule\end{tabularx}\end{table}

\paragraph{Distances and missing values.}
Reserve MCAR15 and the original formal test impute numeric columns with source-fit medians, then scale by the source-fit mean and population standard deviation (unit scale for constants). Categorical columns use the source-fit mode with lexicographic ties; entirely missing source columns and unseen categories receive distinct codes. P1/P2 use the square root of the mean of squared numeric differences and categorical mismatch indicators across all coordinates. RAW\_KNN uses Euclidean distance on preprocessed inputs; the other geometric rules additionally standardize on support data. There is no pairwise deletion or observed-coordinate renormalization; non-finite inputs are rejected. Earlier bank-scaling instead replaces non-finite values after categorical encoding with source-fit medians (zero if none is finite), then applies source-fit scaling.

\paragraph{Local selection and ties.}
Distance sorts are stable, preserving support-row order. LOCAL\_\allowbreak FARTHEST\_\allowbreak FIRST and SINGLETON\_MMD use the nearest $\min(4K,n_{\rm support})$ standardized rows. Farthest-first starts with the nearest row and repeatedly maximizes minimum distance to the selected rows, taking the earliest pool row on ties, until $K$ distinct rows are selected. SINGLETON\_MMD uses $k(x,z)=\exp[-\|x-z\|^2/(2\sigma^2)]$, with bandwidth equal to the median positive pairwise distance among the first $\min(256,n_{\rm pool})$ rows, at least $10^{-6}$ (or $1$ if all distances vanish). At $t=|S|$, it selects an unused row maximizing $2k(x,q)-\frac{2}{t+1}\sum_{z\in S}k(x,z)$, with pool-order ties, until exactly $K$ rows are selected.

CLASS\_BALANCED\_KNN visits labels in sorted order, taking up to $\lfloor K/C\rfloor$ nearest rows per class. Remainders and shortages are filled by ascending unused support index, not distance. P1 breaks candidate ties by nearest distance, mean distance, then lexicographic identity; P2 uses lexicographic identity rather than slot rank.

\paragraph{Information available at selection.}
BEST\_FIXED and slot 0 use a development-selected and a preset identity respectively. P1--P3 use query/support/source geometry; SINGLETON\_MMD uses support and one query, while CRUMB uses support and an unlabeled query batch. Each selects a K64 context in the original comparisons. PC and averaging both use all $B$ candidate predictions: PC selects one and averaging combines their probabilities. Full support instead uses one K128 context. No action uses the query outcome to choose; one context evaluation need not equal one physical prediction call.
\FloatBarrier

\FloatBarrier
\section{Estimands, Aggregation, and Statistical Details}
\label{app:estimands}
\subsection{Loss, Opportunity, and Comparative Effects}
A unit $u$ specifies a dataset, shift cell, and seed; $b,q,c,j$ index backbones, queries, candidates, and policies. Query NLL is $L_{ubq}(m)=-\log\operatorname{clip}(p_m(y_{uq}\mid x_{uq}),10^{-12},1)$. Gain against $r$ and harm are
\[
g^{m:r}=L(r)-L(m),\qquad h^{m:r}=-g^{m:r},\qquad
H^{\rm raw}=L^{\rm raw,ref}-\min_c L(c).
\]
Positive gain favors $m$. Policy gains use the development-selected reference; PC uses its named comparator. Original policy/reserve Raw Headroom instead uses $L^{\rm raw,ref}=\frac13\sum_{c\in\{0,8,9\}}L(c)$: an average of losses, not probabilities.

For aggregation $\mathcal A_s$ in setting $s$, $G_{m:r}(s)=\mathcal A_s[g^{m:r}]$ and $\Delta G=G(s_1)-G(s_0)$; negative change means diminished comparative gain. Full-support gain is $\mathcal A[L_{\rm PC}-L_{\rm FULL}]$.

Let $L^0$ denote the development-selected reference, $L^\star=\min_cL(c)$, $\delta^{\rm oracle}=L^0-L^\star$, $O=\mathbf1[\delta^{\rm oracle}>0]$, and $R_j=\mathbf1[L(\pi_j)<L^0]$. Opportunity prevalence averages $O$ over all query--backbone observations in a stratum. Conditional conversion and ex-post union are
\[
\operatorname{Conv}_j=\frac{\sum_{ubq}O_{ubq}R_{ubqj}}{\sum_{ubq}O_{ubq}},\qquad
\operatorname{Union}=\frac{\sum_{ubq}O_{ubq}\max_jR_{ubqj}}{\sum_{ubq}O_{ubq}}.
\]
The union uses outcomes and supplies no deployable policy-selection rule. Threshold sensitivity substitutes $O(\varepsilon)=\mathbf1[\delta^{\rm oracle}>\varepsilon]$; zero remains primary.

\subsection{Aggregation and Uncertainty}
Development averages queries within each of 90 unit--backbone records and weights records equally, not datasets. Its descriptive interval uses 5,000 two-stage bootstrap draws (datasets, then units) over five datasets. Exploratory results also weight units equally. Reserve averages queries within unit, seeds within cell, cells within dataset, then four datasets equally; its descriptive intervals retain the original 5,000-draw two-stage bootstrap.

Original formal intervals use the specified 10,000 paired dataset-cluster percentile draws: average matched query effects over three seeds within dataset/backbone, then datasets equally. Supplementary analyses use the same 10,000-draw scheme, additionally averaging candidate-subset repetitions within dataset before resampling, with pointwise unadjusted intervals. Secondary pooled effects first average backbones within dataset, retaining 12 independent clusters, not 24. Original formal pooled W/T/L counts instead describe 24 dataset--backbone cells; supplementary pooled counts describe dataset-level effects. LODO ranges are sensitivity ranges, not CIs. A CI crossing zero proves neither equivalence nor a direction; distinct original intervals are retained even when their point estimates match.

\subsection{Fresh-Holdout Estimands}\label{app:fresh-estimands}
For each dataset/backbone, $i$ spans queries across both seeds. Random and policy conversion are
\[
p_i=\frac1{16}\sum_c\mathbf1[L_{ic}<L_i^0],\qquad
C_d^{\rm rand}=\frac{\sum_{i\in d}O_i p_i}{\sum_{i\in d}O_i},\qquad
C_d^\pi=\frac{\sum_{i\in d}O_i\mathbf1[L_{i,\pi(i)}<L_i^0]}{\sum_{i\in d}O_i}.
\]
Random conversion is the exact slot count divided by 16, including duplicate/reference slots. Counts are combined over two seeds before forming each dataset's ratio; the primary contrast is $100\operatorname{mean}_d(C_d^\pi-C_d^{\rm rand})$ pp over ten equally weighted datasets.

Utility $U_d^\pi=\frac12\sum_{s=1}^2\operatorname{mean}_q[L^0_{dsq}-L_{dsq,\pi(dsq)}]$ uses all queries, not only bank-positive ones; post-bank gains substitute the named comparator. Means weight ten datasets equally. Pointwise 95\% percentile CIs use 10,000 paired dataset-bootstrap draws, retaining methods/seeds together; there is no simultaneous endpoint adjustment. Secondary pooled-backbone effects average backbones before resampling, retaining ten independent datasets. W/T/L counts positive/zero/negative dataset effects. Conversion was planned before inference; the specific P2/P3 utility aggregation/bootstrap was specified after inference began but before local outcome evaluation and remains supplementary, not fully prespecified confirmatory evidence.

\subsection{Query-Harm Estimands}\label{app:reliability-estimands}
For matched harms $\mathcal H=\{h_i\}_{i=1}^n$, report the shares above 0 and 0.05 and the empirical P95. Formal/post-bank analysis includes ties in its upper-tail mean, whereas original single-call CVaR90 takes exactly $k=\lceil0.10n\rceil$ largest sorted harms:
\[
T_{0.90}(\mathcal H)=\frac{\sum_i h_i\mathbf1[h_i\ge q_{0.90}(\mathcal H)]}{\sum_i\mathbf1[h_i\ge q_{0.90}(\mathcal H)]},\qquad
\operatorname{CVaR90}_{\rm single}=\frac1k\sum_{i=n-k+1}^n h_{(i)}.
\]
Here $q_{0.90}$ is the empirical 90th percentile. These differ when threshold values tie; Appendix~\ref{app:reliability} defines the pools. The 0.05 threshold is operational, not an application-specific harm boundary. Averaged candidate loss is random selection's expected loss, not its query-level harm distribution.
\FloatBarrier

\FloatBarrier
\section{Candidate Variation and Opportunity Composition}
\label{app:structural-interpretation}\label{app:variation}\label{app:bank-scaling}

\subsection{Candidate variation and dependence}

Mean development Raw Oracle Headroom is 0.318082, with a descriptive 95\% interval of [0.200231, 0.433146]. Mean absolute candidate-loss correlation is 0.620, and effective diversity is 2.30 for the nominal bank of 16 candidates. Absolute correlation averages the 120 pairwise absolute Pearson correlations. Effective diversity is \((\sum_r\lambda_r)^2/\sum_r\lambda_r^2\), with negative correlation-matrix eigenvalues clipped to zero.

\subsection{Exact Decomposition of Raw Oracle Headroom}\label{app:headroom-decomposition}
A later descriptive analysis separates two sources of the observed gap on the 90 development unit--backbone loss surfaces. Each surface contains 256 queries and 16 candidate rules, with $K=64$. For one unit and backbone, let $\bar L_c=Q^{-1}\sum_q L_{qc}$, $r_q=\frac13\sum_{c\in\{0,8,9\}}L_{qc}$, and $\bar r=Q^{-1}\sum_q r_q$. Define
\begin{align}
H &= \bar r-\frac1Q\sum_q\min_c L_{qc},\nonumber\\
G &= \bar r-\min_c\bar L_c,\qquad
S = \min_c\bar L_c-\frac1Q\sum_q\min_c L_{qc}.
\label{eq:headroom-decomposition}
\end{align}
Then $H=G+S$ is an algebraic identity. $G$ is the fixed candidate-rule advantage over the reference; $S$ is the observed per-query switching component. The best fixed candidate rule is chosen retrospectively on this surface, not the development-selected policy reference used in deployment comparisons. A rule can construct a different physical context for each query. Reference losses remain the mean of the three slot losses, not the loss of their averaged probabilities.

Table~\ref{tab:headroom-decomposition} averages five seeds within each dataset--shift cell, shifts within each dataset, and then datasets equally. These weights differ from the original 90-record pooled mean of 0.318082. Under the original record weighting, $(H,G,S)$ are $(0.282521,0.125271,0.157251)$ for TabPFN and $(0.353643,0.175707,0.177936)$ for TabICL.

\begin{table}[!htbp]
\centering
\caption{Exact decomposition of development Raw Oracle Headroom (NLL). $G$ is fixed candidate-rule advantage and $S$ observed per-query switching opportunity. Seeds and shifts are averaged within dataset; the last row gives datasets equal weight. These are descriptive components of realized losses.}
\label{tab:headroom-decomposition}
\begin{tabular*}{\textwidth}{@{\extracolsep{\fill}}lrrrrrr@{}}
\toprule
& \multicolumn{3}{c}{TabPFN} & \multicolumn{3}{c}{TabICL}\\
\cmidrule(lr){2-4}\cmidrule(lr){5-7}
Dataset & $H$ & $G$ & $S$ & $H$ & $G$ & $S$\\
\midrule
Adult & 0.418035 & 0.127734 & 0.290301 & 0.513058 & 0.152105 & 0.360953 \\
Dry Bean & 0.346871 & 0.164257 & 0.182614 & 0.534501 & 0.346954 & 0.187547 \\
Mushroom & 0.144412 & 0.143461 & 0.000951 & 0.183222 & 0.181575 & 0.001648 \\
Rice Cammeo/Osmancik & 0.255538 & 0.091741 & 0.163797 & 0.282902 & 0.070789 & 0.212113 \\
Spambase & 0.234259 & 0.082396 & 0.151863 & 0.219162 & 0.074652 & 0.144510 \\
\midrule
Equal-dataset mean & 0.279823 & 0.121918 & 0.157905 & 0.346569 & 0.165215 & 0.181354 \\
\bottomrule
\end{tabular*}
\end{table}

Mushroom's headroom is mainly fixed-rule advantage, whereas Adult has a larger switching component. Neither component is noise-corrected or deployable. $S>0$ is hindsight switching opportunity; $S=0$ does not rule out non-additivity when one rule remains best.

\subsection{Why the Early Null-Model Analyses Do Not Identify Structure}\label{app:null-qualification}
Two early null-model diagnostics (N1, N2) examined whether the switching component reflects reproducible query--candidate structure. The implemented N2 removed additive query and candidate effects, resampled whole residual vectors across queries, and added the effects back. Under this construction each resampled query inherits the headroom of its donor, so mean headroom is preserved in conditional expectation, and a near-zero difference between observed and null headroom cannot show whether residual structure is absent. In addition, a later comparison with the study plan showed that the accompanying qualification simulation departed from its protocol, and no corrected run was made. These diagnostics therefore provide no qualified evidence for or against reproducible switching structure; the question is addressed instead by the deployment comparisons in Sections~\ref{sec:identifiability}--\ref{sec:feature-dimension}.

\subsection{Sensitivity to Bank Size on Four Datasets}\label{app:raw-oracle-bank-expansion}
\subsubsection{Design}

We also examined four other datasets, Banknote Authentication~\citep{uci_banknote_authentication_267}, HTRU2~\citep{uci_htru2_372}, Landsat~\citep{uci_statlog_landsat_146} and Student Dropout~\citep{uci_student_dropout_697}. Both backbones use $K=64$, 256 queries, MCAR15 and nuisance shifts, and five fixed seeds per cell. Bank-4/8/16 are prefixes of one Bank-32 ordering fixed without outcomes. Table~\ref{tab:bank-scaling-sensitivity} weights datasets equally. Alternative orderings are descriptive. Size and composition are not separately intervened on; this does not establish robustness to another $K$ or candidate family.

\paragraph{Headroom and redundancy.}

At B32, mean absolute loss correlation is 0.787--0.831 and effective diversity 1.443--1.589; B16-to-B32 diversity increments are only 0.039--0.065. Across 80 groups, 56.59\% of query increments are zero. Ranking within each group, the top 1/5/10\% account for 31.47/63.50/79.39\% of total increments, averaged equally across groups; counts round up (three queries for 1\%). Removing each group's largest increment reduces its total by 14.99\% on average; fixed 99\% winsorization reduces it by 12.72\%. One outlier therefore does not explain all growth. The largest new-slot share is 10.10--14.40\%, the top four supply 36.70--42.20\%, and all new slots win on 40.00--46.50\% of queries. These are descriptive diagnostics, not inferential tests.

The increment was dataset-dependent. Student Dropout plus Landsat accounted for 74.25--77.07\% of the $B32-B16$ increment under 15\% query-side MCAR and 91.10--94.45\% under the nuisance shift across the two backbones. The smaller increases for Banknote and HTRU2 show that the larger gains are not shared uniformly by all four datasets.

\paragraph{Policy consequences.}

Table~\ref{tab:bank-scaling-sensitivity} retains all budget, conversion, gain and harm changes, including unfavorable directions. The larger bank therefore offers more improvement to the hindsight Oracle without a corresponding gain for these fixed policies. This finding concerns the evaluated policy panel; it does not predict how a different selector would perform or validate a null model.

\begin{table}[!htbp]
\centering
\caption{Candidate-bank-size sensitivity under fixed $K=64$. Entries pool the four supplementary datasets with equal weights for the fixed prospective candidate ordering. All deltas are B32 minus B16; P2 and P3 are shown separately so that conversion and paired-gain changes are not conflated. The lower panel gives descriptive ranges across the four backbone-by-shift settings, averaging the reported statistics over seeds within each cell and then equally over datasets; these are not confidence intervals or pooled-query tail estimates. Positive harm changes mean greater harm; rates are proportions.}
\label{tab:bank-scaling-sensitivity}
\footnotesize
\renewcommand{\arraystretch}{1.15}
\setlength{\tabcolsep}{3.2pt}
\begin{tabular*}{\textwidth}{@{\extracolsep{\fill}}llrrrrrrr@{}}
\toprule
Setting & Policy & B16 Raw & B32 Raw & $\Delta$Raw & $\Delta$Opp. & $\Delta$Eff. Div. & $\Delta$Conv. & $\Delta$Gain \\
\midrule
TabPFN / MCAR15 & P2 & 0.28188 & 0.31330 & +0.03143 & +0.01152 & +0.03949 & $-0.00634$ & $-0.00028$ \\
                 & P3 & 0.28188 & 0.31330 & +0.03143 & +0.01152 & +0.03949 & $-0.00604$ & $-0.00028$ \\
TabPFN / nuisance & P2 & 0.19069 & 0.21135 & +0.02066 & +0.00703 & +0.04743 & $-0.00453$ & $-0.00004$ \\
                 & P3 & 0.19069 & 0.21135 & +0.02066 & +0.00703 & +0.04743 & $-0.00436$ & $-0.00011$ \\
TabICL / MCAR15 & P2 & 0.25510 & 0.28360 & +0.02850 & +0.02773 & +0.04825 & $-0.01807$ & $-0.00042$ \\
                 & P3 & 0.25510 & 0.28360 & +0.02850 & +0.02773 & +0.04825 & $-0.01751$ & $-0.00042$ \\
TabICL / nuisance & P2 & 0.22477 & 0.24397 & +0.01920 & +0.02520 & +0.06458 & $-0.01810$ & $+0.00000$ \\
                 & P3 & 0.22477 & 0.24397 & +0.01920 & +0.02520 & +0.06458 & $-0.01578$ & $+0.00001$ \\
\bottomrule
\end{tabular*}

\vspace{2pt}
\parbox{0.98\textwidth}{\footnotesize The nested construction makes the raw best-of-prefix trajectory non-decreasing by definition; the sensitivity concerns the size of the incremental variation, its redundancy, and whether the fixed policies recover it. No new null analysis, $p$-value, or uncertainty estimate is introduced here.}
\par\medskip
\begin{tabular}{@{}lrrrr@{}}
\toprule
Policy & $\Delta\Pr(h>0.05)$ & $\Delta$P95 harm & $\Delta$CVaR90 harm & $\Delta$Fallback \\
\midrule
P1 & $[-0.000586, +0.000195]$ & $[+0.000000, +0.001132]$ & $[-0.000018, +0.000761]$ & $0$ \\
P2 & $[+0.000000, +0.000781]$ & $[+0.000000, +0.001023]$ & $[+0.000000, +0.003039]$ & $0$ \\
P3 & $[+0.000195, +0.000781]$ & $[+0.000000, +0.001457]$ & $[+0.000000, +0.003059]$ & $0$ \\
\bottomrule
\end{tabular}
\end{table}

\FloatBarrier

\FloatBarrier

\FloatBarrier
\section{Single-Call Selection: Rules, Comparators, and Diagnostics}
\label{app:single-call}\label{app:heterogeneity}\label{app:risk-flag}\label{app:disagreement}\label{app:influence}\label{app:existing-prediction-supplementary}

\subsection{Policy and reference definitions}\label{app:k64-sensitivity}
P1 minimizes nearest query-to-context distance, then mean distance, then candidate identity. P2 minimizes the largest classwise nearest-support distance, breaking ties lexicographically. Numeric distances use source-fit standardization; categorical coordinates contribute mismatch indicators. P3 follows P2 unless its context lacks a source class, its coverage distance exceeds the source-side leave-one-out 0.95 quantile, or the decision fails an integrity check (missing/non-finite coverage or not exactly 64 distinct support rows in the required positions). It then predicts using the development-selected fixed reference; it does not abstain or have a validated safety guarantee. No policy sees candidate predictions, query labels/losses, hindsight winners, or other queries in the batch.

The fixed identity minimizes development mean query NLL with equal unit weights, seeds 11/29, then lower TFM-call cost and lexicographic identity as tie-breaks. TabICL has six eligible units from three $K=64$ cells; TabPFN has 24 compatible units across $K=32,64,128,256$ and bank variants. Eligibility does not depend on evaluation outcomes. The primary winners are RANDOM\_SLOT\_6 and STANDARDIZED\_KNN, respectively. Restricting development to $K=64$ changes only the TabPFN sensitivity winner to RANDOM\_SLOT\_6; it does not redefine the primary reference. Reference slots 0/8/9 use seeds 101/211/307; their Raw Headroom reference is mean slot NLL, not NLL of averaged probabilities.
Table~\ref{tab:best-fixed-selection} lists the selected identities and the $K=64$ sensitivity.
\begin{table}[!htbp]\centering\footnotesize
\caption{Development-selected references. The primary comparator remains unchanged by the $K=64$ sensitivity. Selection uses development mean NLL, then TFM-call cost and lexicographic identity for ties.}\label{tab:best-fixed-selection}\label{tab:k64-sensitivity}
\begin{tabular}{llrr}\toprule
Backbone / scope & Selected identity & Mean NLL & Gap to second\\\midrule
TabICL, original and $K=64$ & RANDOM\_SLOT\_6 & 0.514967 & 0.008881\\
TabPFN, original & STANDARDIZED\_KNN & 0.493360 & 0.002798\\
TabPFN, $K=64$ & RANDOM\_SLOT\_6 & 0.489821 & 0.005497\\\bottomrule
\end{tabular}
\par\smallskip\parbox{\textwidth}{\footnotesize TabICL uses six eligible development units and the original TabPFN selection uses 24. Exploratory TabPFN utility under the $K=64$ sensitivity reference is P1/P2/P3 = 0.007461/0.007084/0.002177; the primary reference NLL is 0.001841 higher under the same aggregation. Reserve alternate-reference utility was not part of the original sensitivity analysis.}
\end{table}

\subsection{Exploratory and reserve results}\label{app:fixed-reference-utility}
Opportunities occur in 19,268/20,480 exploratory observations (94.08\%) and 9,922/10,240 reserve observations (96.89\%). Among opportunities, P1/P2/P3 convert 36.25/55.82/52.38\% and 49.83/63.82/60.80\%, respectively. Their outcome-dependent union converts 62.54\% and 73.10\%; this is not a deployable selector, and P3 cannot add successes beyond P2.

Table~\ref{tab:random-conversion} gives the random-selection comparison. For uniform choice among all 16 slots, including duplicates, expected conditional conversion is $\sum_iO_ip_i/\sum_iO_i$, where $O_i=\mathbf1[\min_cL_{ic}<L_i^0]$ and $p_i=16^{-1}\sum_c\mathbf1[L_{ic}<L_i^0]$. This later descriptive reconstruction retains the original query order, class mapping and NLL clipping. It is distinct from expected random-selection NLL. P2/P3 exceed random conversion in every reserve dataset--backbone cell (6.33--20.84/4.76--16.77 pp); P1 does so in four of eight. In exploration these counts are seven/six of eight for P2/P3; P1 is below random in all TabPFN cells and above it in all TabICL cells.

\begin{table}[htbp]
\centering\small
\caption{Expected conditional conversion under uniform random selection, calculated after the original evaluations from the saved Bank-16 predictions and labels. Conversion counts only queries for which at least one candidate beats the fixed reference. Pooled rows combine success and opportunity counts before taking their ratio, using the pooled ratios reported above. Policy-minus-random differences are in percentage points.}
\label{tab:random-conversion}
\begin{tabular}{llrrrr}
\toprule
Evidence set & Backbone & Random conv. & P1$-$random & P2$-$random & P3$-$random \\
\midrule
Exploratory & TabPFN & 44.96\% & $-32.62$ & $+6.00$ & $+2.91$ \\
Exploratory & TabICL & 51.23\% & $+8.56$ & $+9.37$ & $+5.58$ \\
Exploratory pooled & Both & 48.12\% & $-11.87$ & $+7.70$ & $+4.26$ \\
\midrule
Reserve & TabPFN & 51.57\% & $-0.08$ & $+16.69$ & $+13.53$ \\
Reserve & TabICL & 50.50\% & $-2.38$ & $+8.74$ & $+5.87$ \\
Reserve pooled & Both & 51.04\% & $-1.21$ & $+12.78$ & $+9.76$ \\
\bottomrule
\end{tabular}
\end{table}

The summaries retain adverse dataset and influence results. Dataset-level policy gains are heterogeneous, and disagreement between P1 and P2 does not reveal which will have lower loss. The fallback flag does not establish a validated risk detector; the rate-matched outcome comparison below directly tests that interpretation. Exploratory TabPFN P2/P3 gains versus the fixed reference under LODO range from $-0.019652$ to $+0.038928$ and $-0.021168$ to $+0.031356$: omitting Bank Marketing or Online Shoppers makes either negative. The extreme-query check changes P3 gain from $+0.0040$ to $-0.0092$. Tables~\ref{tab:main-results}--\ref{tab:extreme-full} distinguish fixed-reference gains, P3--P2 contrasts and deletion summaries; reserve alternate-reference utility was not part of the original sensitivity analysis.
\begin{table}[htbp]
\centering
\caption{Fixed-reference utility and fallback comparisons. Positive gain favors the policy over the development-selected fixed reference; negative harm deltas favor P3. In Panels B and C, positive $\Delta$Gain favors P3. In Panel C, positive harm deltas mean that P3 is worse than rate-matched random assignment. Reserve values retain equal-dataset aggregation over four independent datasets.}
\label{tab:main-results}
\footnotesize
\renewcommand{\arraystretch}{1.15}
\setlength{\tabcolsep}{3pt}
\begin{tabular}{llrrrr}
\toprule
\multicolumn{6}{l}{\textbf{Panel A: Mean gain relative to the development-selected fixed reference}}\\
Evidence set & Backbone & P1 vs ref. & P2 vs ref. & P3 vs ref. & P3$-$P2 \\
\midrule
Exploratory & TabICL  & +0.0405 & +0.0232 & +0.0201 & $-0.0031$ \\
Exploratory & TabPFN  & +0.0093 & +0.0089 & +0.0040 & $-0.0049$ \\
Reserve & TabICL & +0.0003 & +0.0023 & +0.0028 & +0.0006 \\
Reserve & TabPFN & +0.0015 & +0.0104 & +0.0100 & $-0.0004$ \\
\bottomrule
\end{tabular}

\vspace{3pt}
\begin{tabular}{llrrrrrr}
\toprule
\multicolumn{8}{l}{\textbf{Panel B: Descriptive P3$-$P2 effect}}\\
Evidence set & Backbone & Fallback & $\Delta$Harm & $\Delta(h>0.05)$ & $\Delta$P95 & $\Delta$CVaR90 & $\Delta$Gain \\
\midrule
Exploratory & TabICL  & 5.21\% & $-0.0161$ & $-0.0147$ & $-0.0189$ & $-0.0260$ & $-0.0031$ \\
Exploratory & TabPFN  & 5.21\% & $-0.0232$ & $-0.0149$ & $-0.0145$ & $-0.0211$ & $-0.0049$ \\
Reserve & TabICL & 4.30\% & $-0.0156$ & $-0.0059$ & $-0.0135$ & $-0.0147$ & +0.0006 \\
Reserve & TabPFN & 4.30\% & $-0.0119$ & $-0.0051$ & $-0.0093$ & $-0.0113$ & $-0.0004$ \\
\bottomrule
\end{tabular}

\vspace{3pt}
\begin{tabular}{llrrrrr}
\toprule
\multicolumn{7}{l}{\textbf{Panel C: P3 minus rate-matched random-fallback mean}}\\
Evidence set & Backbone & $\Delta$Harm & $\Delta(h>0.05)$ & $\Delta$P95 & $\Delta$CVaR90 & $\Delta$Gain \\
\midrule
Exploratory & TabICL  & +0.0045 & +0.0025 & +0.0043 & +0.0013 & $-0.0023$ \\
Exploratory & TabPFN  & +0.0043 & +0.0061 & $-0.0027$ & $-0.0063$ & $-0.0051$ \\
Reserve & TabICL & +0.0025 & +0.0034 & +0.0019 & $-0.0008$ & +0.0007 \\
Reserve & TabPFN & +0.0019 & +0.0009 & $-0.0013$ & $-0.0024$ & +0.0002 \\
\bottomrule
\end{tabular}

\vspace{2pt}
\parbox{0.96\textwidth}{\footnotesize Panel C uses 10,000 conditional random assignments per evidence-set/backbone combination, with P3's observed fallback count held fixed within each cell of the relevant evidence stratum. These randomization results condition on the observed fallback counts within each cell. A tail probability from this distribution describes random fallback assignment on these observations, not performance on new datasets.}
\end{table}

\begin{table}[htbp]
\centering
\caption{Exploratory leave-one-dataset-out P3$-$P2 contrasts. Negative harm deltas favor P3.}
\label{tab:lodo-d}
\footnotesize
\renewcommand{\arraystretch}{1.15}
\begin{tabular}{llrrrrr}
\toprule
Model & \shortstack{Omitted\\dataset} & $\Delta$Harm & $\Delta(h>0.05)$ & $\Delta$P95 & $\Delta$CVaR90 & $\Delta$Gain \\
\midrule
TabICL & Bank Marketing & -0.01680 & -0.01602 & -0.02069 & -0.02703 & -0.00178 \\
TabICL & Covertype & -0.01497 & -0.01354 & -0.02194 & -0.03188 & -0.00411 \\
TabICL & Online Shoppers & -0.01836 & -0.01654 & -0.01441 & -0.01869 & -0.00452 \\
TabICL & Wine Quality & -0.01432 & -0.01289 & -0.01874 & -0.02640 & -0.00214 \\
TabPFN & Bank Marketing & -0.02201 & -0.01549 & -0.01733 & -0.02405 & -0.00291 \\
TabPFN & Covertype & -0.02526 & -0.01497 & -0.01435 & -0.02213 & -0.00757 \\
TabPFN & Online Shoppers & -0.02422 & -0.01771 & -0.01516 & -0.01959 & -0.00152 \\
TabPFN & Wine Quality & -0.02148 & -0.01159 & -0.01104 & -0.01867 & -0.00763 \\
\bottomrule
\end{tabular}
\end{table}

\begin{table}[htbp]
\centering
\caption{Reserve leave-one-dataset-out P3$-$P2 contrasts. The omitted set is one of four independent reserve datasets; fallback rates are percentages.}
\label{tab:lodo-e}
\footnotesize
\renewcommand{\arraystretch}{1.15}
\begin{tabular}{llrrrrrr}
\toprule
Model & \shortstack{Omitted\\dataset} & \shortstack{Fallback\\rate} & $\Delta$Harm & $\Delta(h>0.05)$ & $\Delta$P95 & $\Delta$CVaR90 & $\Delta$Gain \\
\midrule
TabICL & Breast Cancer & 4.38\% & -0.01224 & -0.00703 & -0.01647 & -0.01700 & +0.00082 \\
TabICL & Phishing & 5.00\% & -0.01797 & -0.00625 & -0.01320 & -0.01541 & +0.00059 \\
TabICL & Heart Disease & 3.59\% & -0.01250 & -0.00286 & -0.00701 & -0.01001 & +0.00012 \\
TabICL & Raisin & 4.22\% & -0.01979 & -0.00729 & -0.01720 & -0.01621 & +0.00069 \\
TabPFN & Breast Cancer & 4.38\% & -0.01224 & -0.00599 & -0.01032 & -0.01405 & -0.00035 \\
TabPFN & Phishing & 5.00\% & -0.01250 & -0.00573 & -0.01092 & -0.01217 & -0.00057 \\
TabPFN & Heart Disease & 3.59\% & -0.01120 & -0.00339 & -0.00352 & -0.00380 & -0.00073 \\
TabPFN & Raisin & 4.22\% & -0.01172 & -0.00521 & -0.01238 & -0.01501 & +0.00015 \\
\bottomrule
\end{tabular}
\end{table}

\begin{table}[htbp]
\centering
\caption{Prespecified extreme-query sensitivity: delete one maximum-absolute-gain query per unit. Reserve rows contain only the available post-deletion P3$-$P2 endpoints.}
\label{tab:extreme-full}
\footnotesize
\renewcommand{\arraystretch}{1.15}
\begin{tabular}{lllrrr}
\toprule
Evidence set & Model & Policy/quantity & Full value & After deletion & Change \\
\midrule
Exploratory & TabICL & P1 gain & 0.040521 & 0.056568 & +0.016048 \\
Exploratory & TabICL & P2 gain & 0.023213 & 0.030487 & +0.007275 \\
Exploratory & TabICL & P3 gain & 0.020075 & 0.027331 & +0.007256 \\
Exploratory & TabPFN & P1 gain & 0.009302 & 0.002941 & -0.006361 \\
Exploratory & TabPFN & P2 gain & 0.008925 & -0.008882 & -0.017807 \\
Exploratory & TabPFN & P3 gain & 0.004018 & -0.009214 & -0.013233 \\
\bottomrule
\end{tabular}

\vspace{3pt}
\begin{tabular}{lrrr}
\toprule
\multicolumn{4}{l}{\textbf{Reserve mini-panel: after-deletion P3$-$P2 endpoints}} \\
Backbone & $\Delta$Harm & $\Delta(h>0.05)$ & $\Delta$CVaR90 \\
\midrule
TabICL & -0.01392 & -0.00412 & -0.00390 \\
TabPFN & -0.01020 & -0.00353 & -0.00441 \\
\bottomrule
\end{tabular}
\par\smallskip
\begin{minipage}{\linewidth}
\footnotesize\raggedright For reserve, only post-deletion contrasts were recorded; corresponding full-sample contrasts and changes are unavailable in this panel.
\end{minipage}
\end{table}

\subsection{Fallback and opportunity thresholds}\label{app:rate-matched-random}\label{app:opportunity-thresholds}
Returning the reference sets gain to zero, so P3 cannot increase P2's fraction with positive or $>0.05$ harm by construction. The diagnostic random comparator instead preserves the observed fallback count within each cell and assigns it uniformly (10,000 draws, seed 20260809). P3 has higher ordinary and severe harm than the random mean in all four set--backbone combinations; tails are mixed. The Monte Carlo ranges condition on these observations, not new datasets. Outcome-based fallback on the largest harms is a non-deployable upper alternative, not another policy.

Post-hoc opportunity thresholds change the definition of an opportunity, not the primary endpoint. At 0.01, prevalence is 92.47\%/80.50\% in exploration/reserve; at 0.05 it is 82.69\%/59.34\%. These thresholds do not establish application-specific importance.
Tables~\ref{tab:rate-matched-full} and~\ref{tab:opportunity-threshold-overall} give the complete comparisons.
\begin{table}[htbp]\centering
\setlength{\tabcolsep}{2pt}
\footnotesize
\caption{Comparison with random fallback at the same fallback rate, using saved predictions. Intervals are the 2.5\%--97.5\% Monte Carlo quantiles over 10,000 conditional assignments per evidence-set/backbone combination. The P3 percentile gives its position in the conditional random-assignment distribution. A lower percentile is favorable for harm measures, while a higher percentile is favorable for gain.}\label{tab:rate-matched-full}
\begin{tabular}{lllrrrrr}
\toprule
Set & Backbone & Endpoint & P3 & \shortstack{Random\\mean} & 2.5\%--97.5\% & P3$-$random & \shortstack{P3\\percentile} \\
\midrule
Exploratory & TabICL & Harm & 0.4082 & 0.4037 & [0.4017, 0.4058] & +0.0045 & 100.00\% \\
Exploratory & TabICL & $h>0.05$ & 0.3495 & 0.3470 & [0.3451, 0.3489] & +0.0025 & 99.42\% \\
Exploratory & TabICL & P95 & 0.9109 & 0.9066 & [0.8968, 0.9153] & +0.0043 & 81.64\% \\
Exploratory & TabICL & CVaR90 & 1.1015 & 1.1002 & [1.0897, 1.1095] & +0.0013 & 58.71\% \\
Exploratory & TabICL & Gain & 0.0201 & 0.0224 & [0.0199, 0.0249] & $-0.0023$ & 3.62\% \\
Exploratory & TabPFN & Harm & 0.4965 & 0.4922 & [0.4900, 0.4942] & +0.0043 & 100.00\% \\
Exploratory & TabPFN & $h>0.05$ & 0.3945 & 0.3885 & [0.3864, 0.3905] & +0.0061 & 100.00\% \\
Exploratory & TabPFN & P95 & 0.5620 & 0.5647 & [0.5585, 0.5696] & $-0.0027$ & 17.22\% \\
Exploratory & TabPFN & CVaR90 & 0.6794 & 0.6857 & [0.6788, 0.6913] & $-0.0063$ & 3.58\% \\
Exploratory & TabPFN & Gain & 0.0040 & 0.0091 & [0.0045, 0.0120] & $-0.0051$ & 1.66\% \\
Reserve & TabICL & Harm & 0.4193 & 0.4168 & [0.4143, 0.4193] & +0.0025 & 97.60\% \\
Reserve & TabICL & $h>0.05$ & 0.2068 & 0.2035 & [0.2012, 0.2057] & +0.0034 & 99.93\% \\
Reserve & TabICL & P95 & 0.4037 & 0.4018 & [0.3915, 0.4110] & +0.0019 & 63.26\% \\
Reserve & TabICL & CVaR90 & 0.5177 & 0.5185 & [0.5093, 0.5258] & $-0.0008$ & 39.74\% \\
Reserve & TabICL & Gain & 0.0028 & 0.0021 & [0.0005, 0.0038] & +0.0007 & 79.99\% \\
Reserve & TabPFN & Harm & 0.3164 & 0.3145 & [0.3119, 0.3170] & +0.0019 & 94.38\% \\
Reserve & TabPFN & $h>0.05$ & 0.1264 & 0.1255 & [0.1236, 0.1273] & +0.0009 & 83.97\% \\
Reserve & TabPFN & P95 & 0.1659 & 0.1672 & [0.1620, 0.1718] & $-0.0013$ & 28.21\% \\
Reserve & TabPFN & CVaR90 & 0.2567 & 0.2592 & [0.2519, 0.2644] & $-0.0024$ & 21.23\% \\
Reserve & TabPFN & Gain & 0.0100 & 0.0098 & [0.0089, 0.0108] & +0.0002 & 63.46\% \\
\bottomrule\end{tabular}\par
\footnotesize Positive P3$-$random values are worse for harm endpoints and better for paired gain. These conditional comparisons describe random fallback within the observed queries, not performance on new datasets.\par
\end{table}

\par\goodbreak
\begin{table}[htbp]
\centering
\caption{Overall Bank-16 opportunity prevalence at the evaluated post-hoc thresholds. The \pdfactualtext{denominator}{denominator} is the number of query--backbone observations in each evidence stratum.}
\label{tab:opportunity-threshold-overall}
\small
\begin{tabular}{lrrr rrr}
\toprule
 $\varepsilon$ & \multicolumn{3}{c}{Exploratory} & \multicolumn{3}{c}{Reserve} \\
\cmidrule(lr){2-4}\cmidrule(lr){5-7}
 & Count & Denom. & Prevalence & Count & Denom. & Prevalence \\
\midrule
0 & 19,268 & 20,480 & 94.08\% & 9,922 & 10,240 & 96.89\% \\
 $10^{-4}$ & 19,267 & 20,480 & 94.08\% & 9,896 & 10,240 & 96.64\% \\
 $10^{-3}$ & 19,251 & 20,480 & 94.00\% & 9,645 & 10,240 & 94.19\% \\
0.01 & 18,938 & 20,480 & 92.47\% & 8,243 & 10,240 & 80.50\% \\
0.05 & 16,934 & 20,480 & 82.69\% & 6,076 & 10,240 & 59.34\% \\
\bottomrule
\end{tabular}
\end{table}
\begingroup
\footnotesize Conditional on $\delta^{\mathrm{oracle}}>0$, exploratory values are Q25 = 0.0971, median = 0.2633, Q75 = 0.6287, Q90 = 1.0630, and Q95 = 1.4046. Reserve values are Q25 = 0.0202, median = 0.0856, Q75 = 0.2363, Q90 = 0.5330, and Q95 = 0.7971. These quantiles describe the loss scale; they do not identify thresholds of practical importance.\par
\endgroup

\subsection{Fresh-holdout policy effects}\label{app:fresh-single-call}
The ten fresh datasets use two seeds and Bank-16/K64/MCAR15 (Appendices~\ref{app:fresh-design} and~\ref{app:fresh-estimands}). Conversion differences are dataset-equal; successes and opportunity counts are first combined across both seeds within dataset. NLL instead averages all queries within seed, then seeds and datasets equally. Unless stated otherwise, the following 95\% intervals are pointwise paired dataset-bootstrap intervals (10,000 draws, seed 20260918, linear percentiles); W/T/L counts positive/zero/negative dataset effects. Seeds, queries and backbones are not independent replicates. The supplementary utility comparison was specified after inference began but before local outcome evaluation.
Table~\ref{tab:fresh-single-call} gives the aggregate results and Table~\ref{tab:fresh-dataset-effects} the dataset-level effects.

\begin{table}[!htb]\centering\small
\caption{Fresh-holdout single-call results. The upper panel reports the difference from uniform random selection in conditional conversion, in percentage points. The lower panel reports supplementary NLL gains over the fixed reference, using all queries. Both panels give datasets equal weight. The pooled ratio-of-sums is a separate descriptive summary, unlike the primary weighting used here. Intervals are pointwise 95\% dataset-bootstrap intervals, not simultaneous intervals. W/T/L counts datasets with positive, zero, and negative effects.}
\label{tab:fresh-single-call}
\begin{tabular}{@{}lrrr@{}}\toprule
Backbone / policy & Mean & 95\% interval & W/T/L\\\midrule
\multicolumn{4}{l}{Conditional conversion minus random (pp)}\\
TabPFN / P1 & +1.89 & [\ensuremath{-}7.35, +11.36] & 5/0/5 \\
TabPFN / P2 & +8.89 & [+5.64, +11.69] & 9/0/1 \\
TabPFN / P3 & +6.53 & [+3.57, +9.16] & 9/0/1 \\
TabICL / P1 & +7.55 & [\ensuremath{-}0.11, +14.41] & 8/0/2 \\
TabICL / P2 & +8.75 & [+5.17, +12.42] & 9/0/1 \\
TabICL / P3 & +5.69 & [+2.60, +9.11] & 8/0/2 \\
\midrule\multicolumn{4}{l}{Supplementary utility (NLL)}\\
TabPFN / P1 & \ensuremath{-}0.004286 & [\ensuremath{-}0.015061, +0.002738] & 3/0/7 \\
TabPFN / P2 & +0.043222 & [+0.000423, +0.099405] & 6/0/4 \\
TabPFN / P3 & +0.042921 & [+0.000277, +0.098807] & 6/0/4 \\
TabICL / P1 & +0.026193 & [\ensuremath{-}0.045051, +0.094016] & 8/0/2 \\
TabICL / P2 & +0.067826 & [+0.026547, +0.115424] & 9/0/1 \\
TabICL / P3 & +0.061658 & [+0.024181, +0.104427] & 9/0/1 \\
\bottomrule\end{tabular}\end{table}
\begin{table}[!htbp]\centering\footnotesize\setlength{\tabcolsep}{3pt}
\caption{Fresh-holdout dataset effects over two seeds. Conversion is policy minus uniform random (pp); utility is supplementary all-query NLL gain over the fixed reference. Signs are descriptive, not dataset-level significance tests.}\label{tab:fresh-dataset-effects}
\begin{tabular}{@{}llrrrrr@{}}\toprule
Dataset & Backbone & \multicolumn{3}{c}{Conversion minus random (pp)} & \multicolumn{2}{c}{Utility (NLL)}\\
\cmidrule(lr){3-5}\cmidrule(l){6-7}
 & & P1 & P2 & P3 & P2 & P3\\\midrule
kc2 & TabPFN & \ensuremath{-}17.62 & \ensuremath{-}1.97 & \ensuremath{-}3.34 & +0.009208 & +0.008107\\
kc2 & TabICL & \ensuremath{-}18.46 & \ensuremath{-}0.11 & \ensuremath{-}1.12 & +0.000942 & +0.001069\\
pc4 & TabPFN & \ensuremath{-}0.54 & +6.25 & +4.40 & \ensuremath{-}0.005177 & \ensuremath{-}0.004741\\
pc4 & TabICL & \ensuremath{-}2.45 & +6.70 & +3.91 & +0.021855 & +0.018713\\
pc3 & TabPFN & +1.79 & +15.66 & +11.04 & +0.225843 & +0.225424\\
pc3 & TabICL & +11.14 & +1.38 & \ensuremath{-}0.24 & \ensuremath{-}0.004954 & \ensuremath{-}0.000537\\
analcatdata\_dmft & TabPFN & \ensuremath{-}12.15 & +5.64 & +4.82 & +0.021724 & +0.020373\\
analcatdata\_dmft & TabICL & +1.01 & +3.19 & +1.88 & +0.035565 & +0.032890\\
vehicle & TabPFN & +12.01 & +14.39 & +13.10 & +0.020023 & +0.021903\\
vehicle & TabICL & +13.50 & +19.14 & +16.12 & +0.118653 & +0.111860\\
ilpd & TabPFN & +6.34 & +10.03 & +3.27 & \ensuremath{-}0.011673 & \ensuremath{-}0.014560\\
ilpd & TabICL & +2.59 & +11.64 & +3.02 & +0.011283 & +0.002387\\
pendigits & TabPFN & +23.91 & +10.79 & +9.88 & +0.178454 & +0.176943\\
pendigits & TabICL & +21.84 & +13.44 & +11.84 & +0.185640 & +0.175816\\
cylinder-bands & TabPFN & \ensuremath{-}17.91 & +12.04 & +9.62 & \ensuremath{-}0.000247 & \ensuremath{-}0.000570\\
cylinder-bands & TabICL & +8.37 & +8.16 & +4.81 & +0.050668 & +0.047368\\
churn & TabPFN & \ensuremath{-}4.05 & +6.60 & +4.86 & +0.000058 & +0.000107\\
churn & TabICL & +16.72 & +14.46 & +10.44 & +0.052529 & +0.050671\\
optdigits & TabPFN & +27.17 & +9.45 & +7.70 & \ensuremath{-}0.005997 & \ensuremath{-}0.003772\\
optdigits & TabICL & +21.29 & +9.47 & +6.26 & +0.206075 & +0.176345\\
\bottomrule\end{tabular}\end{table}

\FloatBarrier
\subsection{Rule-identity and reference controls}\label{app:rule-identity-controls}
These post hoc controls use the original predictions and choices. For each combination of dataset, seed, backbone, and policy, let $f(c)=256^{-1}\sum_q\mathbf1[\pi(q)=c]$. Define
\[
L_{\rm freq}(q)=\sum_cf(c)L(q,c),\qquad g_{\rm assign}(q)=L_{\rm freq}(q)-L(q,\pi(q)).
\]
The frequencies use all selections, not labels or losses. This breaks query-to-rule correspondence while retaining each rule's query-dependent context; it neither transfers contexts between queries nor identifies a causal effect. For conversion, substitute $\sum_cf(c)\mathbf1[L(q,c)<L_{\rm ref}(q)]$ for the policy success indicator, retaining the original opportunity set and dataset aggregation. The expectation is exact, without a permutation test.

\begin{center}
\begin{tabular}{@{}llrrr@{}}
\toprule
Backbone & Policy & Mean & 95\% interval & W/T/L\\
\midrule
\multicolumn{5}{l}{Assignment gain (NLL)}\\
TabPFN & P2 & $+0.000495$ & $[-0.000121, +0.001352]$ & 3/6/1 \\
TabPFN & P3 & $+0.002635$ & $[-0.000455, +0.006807]$ & 7/0/3 \\
TabICL & P2 & $+0.000044$ & $[-0.000251, +0.000374]$ & 2/6/2 \\
TabICL & P3 & $-0.003912$ & $[-0.008325, -0.000473]$ & 2/0/8 \\
\midrule
\multicolumn{5}{l}{Conversion minus frequency-matched control (pp)}\\
TabPFN & P2 & $+0.0762$ & $[-0.0662, +0.2691]$ & 2/6/2 \\
TabPFN & P3 & $-0.1946$ & $[-0.8459, +0.3781]$ & 5/0/5 \\
TabICL & P2 & $-0.0456$ & $[-0.1566, +0.0173]$ & 2/6/2 \\
TabICL & P3 & $-0.5722$ & $[-1.4773, +0.2039]$ & 3/0/7 \\
\bottomrule
\end{tabular}
\end{center}

Only TabICL P3 has an interval excluding zero, in the unfavorable direction. All conversion intervals cross zero. P2 chooses CBKNN on 5,080/5,120 queries (99.21875\%) per backbone and always does so on kc2, pc4, pc3, vehicle, ilpd and optdigits, where its frequency-matched contrast is exactly zero. These results support strong marginal preference, not absence of value from query dependence within CBKNN.

For the TabPFN alternate-reference sensitivity, unchanged P2/P3 choices are evaluated against the development $K=64$ winner RANDOM\_SLOT\_6. P3 still falls back to the original STANDARDIZED\_KNN. NLL uses all queries; conversion recomputes the opportunity set and uniform-random success under the alternate reference, combining seed counts within dataset.

\begin{center}
\begin{tabular}{@{}lrrr@{}}
\toprule
Policy & Mean & 95\% interval & W/T/L\\
\midrule
\multicolumn{4}{l}{Utility versus RANDOM\_SLOT\_6 (NLL)}\\
P2 & $+0.061906$ & $[+0.020844, +0.105318]$ & 8/0/2 \\
P3 & $+0.061606$ & $[+0.020168, +0.105487]$ & 8/0/2 \\
\midrule
\multicolumn{4}{l}{Conversion minus uniform random choice (pp)}\\
P2 & $+9.8246$ & $[+5.8983, +13.4495]$ & 9/0/1 \\
P3 & $+9.7694$ & $[+5.6980, +13.5694]$ & 9/0/1 \\
\bottomrule
\end{tabular}
\end{center}

The alternate opportunity set contains 4,795/5,120 queries (93.652344\%). Positive utility/conversion remains, but a changed comparator does not improve the choices or establish stronger assignment.

\subsection{Fixed-rule control and score ties}\label{app:fixed-rule-ties}
Exact replay of saved geometric scores and the lexicographic tie-break reproduces every P1/P2 selection. Scores and contexts agree across backbones; geometry counts therefore count each dataset--seed--query once. Ties use exact floating-point equality.

P2 has exact minimum ties on 5,110/5,120 queries (99.80\%), with median set size eight and maximum sixteen. CBKNN is uniquely best on only nine queries; of its 5,080 selections (99.22\%), 5,071 arise from tied minima. Another identity is uniquely best once and chosen from ties 39 times. For the direct CBKNN control, gain is $L_{\rm CBKNN}-L_{\rm P2}$; conversion retains the primary reference and opportunity set.

\begin{center}
\begin{tabular}{@{}lrrr@{}}
\toprule
Backbone & Mean gain & 95\% interval & W/T/L\\
\midrule
\multicolumn{4}{l}{NLL gain over fixed CLASS\_BALANCED\_KNN}\\
TabPFN & $+0.000112$ & $[-0.000519, +0.000950]$ & 2/6/2 \\
TabICL & $-0.000317$ & $[-0.000867, +0.000141]$ & 1/6/3 \\
\midrule
\multicolumn{4}{l}{Conditional conversion gain over the fixed rule (pp)}\\
TabPFN & $+0.0222$ & $[-0.1001, +0.1441]$ & 2/7/1 \\
TabICL & $-0.1073$ & $[-0.2620, 0.0000]$ & 0/8/2 \\
\bottomrule
\end{tabular}
\end{center}

The direct comparison establishes no positive increment; crossing intervals are not equivalence. The TabICL conversion interval ends at exactly zero. Only 40 decisions differ: 11 in analcatdata\_dmft, one in pendigits, 27 in cylinder-bands and one in churn; the other 5,080 losses coincide. P2's metric uses source-fit numeric scaling and categorical mismatch, whereas CBKNN uses support-fit scaling and Euclidean distance. Fixed rule identity still generates query-dependent physical contexts.

For support class $k$ and candidate context $S_c$, define $d_k(q,c)=\min_{i\in S_c:y_i=k}d(q,x_i)$, $s(q,c)=\max_kd_k(q,c)$, and $M(q)=\arg\min_cs(q,c)$. Missing classes have infinite distance; all observed minima are finite. Retain all bottleneck classes $B_c(q)=\{k:d_k(q,c)=s(q,c)\}$ and all their nearest rows $R_c(q)=\bigcup_{k\in B_c(q)}\{i\in S_c:y_i=k,d(q,x_i)=d_k(q,c)\}$. Thus class/row ties are not resolved arbitrarily. The bottleneck summaries condition on the 5,110 P2 tied queries; an empty global intersection does not imply pairwise disjoint sets.

All tied queries share a bottleneck class, and 93.7182\% share a support row across all minima. A row is shared across all minima on only 37.5\% of analcatdata\_dmft tied queries, versus 99.8047\% in ilpd and 100\% elsewhere. The score leaves other context differences unresolved; it does not identify rows that cause predictive differences. Across 168,393 unordered tied-context pairs, support-set Jaccard has median 0.347368 and 87.9158\% are below 0.5. Pairs are equally weighted, so queries with larger minimum sets contribute more; Jaccard ignores row order.

P1's full pre-identity score is its ordered nearest/mean-distance tuple. Its secondary criterion reduces the initial 100\% tie rate to 176/5,120 (3.4375\%), versus P2's 5,110 unresolved queries. These are different subsets: greater score discriminability does not imply better loss ranking.

Dataset-specific geometry uses 512 queries per dataset, with shared-row percentages conditional on ties. P1 primary ties are 100\% and median distinct full scores 16 in every dataset; the bottleneck-row exception in analcatdata\_dmft is reported above.

Within each tied query, pairwise JS values are averaged before query-level summarization (natural logarithms, probabilities clipped to $[10^{-12},1]$, equal-weight midpoint, no renormalization). The NLL range is maximum minus minimum saved loss in $M(q)$. Across 5,110 tied queries per backbone, mean within-set pairwise JS is 0.0196771/0.0147260 and mean NLL range is 0.5066230/0.4615654 for TabPFN/TabICL. Every tied set has differing predictions and losses, not necessarily every pair. These query-weighted ranges measure hindsight spread, not recoverable utility.

Pair-weighted Jaccard and query-weighted predictive dispersion have different denominators; neither is an outcome gain.

\paragraph{Tie-break sensitivity.} Keep slots and scores unchanged, without deduplication. Under uniform choice among the tied candidates in $M(q)$, the expected loss and the probability of beating the reference are, respectively,
\[
 |M(q)|^{-1}\sum_{c\in M(q)}L(q,c)
 \qquad\text{and}\qquad
 |M(q)|^{-1}\sum_{c\in M(q)}\mathbf1[L(q,c)<L_r(q)].
\]
 This averages losses, not probabilities. Singleton minima give identical actions. Positive gain favors the original lexicographic choice; NLL uses all queries, and conversion retains the original opportunity set, combines both seeds' counts, then weights datasets equally.

\begin{center}
\begin{tabular}{@{}llrrr@{}}
\toprule
Backbone & Endpoint & Gain & Pointwise 95\% interval & W/T/L\\
\midrule
TabPFN & NLL & $+0.036484$ & $[+0.013604, +0.063817]$ & 10/0/0\\
TabPFN & Conversion (pp) & $+12.145697$ & $[+9.763991, +15.072717]$ & 10/0/0\\
TabICL & NLL & $+0.031475$ & $[+0.009001, +0.058551]$ & 9/0/1\\
TabICL & Conversion (pp) & $+10.715501$ & $[+7.921752, +13.158349]$ & 10/0/0\\
\bottomrule
\end{tabular}
\end{center}
\begin{center}
\begin{tabular}{@{}lrrrr@{}}
\toprule
Dataset & PFN NLL & ICL NLL & PFN conv. (pp) & ICL conv. (pp)\\
\midrule
kc2 & +0.011265 & +0.012427 & +9.777805 & +12.389394\\
pc4 & +0.002055 & +0.010003 & +11.739190 & +10.043707\\
pc3 & +0.008832 & +0.007924 & +23.036500 & +14.572863\\
analcatdata\_dmft & +0.002305 & -0.005799 & +7.437746 & +1.781113\\
vehicle & +0.038154 & +0.063637 & +13.476397 & +12.765961\\
ilpd & +0.002017 & +0.000815 & +14.369818 & +11.507127\\
pendigits & +0.121412 & +0.122856 & +10.627967 & +16.043903\\
cylinder-bands & +0.044172 & +0.015247 & +14.218264 & +7.129989\\
churn & +0.032455 & +0.010661 & +8.623349 & +14.416233\\
optdigits & +0.102172 & +0.076977 & +8.149935 & +6.504719\\
\bottomrule
\end{tabular}
\end{center}

Tie-breaking affects measured P2 performance, but neither attributes all gains to the tie-break nor validates it for another bank. In particular, the unfavorable analcatdata\_dmft/TabICL effect is retained above.

\FloatBarrier
\section{Predictive-Centrality Hypothesis, Replication, Formal Test, and Fresh-Holdout Evaluation}
\label{app:predictive-centrality-design}

\subsection{Exploratory model-aware pilot}

In leave-one-dataset-out evaluation, the conservative learned router has mean NLL gain \ensuremath{-}0.016067 against the strongest pilot comparator and wins in 37.5\% of dataset--model comparisons. This pilot led us to consider predictive centrality, but it did not validate the rule. We subsequently fixed PC to select the prediction with the smallest mean pairwise Jensen--Shannon divergence, breaking ties by the lowest slot. The rule does not use query outcomes.

\subsection{Disjoint replication}

On 18 disjoint datasets, gain over SINGLETON\_\allowbreak MMD is +0.012502 for TabPFN and +0.005162 for TabICL. The overall mean is +0.008832. Backbone-specific cell W/T/L counts are 12/0/6 and 11/0/7, respectively. The LODO range [+0.003841, +0.011459] describes the effect of omitting each dataset, rather than statistical uncertainty around the mean. The secondary comparison with averaging gives a mean gain of \ensuremath{-}0.000238; that point estimate alone does not establish that PC is worse.

\subsection{Original formal test}

The original formal test uses MCAR15 and K = 64, with 16 candidates for the primary comparison and 4, 8, and 32 for prespecified bank-size checks. We specified the methods and comparisons before examining test outcomes and finalized predictions and selections before accessing query labels. CRUMB was selected on development data as the one-context comparator. It uses an unlabeled query batch, unlike the single-query R0 policies, and is different from the replication comparator.

The original B16 intervals are reported below; Table~\ref{tab:original_banks_complete} gives the other prespecified bank sizes.
\begin{center}\footnotesize\begin{tabular*}{\textwidth}{@{\extracolsep{\fill}}llrlr@{}}\toprule
Reporting level & Comparator & Mean gain & Original 95\% CI & W/T/L \\
\midrule
TabPFN & CRUMB & +0.009311 & [+0.002447, +0.015497] & 10/0/2 \\
TabPFN & Averaging & +0.000675 & [\ensuremath{-}0.000435, +0.001788] & 9/0/3 \\
TabICL & CRUMB & +0.012325 & [+0.006802, +0.019409] & 11/0/1 \\
TabICL & Averaging & +0.000054 & [\ensuremath{-}0.000754, +0.000767] & 8/0/4 \\
Pooled secondary & CRUMB & +0.010818 & [+0.005774, +0.016186] & 21/0/3 \\
Pooled secondary & Averaging & +0.000365 & [\ensuremath{-}0.000349, +0.001119] & 17/0/7 \\
\bottomrule\end{tabular*}\end{center}

For each backbone, W/T/L counts the 12 dataset-level effects. The original pooled counts combine 24 dataset--backbone comparisons, but the bootstrap still resamples 12 datasets. The complete original-bank results retain the B4 interval crossing zero against CRUMB. Post-hoc \(t_{11}\) intervals and LODO mean ranges remain separate sensitivity summaries and do not replace the original bootstrap intervals.

Table~\ref{tab:bank16-cellwise-effects} gives the dataset-by-backbone effects.

\begin{table}[htbp]
\centering
\caption{Bank-16 formal-test effects by dataset and backbone. Gain is comparator NLL minus PC NLL; positive values favor PC. The 24 dataset--model comparisons give mean gains of +0.010818 over CRUMB and +0.000365 over averaging, with W/T/L counts of 21/0/3 and 17/0/7. Inference resamples the 12 datasets. The lower panel gives later small-cluster sensitivity checks, separately from the primary bootstrap intervals.}
\label{tab:bank16-cellwise-effects}
\footnotesize
\renewcommand{\arraystretch}{1.15}
\setlength{\tabcolsep}{3.6pt}
\begin{tabular}{llrrrrr}
\toprule
Dataset & Backbone & PC NLL & \shortstack{CRUMB\\NLL} & \shortstack{Gain vs\\CRUMB} & Avg. NLL & \shortstack{Gain vs\\avg.} \\
\midrule
Bank Customer Churn & TabICL & 0.490442 & 0.493729 & +0.003287 & 0.490055 & -0.000387 \\
Bank Customer Churn & TabPFN & 0.487750 & 0.485373 & -0.002378 & 0.485420 & -0.002330 \\
Blood transfusion & TabICL & 0.523497 & 0.531536 & +0.008039 & 0.523757 & +0.000260 \\
Blood transfusion & TabPFN & 0.517699 & 0.523779 & +0.006080 & 0.517951 & +0.000252 \\
COIL2000 & TabICL & 0.245159 & 0.255825 & +0.010666 & 0.245641 & +0.000482 \\
COIL2000 & TabPFN & 0.242201 & 0.263560 & +0.021359 & 0.243047 & +0.000846 \\
Diabetes & TabICL & 0.527480 & 0.543006 & +0.015526 & 0.528100 & +0.000620 \\
Diabetes & TabPFN & 0.513040 & 0.525125 & +0.012085 & 0.513841 & +0.000801 \\
Diabetes130US & TabICL & 0.291239 & 0.297063 & +0.005824 & 0.292332 & +0.001094 \\
Diabetes130US & TabPFN & 0.279755 & 0.280318 & +0.000563 & 0.280104 & +0.000349 \\
Is-this-a-good-customer & TabICL & 0.324524 & 0.331190 & +0.006666 & 0.325813 & +0.001288 \\
Is-this-a-good-customer & TabPFN & 0.317115 & 0.321500 & +0.004385 & 0.319891 & +0.002776 \\
Marketing Campaign & TabICL & 0.359971 & 0.367728 & +0.007757 & 0.360346 & +0.000375 \\
Marketing Campaign & TabPFN & 0.371756 & 0.382228 & +0.010472 & 0.369902 & -0.001854 \\
Maternal health risk & TabICL & 0.748398 & 0.759096 & +0.010698 & 0.745685 & -0.002713 \\
Maternal health risk & TabPFN & 0.764264 & 0.744894 & -0.019370 & 0.766252 & +0.001989 \\
NATICUSdroid & TabICL & 0.295796 & 0.339684 & +0.043888 & 0.293477 & -0.002319 \\
NATICUSdroid & TabPFN & 0.308620 & 0.328389 & +0.019769 & 0.310880 & +0.002260 \\
Seismic bumps & TabICL & 0.245852 & 0.264656 & +0.018804 & 0.246950 & +0.001098 \\
Seismic bumps & TabPFN & 0.248281 & 0.265708 & +0.017427 & 0.249155 & +0.000874 \\
Splice & TabICL & 0.769764 & 0.767873 & -0.001891 & 0.771551 & +0.001787 \\
Splice & TabPFN & 0.423380 & 0.447047 & +0.023667 & 0.427804 & +0.004423 \\
Student dropout (46960) & TabICL & 0.762596 & 0.781238 & +0.018641 & 0.761666 & -0.000931 \\
Student dropout (46960) & TabPFN & 0.714497 & 0.732177 & +0.017679 & 0.712214 & -0.002284 \\
\bottomrule
\end{tabular}
\par\smallskip
\begingroup
\centering
\small
\textit{Post-hoc small-cluster sensitivity (Bank-16).}\par\smallskip
\begin{tabular}{lcccc}
\toprule
Comparator & Pooled mean & $t$-based 95\% CI & LODO mean range & \shortstack{LODO sign\\reversal} \\
\midrule
CRUMB & $+0.010818$ & $[+0.004686,+0.016951]$ & $[+0.008908,+0.012196]$ & No \\
Same-bank averaging & $+0.000365$ & $[-0.000487,+0.001217]$ & $[+0.000116,+0.000544]$ & No \\
\bottomrule
\end{tabular}
\par
\endgroup

\end{table}

\subsection{Original Bank-Size Robustness}\label{app:original-bank-robustness}
Table~\ref{tab:original_banks_complete} reports the prespecified B4, B8 and B32 comparisons, supplementing the original B16 results above. Results pooled across backbones remain secondary.

\begingroup
\footnotesize
\begin{longtable}{@{}llllll@{}}
\caption{Original formal-test results for the prespecified bank sizes. Intervals come from the original analysis. Pooled W/T/L counts refer to dataset--model comparisons, not independent dataset clusters.}\label{tab:original_banks_complete}\\
\toprule
Backbone & Bank & Comparator & Gain & Original 95\% interval & W/T/L \\
\midrule\endfirsthead
Backbone & Bank & Comparator & Gain & Original 95\% interval & W/T/L \\
\midrule\endhead
\bottomrule\endfoot
TabPFN & B4 & CRUMB & +0.003847 & [-0.001209, +0.008509] & 7/0/5 \\
TabPFN & B4 & Averaging & -0.000449 & [-0.002254, +0.001281] & 6/0/6 \\
TabPFN & B8 & CRUMB & +0.008695 & [+0.002736, +0.014315] & 9/0/3 \\
TabPFN & B8 & Averaging & -0.000340 & [-0.002150, +0.001180] & 6/0/6 \\
TabPFN & B32 & CRUMB & +0.008562 & [-0.001238, +0.016545] & 10/0/2 \\
TabPFN & B32 & Averaging & +0.000869 & [-0.000274, +0.002227] & 8/0/4 \\
TabICL & B4 & CRUMB & +0.002554 & [-0.000689, +0.006233] & 9/0/3 \\
TabICL & B4 & Averaging & -0.003955 & [-0.005921, -0.002051] & 2/0/10 \\
TabICL & B8 & CRUMB & +0.009714 & [+0.005307, +0.016152] & 12/0/0 \\
TabICL & B8 & Averaging & -0.001361 & [-0.002873, -0.000015] & 5/0/7 \\
TabICL & B32 & CRUMB & +0.012741 & [+0.006566, +0.020390] & 11/0/1 \\
TabICL & B32 & Averaging & +0.000455 & [-0.000293, +0.001283] & 7/0/5 \\
Pooled secondary & B4 & CRUMB & +0.003201 & [-0.000545, +0.006783] & 16/0/8 \\
Pooled secondary & B4 & Averaging & -0.002202 & [-0.003082, -0.001185] & 8/0/16 \\
Pooled secondary & B8 & CRUMB & +0.009205 & [+0.004574, +0.014357] & 21/0/3 \\
Pooled secondary & B8 & Averaging & -0.000850 & [-0.002422, +0.000501] & 11/0/13 \\
Pooled secondary & B32 & CRUMB & +0.010652 & [+0.004053, +0.017262] & 21/0/3 \\
Pooled secondary & B32 & Averaging & +0.000662 & [-0.000158, +0.001617] & 15/0/9 \\
\end{longtable}
\endgroup

\subsection{Fresh-Holdout Post-Bank Comparisons}\label{app:fresh-pc}
For the fresh holdout, we apply the fixed PC rule, CRUMB, and same-bank probability averaging to the datasets and seeds in Appendix~\ref{app:fresh-design}. CRUMB uses the same construction as before, with the fresh-holdout unit seed. Matched query gains are averaged over seeds within dataset and then equally over the ten datasets. Table~\ref{tab:fresh-pc} reports pointwise paired dataset-bootstrap intervals, separately from the original formal-test intervals above. Backbone-specific inference is primary; secondary pooling follows Appendix~\ref{app:fresh-estimands}. Neither backbone has an interval establishing that PC improves on CRUMB here. Against averaging, the interval lies above zero for TabICL but not TabPFN.

\begin{table}[htbp]\centering\small
\caption{Fresh-holdout post-bank comparisons. Gain is comparator NLL minus PC NLL; pointwise 95\% intervals use 10,000 paired dataset-bootstrap replicates. W/T/L counts dataset effects.}
\label{tab:fresh-pc}
\begin{tabular}{@{}lrrr@{}}\toprule
Backbone / comparator & Gain & 95\% interval & W/T/L\\\midrule
TabPFN / CRUMB & +0.000303 & [\ensuremath{-}0.014014, +0.014541] & 6/0/4 \\
TabPFN / averaging & +0.005198 & [\ensuremath{-}0.000301, +0.013560] & 7/0/3 \\
TabICL / CRUMB & \ensuremath{-}0.016070 & [\ensuremath{-}0.048950, +0.011451] & 4/0/6 \\
TabICL / averaging & +0.003785 & [+0.000219, +0.009491] & 6/0/4 \\
\midrule\multicolumn{4}{l}{Secondary pooled-backbone results}\\
Pooled / CRUMB & \ensuremath{-}0.007883 & [\ensuremath{-}0.029737, +0.011203] & 5/0/5 \\
Pooled / averaging & +0.004492 & [+0.000197, +0.011437] & 7/0/3 \\
\bottomrule\end{tabular}\end{table}

\FloatBarrier
\section{Comparator Coverage}
\label{app:comparators}\label{app:closest-work}

\subsection{Comparator Definitions}\label{app:comparator-definitions}
The comparator coverage analysis evaluates PC against canonical slot 0, uniform-random expected selection, minimum-entropy selection, CRUMB, and probability averaging at B4/B8/B16/B32 for both backbones. Canonical slot 0 uses the designated bank identity and is not the development-selected fixed reference (BEST\_\allowbreak FIXED). Minimum entropy selects using candidate predictive distributions after bank inference. CRUMB constructs one context using unlabeled query-batch information, whereas PC and probability averaging use the complete evaluated prediction bank.

\paragraph{Original formal CRUMB configuration.}
We used the same project-local CRUMB implementation throughout the original formal test; no official implementation had been verified by us before that test. Within each dataset--seed unit, we standardize the preprocessed inputs using the 128-row support pool, then cluster all 256 unlabeled MCAR15 queries into 20 groups with scikit-learn K-means (k-means++ initialization, 10 restarts, Lloyd updates, 300 iterations, tolerance $10^{-4}$, and the unit's formal seed from Appendix~\ref{app:dataset-design}). 

For each nonempty query group, the Gaussian kernel bandwidth is the median positive pairwise Euclidean distance in the concatenated support and query-group rows, bounded below by $10^{-6}$ and set to 1 if none is positive. Starting empty, selection uses the SINGLETON\_MMD greedy score in Appendix~\ref{app:dataset-design}, replacing $k(x,q)$ with its average over the query group, until 64 distinct support rows are selected; score ties take the first support index. 

Queries with the same ordered context share one model fit and are predicted in batches of at most 16. Only support labels are used for fitting. Query labels are unavailable during context construction and prediction.

Both expressions use the clipping convention defined in Appendix~\ref{app:estimands}.

For uniform-random selection, we report the expected NLL, computed by averaging candidate NLLs:
\[
B^{-1}\sum_{c=1}^{B}-\log p_c(y\mid x).
\]
Probability averaging instead combines predictive probabilities before NLL is computed:
\[
-\log\!\left(B^{-1}\sum_{c=1}^{B}p_c(y\mid x)\right).
\]
Random selection uses one candidate prediction; probability averaging creates a prediction by combining probabilities. Their losses differ, and expected random-selection loss does not describe the query-harm distribution from actual random choices.

\subsection{Complete Original-Bank Comparisons}
Table~\ref{tab:comparator_coverage} reports every evaluated bank size and comparator for both backbones, including intervals crossing zero. At B16, gains over canonical slot 0, uniform-random expected selection, minimum entropy, and CRUMB have positive intervals for both backbones; superiority over averaging is not established in this original condition. The displayed pointwise intervals come from the supplementary comparator analysis. Although B16 point estimates agree with the original results, these intervals do not replace the original formal intervals in Appendix~\ref{app:predictive-centrality-design}.

Table~\ref{tab:crumb-development-selection} documents why CRUMB was selected for the original formal test. The comparison below distinguishes the actions and information available to related methods without ranking their performance.

\begin{table}[htbp]
\centering
\caption{Development-only selection of the one-context comparator. The metric is macro mean NLL: three seeds are averaged within each of 18 development datasets and datasets are weighted equally. The panel contains all ten eligible one-context methods considered before formal-test evaluation. CRUMB has the lowest development NLL for both models and was selected without using formal-test outcomes.}
\label{tab:crumb-development-selection}
\footnotesize
\renewcommand{\arraystretch}{1.15}
\setlength{\tabcolsep}{4.2pt}
\begin{tabular}{lrrcrrc}
\toprule
& \multicolumn{3}{c}{TabPFN} & \multicolumn{3}{c}{TabICL} \\
\cmidrule(lr){2-4}\cmidrule(lr){5-7}
Comparator & Dev. NLL & Rank & Selected & Dev. NLL & Rank & Selected \\
\midrule
CRUMB & 0.578118 & 1 & yes & 0.593944 & 1 & yes \\
Class-balanced KNN & 0.578724 & 2 & -- & 0.603627 & 4 & -- \\
Singleton MMD greedy & 0.581761 & 3 & -- & 0.594557 & 2 & -- \\
Standardized KNN & 0.587824 & 4 & -- & 0.602252 & 3 & -- \\
Raw KNN / LocalPFN retrieval & 0.591639 & 5 & -- & 0.606921 & 5 & -- \\
Global coverage medoid & 0.604045 & 6 & -- & 0.627387 & 6 & -- \\
Stratified random & 0.608827 & 7 & -- & 0.630972 & 8 & -- \\
Canonical slot 0 & 0.611847 & 8 & -- & 0.630655 & 7 & -- \\
Local farthest-first & 0.643103 & 9 & -- & 0.676962 & 9 & -- \\
MixturePFN approx. (inference-only) & 0.690765 & 10 & -- & 0.704482 & 10 & -- \\
\bottomrule
\end{tabular}
\end{table}

\paragraph{Relation to other context decisions.}
Retrieval constructs query-specific subsets, optimization uses labeled development outcomes, acquisition chooses labels to obtain, and stream methods manage past examples; these differ from choosing among a fixed bank (Section~\ref{sec:related-work}). Source--target transfer may use target covariates and labeled calibration data to choose anchors and predictors \citep{lin2026context}. Its average-risk safeguard is not a same-query tail guarantee. These information/action distinctions do not rank methods with different objectives.

\begin{longtable}{@{}llrrr@{}}
\caption{PC gains against all alternatives at the original bank sizes. Each cell gives gain and the supplementary pointwise 95\% interval; pooled-backbone results are secondary. Random means uniform expected selection. These intervals do not replace the original formal intervals in Appendix~\ref{app:predictive-centrality-design}.}\label{tab:comparator_coverage}\\
\toprule
Bank & Comparator & TabPFN & TabICL & Pooled \\
\midrule\endfirsthead
Bank & Comparator & TabPFN & TabICL & Pooled \\
\midrule\endhead
\bottomrule\endfoot
B4 & Averaging & \shortstack[r]{-.000449\\{}[-.002236, +.001277]} & \shortstack[r]{-.003955\\{}[-.005901, -.002086]} & \shortstack[r]{-.002202\\{}[-.003080, -.001162]} \\
\addlinespace[3pt]
B4 & Slot 0 & \shortstack[r]{+.025419\\{}[+.013144, +.039241]} & \shortstack[r]{+.028734\\{}[+.015261, +.044083]} & \shortstack[r]{+.027077\\{}[+.014754, +.040217]} \\
\addlinespace[3pt]
B4 & CRUMB & \shortstack[r]{+.003847\\{}[-.000949, +.008408]} & \shortstack[r]{+.002554\\{}[-.000790, +.006209]} & \shortstack[r]{+.003201\\{}[-.000573, +.006838]} \\
\addlinespace[3pt]
B4 & Min. entropy & \shortstack[r]{+.029908\\{}[+.018691, +.041012]} & \shortstack[r]{+.030326\\{}[+.013531, +.049077]} & \shortstack[r]{+.030117\\{}[+.017725, +.043091]} \\
\addlinespace[3pt]
B4 & Random & \shortstack[r]{+.018730\\{}[+.013522, +.024452]} & \shortstack[r]{+.016740\\{}[+.010617, +.023868]} & \shortstack[r]{+.017735\\{}[+.012161, +.023846]} \\
\addlinespace[3pt]
B8 & Averaging & \shortstack[r]{-.000340\\{}[-.002105, +.001192]} & \shortstack[r]{-.001361\\{}[-.002884, -.000012]} & \shortstack[r]{-.000850\\{}[-.002437, +.000518]} \\
\addlinespace[3pt]
B8 & Slot 0 & \shortstack[r]{+.030268\\{}[+.016959, +.044625]} & \shortstack[r]{+.035894\\{}[+.019188, +.055564]} & \shortstack[r]{+.033081\\{}[+.018641, +.049065]} \\
\addlinespace[3pt]
B8 & CRUMB & \shortstack[r]{+.008695\\{}[+.002940, +.014443]} & \shortstack[r]{+.009714\\{}[+.005268, +.016173]} & \shortstack[r]{+.009205\\{}[+.004631, +.014248]} \\
\addlinespace[3pt]
B8 & Min. entropy & \shortstack[r]{+.047381\\{}[+.030730, +.064184]} & \shortstack[r]{+.059805\\{}[+.032828, +.085403]} & \shortstack[r]{+.053593\\{}[+.035943, +.070099]} \\
\addlinespace[3pt]
B8 & Random & \shortstack[r]{+.020895\\{}[+.016126, +.026449]} & \shortstack[r]{+.023434\\{}[+.016538, +.031511]} & \shortstack[r]{+.022165\\{}[+.016808, +.027756]} \\
\addlinespace[3pt]
B16 & Averaging & \shortstack[r]{+.000675\\{}[-.000450, +.001802]} & \shortstack[r]{+.000054\\{}[-.000764, +.000759]} & \shortstack[r]{+.000365\\{}[-.000337, +.001111]} \\
\addlinespace[3pt]
B16 & Slot 0 & \shortstack[r]{+.030884\\{}[+.018179, +.044349]} & \shortstack[r]{+.038505\\{}[+.022176, +.058979]} & \shortstack[r]{+.034694\\{}[+.020670, +.050127]} \\
\addlinespace[3pt]
B16 & CRUMB & \shortstack[r]{+.009311\\{}[+.002250, +.015485]} & \shortstack[r]{+.012325\\{}[+.006843, +.019248]} & \shortstack[r]{+.010818\\{}[+.005921, +.016291]} \\
\addlinespace[3pt]
B16 & Min. entropy & \shortstack[r]{+.065651\\{}[+.044756, +.086452]} & \shortstack[r]{+.085061\\{}[+.051027, +.118033]} & \shortstack[r]{+.075356\\{}[+.051822, +.097418]} \\
\addlinespace[3pt]
B16 & Random & \shortstack[r]{+.023109\\{}[+.016557, +.030288]} & \shortstack[r]{+.028053\\{}[+.019465, +.037971]} & \shortstack[r]{+.025581\\{}[+.018705, +.033188]} \\
\addlinespace[3pt]
B32 & Averaging & \shortstack[r]{+.000869\\{}[-.000232, +.002199]} & \shortstack[r]{+.000455\\{}[-.000291, +.001294]} & \shortstack[r]{+.000662\\{}[-.000155, +.001660]} \\
\addlinespace[3pt]
B32 & Slot 0 & \shortstack[r]{+.030134\\{}[+.017937, +.042592]} & \shortstack[r]{+.038921\\{}[+.021101, +.060198]} & \shortstack[r]{+.034528\\{}[+.020487, +.050511]} \\
\addlinespace[3pt]
B32 & CRUMB & \shortstack[r]{+.008562\\{}[-.000958, +.016327]} & \shortstack[r]{+.012741\\{}[+.006496, +.020284]} & \shortstack[r]{+.010652\\{}[+.004195, +.017190]} \\
\addlinespace[3pt]
B32 & Min. entropy & \shortstack[r]{+.083350\\{}[+.061319, +.104863]} & \shortstack[r]{+.107850\\{}[+.066186, +.147769]} & \shortstack[r]{+.095600\\{}[+.068206, +.120636]} \\
\addlinespace[3pt]
B32 & Random & \shortstack[r]{+.023583\\{}[+.016431, +.031312]} & \shortstack[r]{+.029683\\{}[+.020024, +.040476]} & \shortstack[r]{+.026633\\{}[+.018550, +.035526]} \\
\end{longtable}

\FloatBarrier
\section{Candidate-Bank and Operating-Condition Sensitivities}
\label{app:conditional}

We designed these analyses after examining the original formal outcomes. They reuse the same 12 datasets to study how PC's gains change with the input condition and candidate bank. All intervals are supplementary and pointwise. Each paired comparison uses predictions from the same inference environment.

\subsection{Input-condition sensitivity}

NO\_ADDED\_MCAR removes only the added mask, retaining native missingness. Table~\ref{tab:condition_gains} reports absolute method gains; Table~\ref{tab:condition_gains_changes} reports paired changes from MCAR15. TabPFN's change against averaging is positive, while the other change intervals cross zero. Different within-backbone significance outcomes do not test a difference between backbones.

\begin{longtable}{@{}llrr@{}}
\caption{PC gains by input condition. Each entry gives the gain and its supplementary pointwise 95\% interval. Pooled rows remain secondary.}\label{tab:condition_gains}\\
\toprule
Backbone & Setting & Versus averaging & Versus CRUMB \\
\midrule\endfirsthead
Backbone & Setting & Versus averaging & Versus CRUMB \\
\midrule\endhead
\bottomrule\endfoot
TabPFN & MCAR15 & \shortstack[r]{+0.000675\\{}[-0.000472, +0.001789]} & \shortstack[r]{+0.009311\\{}[+0.002155, +0.015537]} \\
\addlinespace[3pt]
TabPFN & No added mask & \shortstack[r]{+0.001856\\{}[+0.000295, +0.003852]} & \shortstack[r]{+0.007894\\{}[+0.000898, +0.012791]} \\
\addlinespace[3pt]
TabICL & MCAR15 & \shortstack[r]{+0.000054\\{}[-0.000751, +0.000745]} & \shortstack[r]{+0.012325\\{}[+0.006966, +0.019259]} \\
\addlinespace[3pt]
TabICL & No added mask & \shortstack[r]{+0.000105\\{}[-0.000802, +0.000931]} & \shortstack[r]{+0.014885\\{}[+0.007520, +0.022089]} \\
\addlinespace[3pt]
Pooled & MCAR15 & \shortstack[r]{+0.000365\\{}[-0.000343, +0.001119]} & \shortstack[r]{+0.010818\\{}[+0.005830, +0.016192]} \\
\addlinespace[3pt]
Pooled & No added mask & \shortstack[r]{+0.000980\\{}[-0.000167, +0.002353]} & \shortstack[r]{+0.011390\\{}[+0.006435, +0.015999]} \\
\end{longtable}

\begin{table}[htbp]
\centering
\caption{Change in PC's gain over the named comparison method when moving from the reference to the modified setting. Positive values mean a larger relative gain. Intervals are pointwise 95\% intervals.}\label{tab:condition_gains_changes}
\begin{tabular}{@{}l>{\raggedright\arraybackslash}p{0.24\textwidth}lrr@{}}
\toprule
Backbone & Change & Comparator & Change in gain & 95\% interval \\
\midrule
TabPFN & No-added minus MCAR15 & Averaging & +0.001181 & [+0.000380, +0.002313] \\
TabPFN & No-added minus MCAR15 & CRUMB & -0.001417 & [-0.005811, +0.003394] \\
TabICL & No-added minus MCAR15 & Averaging & +0.000050 & [-0.000853, +0.000973] \\
TabICL & No-added minus MCAR15 & CRUMB & +0.002559 & [-0.001505, +0.006328] \\
\bottomrule
\end{tabular}
\end{table}

\subsection{Candidate-bank construction sensitivity}

The original B16 bank contains nine non-random and seven stratified-random candidates. Identity-resampled banks keep these counts while changing which candidate identities are selected. High-random banks instead use two non-random and fourteen stratified-random candidates. We evaluate the original bank and ten repetitions of each alternative construction. PC and averaging are recomputed for each subset, and subset repetitions are averaged within dataset before bootstrap resampling. A comparison with canonical slot 0 is included only when the subset contains that slot.

TabICL's high-random construction reduces comparative gain against both alternatives, but its absolute averaging-comparison interval still crosses zero. TabPFN's paired changes and both models' identity-resampling changes are unresolved. Counts and selection frequencies characterize these subsets, not a causal mechanism or invariance to composition.

Table~\ref{tab:construction_gains} reports absolute gains under each construction and Table~\ref{tab:construction_gains_changes} the paired changes from the original bank.

\begin{longtable}{@{}llrr@{}}
\caption{PC gains by candidate construction. Each entry gives the gain and its supplementary pointwise 95\% interval. Pooled rows remain secondary.}\label{tab:construction_gains}\\
\toprule
Backbone & Setting & Versus averaging & Versus CRUMB \\
\midrule\endfirsthead
Backbone & Setting & Versus averaging & Versus CRUMB \\
\midrule\endhead
\bottomrule\endfoot
TabPFN & High-random & \shortstack[r]{+0.000455\\{}[-0.000809, +0.001809]} & \shortstack[r]{+0.006354\\{}[-0.004769, +0.014609]} \\
\addlinespace[3pt]
TabPFN & Identity sample & \shortstack[r]{+0.000824\\{}[-0.000050, +0.001755]} & \shortstack[r]{+0.009630\\{}[+0.001605, +0.016514]} \\
\addlinespace[3pt]
TabPFN & Original & \shortstack[r]{+0.000675\\{}[-0.000458, +0.001791]} & \shortstack[r]{+0.009311\\{}[+0.002160, +0.015516]} \\
\addlinespace[3pt]
TabICL & High-random & \shortstack[r]{-0.000789\\{}[-0.002089, +0.000415]} & \shortstack[r]{+0.009815\\{}[+0.003808, +0.016838]} \\
\addlinespace[3pt]
TabICL & Identity sample & \shortstack[r]{-0.000328\\{}[-0.001230, +0.000502]} & \shortstack[r]{+0.012066\\{}[+0.006702, +0.018889]} \\
\addlinespace[3pt]
TabICL & Original & \shortstack[r]{+0.000054\\{}[-0.000757, +0.000779]} & \shortstack[r]{+0.012325\\{}[+0.006923, +0.019311]} \\
\addlinespace[3pt]
Pooled & High-random & \shortstack[r]{-0.000167\\{}[-0.001389, +0.001040]} & \shortstack[r]{+0.008085\\{}[+0.000826, +0.014754]} \\
\addlinespace[3pt]
Pooled & Identity sample & \shortstack[r]{+0.000248\\{}[-0.000499, +0.001006]} & \shortstack[r]{+0.010848\\{}[+0.005380, +0.016544]} \\
\addlinespace[3pt]
Pooled & Original & \shortstack[r]{+0.000365\\{}[-0.000346, +0.001114]} & \shortstack[r]{+0.010818\\{}[+0.005859, +0.016310]} \\
\end{longtable}

\begin{longtable}{@{}lp{0.24\textwidth}lrr@{}}
\caption{Change in PC's gain over the named comparison method when moving from the reference to the modified setting. Positive values mean a larger relative gain. Intervals are pointwise 95\% intervals.}\label{tab:construction_gains_changes}\\
\toprule
Backbone & Change & Comparator & Change in gain & 95\% interval \\
\midrule\endfirsthead
Backbone & Change & Comparator & Change in gain & 95\% interval \\
\midrule\endhead
\bottomrule\endfoot
TabPFN & Identity minus original & Averaging & +0.000149 & [-0.000570, +0.000790] \\
TabPFN & High-random minus original & Averaging & -0.000220 & [-0.001188, +0.000447] \\
TabPFN & Identity minus original & CRUMB & +0.000319 & [-0.000896, +0.001525] \\
TabPFN & High-random minus original & CRUMB & -0.002957 & [-0.007619, +0.000460] \\
TabICL & Identity minus original & Averaging & -0.000383 & [-0.000757, +0.000068] \\
TabICL & High-random minus original & Averaging & -0.000844 & [-0.001656, -0.000167] \\
TabICL & Identity minus original & CRUMB & -0.000260 & [-0.001102, +0.000835] \\
TabICL & High-random minus original & CRUMB & -0.002510 & [-0.004708, -0.000601] \\
\end{longtable}

\FloatBarrier
\section{Alternative Use of the Same Support Pool}
\label{app:full-support}
Full support uses all 128 labeled support examples in one B1/K128 context; PC and averaging use B16/K64, and CRUMB uses K64. No method receives additional labeled data. Table~\ref{tab:full_support_complete} retains all twelve backbone--condition--comparator comparisons; gain is comparator NLL minus full-support NLL.

All four intervals against CRUMB are positive. Against either PC or averaging, only TabPFN under NO\_ADDED\_MCAR has a positive interval; the other three cross zero. Thus full support is a relevant alternative, but these comparisons neither hold $K$ fixed nor establish a runtime advantage.
\begin{longtable}{@{}lllll@{}}
\caption{Using the same 128 labeled support examples in different ways. Full support puts all examples in one context (B1/K128); PC and averaging use 16 contexts of 64 examples (B16/K64), and CRUMB uses K64. Positive gain means lower NLL for full support. Intervals are pointwise 95\% intervals.}\label{tab:full_support_complete}\\
\toprule
Backbone & Condition & Comparator & Gain & 95\% interval \\
\midrule\endfirsthead
Backbone & Condition & Comparator & Gain & 95\% interval \\
\midrule\endhead
\bottomrule\endfoot
TabPFN & MCAR15 & CRUMB & +0.014614 & [+0.003003, +0.029163] \\
TabPFN & MCAR15 & PC & +0.005302 & [-0.002431, +0.015642] \\
TabPFN & MCAR15 & Averaging & +0.005978 & [-0.002341, +0.017285] \\
TabPFN & No added MCAR & CRUMB & +0.017794 & [+0.006440, +0.033100] \\
TabPFN & No added MCAR & PC & +0.009900 & [+0.000062, +0.023321] \\
TabPFN & No added MCAR & Averaging & +0.011756 & [+0.001026, +0.027057] \\
TabICL & MCAR15 & CRUMB & +0.023336 & [+0.006676, +0.049453] \\
TabICL & MCAR15 & PC & +0.011011 & [-0.006842, +0.039005] \\
TabICL & MCAR15 & Averaging & +0.011065 & [-0.007318, +0.039422] \\
TabICL & No added MCAR & CRUMB & +0.030973 & [+0.012417, +0.060065] \\
TabICL & No added MCAR & PC & +0.016088 & [-0.004737, +0.050326] \\
TabICL & No added MCAR & Averaging & +0.016193 & [-0.004694, +0.050811] \\
\end{longtable}

\FloatBarrier

\FloatBarrier
\section{Query-Wise Reliability}
\label{app:reliability}
Harm is $h=L_{\rm PC}-L_{\rm comparator}$: positive values indicate increased query loss. Table~\ref{tab:harm_backbone} reports ordinary and $>0.05$ harm rates, P95, and mean harm at or above the empirical 90th percentile, including ties. For each setting, backbone, and comparator, matched query harms are pooled over datasets and seeds before computing quantiles; secondary pooled rows additionally pool the two backbones. These are not averages of cellwise quantiles. Original B16 predictions received backbone-specific summaries in the later supplementary analysis.

The single-call CVaR90 in Appendix~\ref{app:single-call} instead averages the largest $\lceil0.10n\rceil$ harms; the two tail estimators can differ at ties (Appendix~\ref{app:reliability-estimands}). The 0.05 threshold is operational, not application-specific. Query counts do not increase the number of independent datasets, and these descriptive summaries establish neither safety guarantees nor calibration. Lower mean loss can coexist with harm on many queries.
\begin{longtable}{@{}lllllll@{}}
\caption{Query-level loss increases for each model and setting. Original B16 predictions are summarized in a later supplementary analysis; pooled rows combine both backbones as a secondary summary. Rates are proportions; P95 and the mean harm at or above the 90th percentile are in NLL units.}\label{tab:harm_backbone}\label{tab:harm_pooled}\\
\toprule
Backbone & Setting & Comparator & P(h>0) & P(h>0.05) & P95 & q90 tail \\
\midrule\endfirsthead
Backbone & Setting & Comparator & P(h>0) & P(h>0.05) & P95 & q90 tail \\
\midrule\endhead
\bottomrule\endfoot
TabPFN & B16 MCAR15 & Averaging & 0.280382 & 0.050890 & 0.050681 & 0.074796 \\
TabPFN & B16 MCAR15 & CRUMB & 0.548069 & 0.215929 & 0.228032 & 0.284471 \\
TabPFN & B64 MCAR15 & Averaging & 0.185221 & 0.034614 & 0.037508 & 0.050830 \\
TabPFN & B64 MCAR15 & CRUMB & 0.547309 & 0.221788 & 0.240402 & 0.300171 \\
TabPFN & B16 no added & Averaging & 0.269531 & 0.045356 & 0.043915 & 0.062649 \\
TabPFN & B16 no added & CRUMB & 0.537760 & 0.204753 & 0.204991 & 0.250381 \\
TabICL & B16 MCAR15 & Averaging & 0.291775 & 0.057726 & 0.057386 & 0.084847 \\
TabICL & B16 MCAR15 & CRUMB & 0.546115 & 0.206272 & 0.237399 & 0.284657 \\
TabICL & B64 MCAR15 & Averaging & 0.207465 & 0.041341 & 0.044127 & 0.065270 \\
TabICL & B64 MCAR15 & CRUMB & 0.552192 & 0.217556 & 0.242964 & 0.297621 \\
TabICL & B16 no added & Averaging & 0.279080 & 0.060221 & 0.060224 & 0.090485 \\
TabICL & B16 no added & CRUMB & 0.556424 & 0.204427 & 0.218990 & 0.267097 \\
\midrule
Pooled & B16 MCAR15 & Averaging & 0.286079 & 0.054308 & 0.054480 & 0.079978 \\
Pooled & B16 MCAR15 & CRUMB & 0.547092 & 0.211100 & 0.232130 & 0.284615 \\
Pooled & B64 MCAR15 & Averaging & 0.196343 & 0.037977 & 0.041400 & 0.058242 \\
Pooled & B64 MCAR15 & CRUMB & 0.549750 & 0.219672 & 0.241677 & 0.299124 \\
Pooled & B16 no added & Averaging & 0.274306 & 0.052789 & 0.052715 & 0.076810 \\
Pooled & B16 no added & CRUMB & 0.547092 & 0.204590 & 0.209542 & 0.258716 \\
\end{longtable}

\subsection{Fresh-Holdout Query-Wise Harm}\label{app:fresh-harm}
Table~\ref{tab:fresh-harm} reports how often PC increases query loss on the fresh holdout. Each backbone contributes 5,120 matched queries across ten datasets and two seeds. The rates pool these observations; they are descriptive summaries, not tests using queries as independent dataset replicates. Secondary pooled rates combine the two backbones with equal weight.

\begin{table}[htbp]\centering\small
\caption{Percentage of fresh-holdout queries on which PC increases loss relative to each comparison method. Harm is PC NLL minus comparator NLL.}
\label{tab:fresh-harm}
\begin{tabular}{@{}llrr@{}}\toprule
Backbone & Comparator & $h>0$ & $h>0.05$\\\midrule
TabPFN & CRUMB & 58.40\% & 33.93\%\\
TabICL & CRUMB & 59.30\% & 33.87\%\\
TabPFN & Same-bank averaging & 31.21\% & 8.75\%\\
TabICL & Same-bank averaging & 33.77\% & 10.33\%\\
\midrule
Pooled (secondary) & CRUMB & 58.85\% & 33.90\%\\
Pooled (secondary) & Same-bank averaging & 32.49\% & 9.54\%\\
\bottomrule\end{tabular}\end{table}
\FloatBarrier

\FloatBarrier
\section{Computational Cost and Implementation Scope}
\label{app:compute}
Tables~\ref{tab:bank16-absolute-compute} and~\ref{tab:predictive-centrality-secondary-compute} report the original formal-test measurements, not fresh-holdout timings: one 32 GB vGPU, 12 Intel Xeon Platinum 8352V vCPUs, 62 GB RAM, PyTorch 2.5.1, Python 3.12, CUDA 12.4, and Ubuntu 22.04. Calls and time average seeds within each of 24 dataset--backbone cells, then average cells; peak VRAM takes the maximum. Bank time/calls sum candidate runs, whereas bank peak memory takes their maximum. Wall time uses the recorded duration or, if unavailable, fitting plus prediction-and-alignment time; peak memory falls back to incremental peak only when the recorded peak is unavailable.

The 99.6-fold call and 103.2-fold time ratios are implementation-specific. TabPFN candidate inference used batch size one, whereas one-context prediction could batch queries sharing a context. PC and averaging reuse the same bank predictions, but selection and aggregation costs need not coincide. Supplementary runs lack controlled matched-hardware timing and cannot establish full-support runtime relative to K64, or worker speedups.
\begin{table}[htbp]
\centering
\caption{Measured cost of evaluating Bank-16 relative to one-context CRUMB in our original implementation. Calls and time are averaged over three seeds within each of the 24 dataset--model combinations, then over those combinations. Average call counts can therefore be non-integer. Peak VRAM is the maximum across combinations. The absolute values give ratios of 99.6 for prediction calls and 103.2 for wall-clock time.}
\label{tab:bank16-absolute-compute}
\footnotesize
\renewcommand{\arraystretch}{1.15}
\setlength{\tabcolsep}{4pt}
\begin{tabular}{lrrr}
\toprule
Quantity & One-context CRUMB & Bank-16 post-bank & Ratio \\
\midrule
Physical predict calls & 26.917 & 2679.861 & 99.6$\times$ \\ 
Wall-clock (s) & 7.729405 & 797.949530 & 103.2$\times$ \\ 
Peak VRAM (MiB) & 197.2 & 198.6 & 1.01$\times$ \\ 
\bottomrule
\end{tabular}
\end{table}

\begin{table}[htbp]
\centering
\caption{Original formal-test PC performance and the cost of computing its candidate bank. NLL is primary; accuracy and macro one-vs-rest AUROC are secondary. Calls and time use the averaging described in Table~\ref{tab:bank16-absolute-compute}, and peak VRAM is the maximum across combinations. Averaging reuses the bank predictions, whereas CRUMB constructs one context using an unlabeled query batch.}
\label{tab:predictive-centrality-secondary-compute}
\footnotesize
\renewcommand{\arraystretch}{1.15}
\setlength{\tabcolsep}{4pt}
\begin{tabular}{rrrrrrr}
\toprule
Bank & Selected NLL & Accuracy & Macro AUROC & Physical calls & Wall-clock (s) & Peak VRAM (MiB) \\
\midrule
4  & 0.456496 & 0.815104 & 0.734430 & 777.5  & 225.4  & 196.2 \\
8  & 0.450492 & 0.817980 & 0.742180 & 1591.9 & 475.4  & 198.6 \\
16 & 0.448878 & 0.818034 & 0.746134 & 2679.9 & 797.9  & 198.6 \\
32 & 0.449045 & 0.817708 & 0.745628 & 4855.9 & 1427.4 & 198.6 \\
\bottomrule
\end{tabular}
\end{table}

\FloatBarrier

\FloatBarrier
\section{Evidence Across Models, Budgets, and Decision Rules}\label{app:revision}
These additional analyses ask whether the two main comparisons change with backbone, data, information, or budget. Comparisons specified before their own evaluation are distinguished from later exploratory analyses; none is described as publicly preregistered. Unless stated otherwise, gains are comparator minus method NLL, seeds are averaged within dataset, datasets receive equal weight, and intervals use 10,000 dataset-bootstrap draws (seed 20260918). Oracle references and recovery denominators remain distinct.

\subsection{Coverage and implementation}
The added backbones are TabPFN-3.5 (\texttt{tabpfn} 9.2.0, weights \texttt{tabpfn-v3.5-20260909}) and TabICLv2 (\texttt{tabicl} 2.2.0, checkpoint \texttt{tabicl-classifier-v2-20260212}). Inference uses four estimators, float32, the original seed rule, and package defaults otherwise. Each new backbone inherits its family's development reference before evaluation. The earlier 20 fresh and 36 formal units are reused without new splits. Ten additional CC18 datasets are positions 11--20 of the original seeded selection order: climate-model-simulation-crashes, GesturePhaseSegmentation, numerai28.6, jm1, breast-w, analcatdata\_authorship, MiceProtein, connect-4, credit-approval, and kr-vs-kp. The higher-dimensional group is madelon ($d=500$), nomao ($d=118$), and semeion ($d=256$). Both groups use seeds 2026102001/02 and the 128 source/128 support/256 query design, giving 35 datasets and 82 units at pool 128.

For the 22 datasets eligible for pool 1,024 (53 units), extension follows the original deterministic row ordering, appending unused rows after the query block. Source rows, query rows, preprocessing, and the original support prefix are unchanged. This is the executed construction, replacing the initial stratified-extension proposal before those results. The original two models also have $K64$ outputs; all four have $K256$ outputs. Full-support arms use 4/16 estimators; canonical-context arms use 4/64. All planned earlier small- and 1,024-pool full-support tasks were ultimately completed, including the new-model 106/106 pairs.

Four anchor reruns on V100 reproduced three cells bit-for-bit. Original formal TabPFN v2 differed by more than $10^{-2}$, so its V100 rerun supplies the same-platform reference. Other larger-budget and full-support runs used A100/V100S, and their comparisons with earlier bank outputs remain cross-platform. Rerunning slot 0 measures stochastic and numerical perturbation rather than isolating hardware alone. New 3,072-row comparisons group each unit--model's bank and comparison arms on its assigned runtime; historical physical-device identifiers are incomplete, so runtime names alone cannot certify physical continuity. Concurrent wall times are not isolated latency measurements.

TabPFN v2's real-data continuation pretraining includes pendigits, connect-4 and BNG(breast-w). A post-hoc exclusion sensitivity changes its additional-CC18 P2--random gain from $+9.0$ [$+1.8,+16.1$] to $+11.3$ [$+3.9,+18.4$] pp. This does not prove the absence of other pretraining overlap. TabPFN-3.5 and TabICLv2 report synthetic-only pretraining.

\subsection{Do stronger rules explain apparent routing gains?}\label{app:router-fixed-rule}
The additional-CC18 data support positive P2--random conversion on four backbones in pointwise intervals, but PC--CRUMB is positive with an excluding-zero interval only for TabICLv2 (Table~\ref{tab:rev-replication}). The high-dimensional group has only three independent datasets; its backbone ordering and the all-model PC criteria do not hold. Fresh P2--random and formal PC--CRUMB have positive pointwise intervals on all four backbones; high-dimensional TabPFN-3.5 PC--average is also positive, with lower bound 0.000031. None of these statements implies simultaneous support.

\begin{table}[t]\centering\small
\caption{Primary endpoints on new models and new data (pool 128, $K=64$). P2 conversion minus random is in percentage points among bank-positive queries; the other entries are NLL gains.}\label{tab:rev-replication}
\begin{tabular}{llcccc}\toprule
Data & Endpoint & TabPFN v2 & TabPFN-3.5 & TabICL & TabICLv2\\\midrule
Fresh (10 ds) & P2 $-$ random & $+8.9$ & $+8.0$ & $+8.7$ & $+10.7$\\
& PC $-$ averaging & $+0.005$ & $+0.003$ & $+0.004$ & $-0.001$\\
Formal (12 ds) & PC $-$ CRUMB & $+0.010$ & $+0.009$ & $+0.012$ & $+0.044$\\
& PC $-$ averaging & $+0.001$ & $+0.000$ & $+0.000$ & $-0.001$\\
Additional CC18 (10 ds) & P2 $-$ random & $+9.0$ & $+7.7$ & $+12.6$ & $+15.1$\\
& PC $-$ averaging & $+0.002$ & $+0.004$ & $+0.001$ & $+0.002$\\
& PC $-$ CRUMB & $+0.004$ & $+0.008$ & $-0.002$ & $+0.035$\\
& Raw Oracle Headroom & $0.262$ & $0.231$ & $0.281$ & $0.356$\\
High-dim (3 ds) & P2 $-$ random & $+12.7$ & $+15.7$ & $+12.5$ & $+14.5$\\
& PC $-$ averaging & $+0.001$ & $+0.004$ & $-0.005$ & $-0.006$\\
& Raw Oracle Headroom & $0.420$ & $0.314$ & $0.393$ & $0.566$\\\bottomrule
\end{tabular}\\[2pt]
{\footnotesize Point estimates are descriptive; pointwise support is stated in the text. Under Holm correction across the 24 designated contrasts of the later experiments, P2 $-$ random survives on both TabICL models and PC $-$ CRUMB survives on TabICLv2.}
\end{table}

\begin{table}[t]\centering\small
\caption{Fixed-rule comparison on the ten fresh datasets, using both seeds. Pointwise 95\% intervals. Rule identity is fixed, but CBKNN constructs a context separately for each query.}\label{tab:strong-fixed-fresh}
\begin{tabular}{lcc}\toprule
Backbone & CBKNN $-$ development reference & P2 $-$ CBKNN\\\midrule
TabPFN v2 & $+0.0431$ [$+0.0010$, $+0.0996$] & $+0.0001$ [$-0.0005$, $+0.0009$]\\
TabPFN-3.5 & $+0.0458$ [$+0.0008$, $+0.1060$] & $-0.0003$ [$-0.0010$, $+0.0002$]\\
TabICL v1 & $+0.0681$ [$+0.0266$, $+0.1156$] & $-0.0003$ [$-0.0008$, $+0.0001$]\\
TabICLv2 & $+0.0364$ [$+0.0102$, $+0.0643$] & $+0.0004$ [$-0.0016$, $+0.0026$]\\
\bottomrule\end{tabular}
\end{table}

Table~\ref{tab:strong-fixed-fresh} separates rule preference from assignment. On the additional CC18 data, CBKNN--reference gains are approximately $-0.0016/-0.0002$ for TabPFN and $+0.0351/+0.0501$ for TabICL, with only the last interval excluding zero: reference transfer is heterogeneous.

\paragraph{Learning before inference.}
M0 fixes CBKNN. M1 uses the 16-slot one-hot identity and log class/feature counts; M2 additionally uses nearest distance, mean distance, class-coverage distance, missing source classes, and their within-query ranks and z-scores. A gradient-boosted regressor has 300 iterations, learning rate 0.05, 31 leaf nodes, and random state 0. It predicts candidate NLL minus the bank-mean NLL; the selected candidate minimizes that prediction. Candidate TFM predictions are not routing features. M1 cannot vary the rule across queries with the same dataset descriptors. The primary fit uses fresh/formal/high-dimensional development data and tests on the ten additional CC18 datasets. Their earlier fixed-policy results were known, but they did not enter router fitting or hyperparameter/threshold selection. TabICL v1 lacks 36 formal diagnostic files, leaving 13 development datasets/26 units; the other backbones use 25/62. Auxiliary leave-one-dataset-out and 1,024-pool results are descriptive.

\begin{table}[t]\centering\small
\caption{Query-conditioned routing versus fixed-rule and identity-only controls. The first four rows use ten datasets excluded from fitting; the last uses the later twelve-dataset targeted test. Gains are comparator minus M2 NLL with pointwise 95\% dataset-bootstrap intervals. The positive TabICL v1 interaction interval in the first test does not survive the four-backbone sensitivity analysis.}\label{tab:router-main}
\begin{tabular}{lcc}\toprule
Evaluation/backbone & M2 versus fixed CBKNN & M2 versus identity-only\\\midrule
TabPFN v2 & $+0.0095$ [$+0.0038$, $+0.0156$] & $+0.0039$ [$-0.0041$, $+0.0120$]\\
TabPFN-3.5 & $+0.0017$ [$-0.0118$, $+0.0146$] & $-0.0024$ [$-0.0182$, $+0.0109$]\\
TabICL v1 & $+0.0120$ [$+0.0005$, $+0.0245$] & $+0.0115$ [$+0.0003$, $+0.0239$]\\
TabICLv2 & $-0.0133$ [$-0.0347$, $+0.0065$] & $-0.0060$ [$-0.0303$, $+0.0163$]\\
Later TabICL v1 & $+0.0045$ [$-0.0093$, $+0.0181$] & $-0.0041$ [$-0.0160$, $+0.0079$]\\
\bottomrule\end{tabular}
\end{table}

Table~\ref{tab:router-main} reports the primary contrasts and Table~\ref{tab:router-controls} the additional controls. The specified M2--M0 criterion (positive pointwise CI on at least two backbones) is met on two; the M2--M1 positive-point-estimate criterion (at least three) is met on only two. The latter is the more direct identity-versus-interaction control. An additional four-backbone sensitivity uses 98.75\% percentile-bootstrap intervals for M2--M1: all cross zero. This later sensitivity does not replace the original tests; the no-class-coverage ablation is descriptive.

\begin{table}[t]\centering\small
\caption{Additional pre-inference controls on the ten router-held-out CC18 datasets. M1 improvements quantify candidate-identity preferences, not query-specific assignment. Pointwise 95\% dataset-bootstrap intervals.}\label{tab:router-controls}
\begin{tabular}{lcc}\toprule
Backbone & M1 $-$ M0 & P2 $-$ M0\\\midrule
TabPFN v2 & $+0.0056$ [$+0.0000$, $+0.0133$] & $+0.0005$ [$-0.0002$, $+0.0013$]\\
TabPFN-3.5 & $+0.0041$ [$+0.0008$, $+0.0083$] & $-0.0001$ [$-0.0003$, $+0.0001$]\\
TabICL v1 & $+0.0005$ [$-0.0016$, $+0.0036$] & $+0.0006$ [$-0.0002$, $+0.0018$]\\
TabICLv2 & $-0.0073$ [$-0.0192$, $+0.0022$] & $+0.0001$ [$-0.0005$, $+0.0007$]\\
\bottomrule\end{tabular}
\end{table}

\subsection{Does the interaction signal transfer?}\label{app:router-transfer}
\begin{figure}[t]\centering
\includegraphics[page=6,trim=0 78bp 0 0,clip,width=\textwidth]{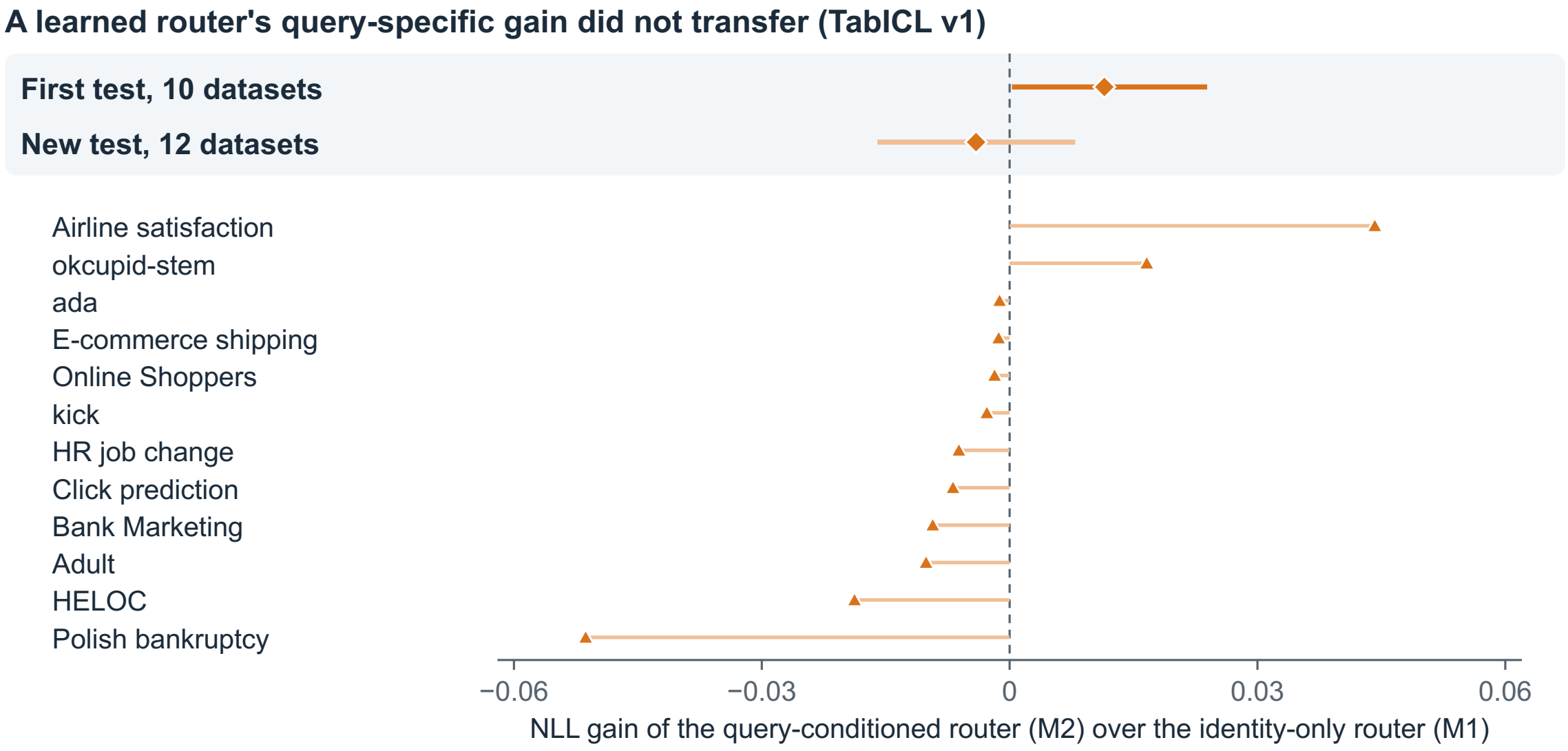}
\caption{TabICL v1 query-interaction transfer. Diamonds show dataset-equal M2--M1 gains and pointwise 95\% paired dataset-bootstrap intervals for the earlier and targeted tests. Triangles show all twelve targeted-test dataset means after averaging two seeds; they have no dataset-specific confidence bars. The earlier positive interval crosses zero after the four-backbone multiplicity sensitivity. All targeted datasets were excluded from router fitting, but three share source families with earlier project studies.}\label{fig:router-transfer}
\end{figure}
A targeted repetition was specified after observing the TabICL v1 signal, before its later outcomes were scored. It uses 12 datasets, two seeds (2026110601/02), pool 128/$K64$, and the unchanged M1/M2 development fitting, features, and hyperparameters above. All 24 sets of router choices were saved before query-label evaluation on 7 November 2026. Methods were not adjusted using these outcomes. The mean NLLs are M0 $0.472886$, M1 $0.464304$, and M2 $0.468372$. M2--M1 is $-0.004068$ [$-0.016003,+0.007935$], W/T/L $2/0/10$ at a $\pm0.001$ tie range. M2--M0 is $+0.004514$ [$-0.009308,+0.018143$]; M1--M0 is $+0.008582$ [$+0.000738,+0.018579$]. The latter comparisons are secondary and pointwise. Table~\ref{tab:transfer-datasets} retains every dataset effect.

M2 differs from M1 on 84.77\% of queries. Against M1 its harm/severe-harm ($>0.05$)/mean seedwise P95 are 46.32\%/20.75\%/0.229471; against M0, 52.26\%/23.97\%/0.237905. M1 fixes CBKNN on five datasets and SINGLETON\_MMD on seven. The aggregate interval does not establish transferable gain or universal inferiority, and separate study intervals do not test a between-study difference.

\paragraph{Independence and original comparisons.}
These twelve datasets are excluded from router fitting, but Adult, Bank Marketing, and Online Shoppers share source families with earlier project evaluations. Name/schema normalization in the earlier selection check missed those links; row-level overlap has not been established. All twelve remain in the specified analysis, with no outcome-dependent exclusion. The targeted M2--M1 comparison does not replace the earlier four-backbone hypotheses: P2--CBKNN CI containing zero or absolute gain below 0.005; PC--averaging equivalence within $\pm0.01$ using 90\% intervals on all four; positive averaging--CBKNN-E64 95\% intervals on at least three; and positive CBKNN--reference point estimates on at least three. The other backbones' incomplete predictions do not resolve those hypotheses, and larger-budget extensions are not treated as completed evidence.

\begin{table}[t]\centering\small
\caption{Targeted TabICL v1 transfer: dataset-equal M2--M1 NLL gains, after averaging the two seeds within each dataset. OpenML IDs identify the evaluated versions; dataset effects are descriptive, not separate significance tests.}\label{tab:transfer-datasets}
\begin{tabular}{lrrlrr}\toprule
Dataset & ID & Gain & Dataset & ID & Gain\\\midrule
Bank Marketing & 1461 & $-0.009302$ & Airline satisfaction & 46920 & $+0.044204$\\
Adult & 1590 & $-0.010112$ & E-commerce shipping & 46924 & $-0.001326$\\
ada & 41156 & $-0.001217$ & HELOC & 46932 & $-0.018774$\\
kick & 41162 & $-0.002757$ & HR job change & 46935 & $-0.006141$\\
Click prediction & 42733 & $-0.006853$ & Online Shoppers & 46947 & $-0.001819$\\
okcupid-stem & 42734 & $+0.016603$ & Polish bankruptcy & 46950 & $-0.051318$\\
\bottomrule\end{tabular}
\end{table}

\subsection{Does selecting outperform aggregation or stronger resource use?}\label{app:large-budget}
For 1,024/$K256$ versus 128/$K64$, the paired changes in Table~\ref{tab:rev-budget} combine pool and context-size effects. Same-bank averaging improves by 0.09--0.13 NLL across the reported model-specific subsets, while headroom decreases. At fixed $K64$, expanding only the pool gives the opposite headroom direction on the two original backbones. These are different contrasts, not conflicting estimates of one factor.

\begin{table}[t]\centering\small
\caption{Change from pool 128, $K=64$ to pool 1024, $K=256$ (paired by unit). Original models: 14 fresh and formal datasets; new models: all 22 datasets with at least 1{,}408 rows.}\label{tab:rev-budget}
\begin{tabular}{lcccc}\toprule
Change & TabPFN v2 & TabPFN-3.5 & TabICL & TabICLv2\\\midrule
Averaging NLL & $-0.096^{*}$ & $-0.093^{*}$ & $-0.129^{*}$ & $-0.093^{*}$\\
Raw Oracle Headroom & $-0.059^{*}$ & $-0.030$ & $-0.050^{*}$ & $-0.125^{*}$\\
PC $-$ CRUMB & $-0.005$ & $-0.004$ & $+0.007$ & $-0.042^{*}$\\
PC $-$ averaging & $-0.001$ & $+0.001$ & $-0.000$ & $+0.001$\\
P2 $-$ random (pp) & $+18.0^{*}$ & $+13.6^{*}$ & -- & $+2.7$\\\bottomrule
\end{tabular}\\[2pt]
{\footnotesize $^{*}$95\% interval excludes zero. --: not available, because the original formal TabICL outputs do not store pre-inference selections.}
\end{table}

On the same GPU, full support with four estimators beats canonical-context E4/E64 on all four models at both earlier budgets. Averaging--canonical E64 gains are 0.033--0.068 at pool 128 (all four survive the 24-contrast Holm analysis of the later experiments) and 0.025--0.039 at pool 1,024, winning 21--22 of 22 datasets. This is evidence against estimator count alone explaining the comparison; it does not prove matched runtime or an advantage over every fixed rule. Complete 1,024-pool full-E4--averaging gains are $+0.0187$ [$-0.0055,+0.0458$], $+0.0226$ [$-0.0017,+0.0485$], $+0.0059$ [$-0.0142,+0.0207$], and $+0.0086$ [$-0.0223,+0.0411$] in model order. An earlier incomplete new-model subset suggested a positive interval for TabPFN-3.5; the complete result does not.

The larger-budget design has nested pools and six configurations: 1,024/$K256$, 2,048/$K256$, 2,048/$K512$, 3,072/$K512$, 3,072/$K1024$, and 1,024/$K512$. Its primary scope is the first seed of 13 datasets, comparing 1,024/$K256$ with 3,072/$K512$; all 104 unit--model--configuration tasks in that scope are complete. Bank-16 and five companion arms are required: full E4, canonical E4/E64, CBKNN-E64, and reference-E64. The broader two-seed six-configuration design is incomplete. The analysis uses a saved completed-output set, retaining exact dataset/seed/query/class/model matching; partial jobs are excluded from pairs.

At 3,072/$K512$ (Table~\ref{tab:large-budget-main}), PC--averaging meets the specified two-new-backbone equivalence criterion, but averaging--CBKNN-E64 fails the at-least-three-backbone positive-CI criterion (one of four). Table~\ref{tab:large-budget-controls} adds the 90\% equivalence intervals, P2 control, and harm; Table~\ref{tab:budget-factor-pairs} separates joint from single-factor budget changes. Incomplete fixed-factor subsets remain exploratory.

\begin{table}[t]\centering\small
\caption{Primary large-budget controls. The PC--average interval is 90\% for the specified equivalence test; P2--CBKNN intervals are pointwise 95\%. Harm columns are percentages for PC versus average, average versus CBKNN-E64, and full versus average, respectively.}\label{tab:large-budget-controls}
\begin{tabular}{lccc}\toprule
Backbone & PC $-$ average CI90 & P2 $-$ CBKNN gain [CI95] & Harm (\%)\\\midrule
TabPFN v2 & [$ +0.00069$, $+0.00572$] & $+0.0005$ [$-0.0001$, $+0.0015$] & 25.5 / 73.3 / 28.5\\
TabPFN-3.5 & [$ -0.00067$, $+0.00533$] & $-0.0005$ [$-0.0011$, $+0.0000$] & 26.0 / 66.0 / 30.6\\
TabICL v1 & [$ -0.00086$, $+0.00361$] & $-0.0002$ [$-0.0011$, $+0.0006$] & 25.7 / 71.8 / 31.7\\
TabICLv2 & [$ -0.00109$, $+0.00553$] & $+0.0002$ [$-0.0002$, $+0.0007$] & 24.1 / 63.2 / 33.3\\
\bottomrule\end{tabular}
\end{table}

\begin{table}[t]\centering\small
\caption{Completed budget pairs, first seed. Entries are later minus earlier averaging NLL, so negative means improvement. Each row uses its own matched dataset set; incomplete fixed-factor subsets are exploratory. Counts refer to independent datasets, not queries.}\label{tab:budget-factor-pairs}
\begin{tabular}{lccc}\toprule
Backbone & Pool/$K$ change & Datasets & $\Delta$ NLL [95\% CI]\\\midrule
TabPFN v2 & 1024/256 $\to$ 3072/512 & 13 & $-0.0259$ [$-0.0400$, $-0.0131$]\\
TabPFN v2 & 1024/256 $\to$ 1024/512 & 9 & $-0.0145$ [$-0.0279$, $-0.0036$]\\
TabPFN-3.5 & 1024/256 $\to$ 3072/512 & 13 & $-0.0254$ [$-0.0424$, $-0.0119$]\\
TabICL v1 & 1024/256 $\to$ 3072/512 & 13 & $-0.0260$ [$-0.0416$, $-0.0119$]\\
TabICL v1 & 1024/256 $\to$ 2048/256 & 11 & $-0.0114$ [$-0.0184$, $-0.0052$]\\
TabICL v1 & 1024/256 $\to$ 1024/512 & 13 & $-0.0153$ [$-0.0271$, $-0.0052$]\\
TabICL v1 & 2048/256 $\to$ 2048/512 & 11 & $-0.0099$ [$-0.0171$, $-0.0029$]\\
TabICL v1 & 1024/512 $\to$ 2048/512 & 11 & $-0.0042$ [$-0.0103$, $+0.0012$]\\
TabICL v1 & 2048/512 $\to$ 3072/512 & 11 & $-0.0075$ [$-0.0135$, $-0.0023$]\\
TabICLv2 & 1024/256 $\to$ 3072/512 & 13 & $-0.0229$ [$-0.0379$, $-0.0103$]\\
\bottomrule\end{tabular}
\end{table}

\subsection{Learning after bank inference}\label{app:postbank}
A leave-one-dataset-out boosted regressor (same hyperparameters as above) uses candidate confidence, entropy, margin, JS distance to the average, centrality and rank, probability/agreement for the bank-average class, query disagreement and average entropy, dataset log class/feature counts, and slot identity. The target is candidate loss minus probability-averaging loss. LEARNED selects its minimum; LEARNED\_SWITCH falls back to averaging unless the predicted increment is favorable. No held-out labels enter selection. Across 35 datasets, LEARNED--averaging gains are $+0.0071$ [$-0.0068,+0.0243$], $+0.0006$ [$-0.0086,+0.0121$], $+0.0012$ [$-0.0214,+0.0252$], and $-0.0140$ [$-0.0314,+0.0007$].  Its development-reference-to-Oracle gap closure is 8--15\%.

The positive control uses eight $k$-means cluster contexts and eight stratified-random contexts, pool 1,024/$K64$, on 22 datasets/53 units per backbone. Each cluster context takes the nearest 64 support rows, exchanging farthest rows to enforce at least two per class. The learned selector retains the preceding \emph{post-bank prediction features} and adds standardized centroid distance and rank. It is not a pure pre-inference router. Descriptive LEARNED--average gains with pointwise intervals are $+0.0593$ [$+0.0088,+0.1239$], $+0.0474$ [$+0.0107,+0.0963$], $+0.0628$ [$+0.0007,+0.1389$], and $+0.0255$ [$-0.0132,+0.0701$]. Nearest-centroid selection does not establish an averaging advantage and is negative on TabICLv2 ($-0.0795$ [$-0.1218,-0.0430$]). Changing the bank, pool, and features together does not isolate geometry or demonstrate a superior standard-bank method.

\subsection{Does conservative switching identify risk?}\label{app:conservative-router}
M3 follows M2 only when predicted candidate gain over CBKNN exceeds $\tau$. Nested leave-one-dataset-out predictions on the original development sources select $\tau$ from $\{0,.0025,.005,.01,.02,.05\}$ by dataset-equal NLL, with more conservative tie-breaking; testing uses the same ten datasets excluded from fitting. Selected values are $0,.01,.05,.05$ in model order. Rate-matched random fallback returns to CBKNN on the same $k$ of $n$ eligible M2-deviating queries per unit. Its exact expected loss is $(k/n)L_{\rm CBKNN}+(1-k/n)L_{\rm M2}$ on eligible queries. Its interval reflects dataset sampling, not a realized random-fallback harm distribution.

\begin{table}[t]\centering\small
\caption{Conservative switching on the ten router-held-out datasets. Gains favor M3; intervals are pointwise 95\% dataset-bootstrap. The positive random-fallback contrast on TabPFN v2 is only 0.000195 NLL and is within the dataset tie range on all ten datasets.}\label{tab:conservative-comparisons}
\begin{tabular}{lccc}\toprule
Backbone & M3 $-$ M2 & M3 $-$ CBKNN & M3 $-$ random fallback\\\midrule
TabPFN v2 & \shortstack{$-0.0001$\\{}[$-0.0003$, $+0.0001$]} & \shortstack{$+0.0095$\\{}[$+0.0037$, $+0.0155$]} & \shortstack{$+0.0002$\\{}[$+0.0001$, $+0.0003$]}\\
\addlinespace[3pt]
TabPFN-3.5 & \shortstack{$-0.0064$\\{}[$-0.0133$, $-0.0017$]} & \shortstack{$-0.0046$\\{}[$-0.0161$, $+0.0047$]} & \shortstack{$-0.0036$\\{}[$-0.0085$, $+0.0001$]}\\
\addlinespace[3pt]
TabICL v1 & \shortstack{$-0.0138$\\{}[$-0.0247$, $-0.0045$]} & \shortstack{$-0.0018$\\{}[$-0.0053$, $+0.0010$]} & \shortstack{$-0.0024$\\{}[$-0.0040$, $-0.0008$]}\\
\addlinespace[3pt]
TabICLv2 & \shortstack{$+0.0055$\\{}[$-0.0089$, $+0.0223$]} & \shortstack{$-0.0078$\\{}[$-0.0192$, $+0.0001$]} & \shortstack{$-0.0033$\\{}[$-0.0117$, $+0.0017$]}\\
\bottomrule\end{tabular}
\end{table}

\begin{table}[t]\centering\small
\caption{M2/M3 query harm relative to fixed CBKNN, and M3 switching frequency. P95 is computed within each seed unit before averaging within and across datasets, not from a pooled query distribution.}\label{tab:conservative-harm}
\begin{tabular}{lcccc}\toprule
Backbone & Harm $>0$ & Harm $>0.05$ & Mean P95 & M3 switch\\\midrule
TabPFN v2 & 0.492 / 0.480 & 0.231 / 0.228 & 0.3218 / 0.3208 & 0.949\\
TabPFN-3.5 & 0.499 / 0.245 & 0.224 / 0.094 & 0.3197 / 0.1678 & 0.440\\
TabICL v1 & 0.511 / 0.097 & 0.228 / 0.037 & 0.2981 / 0.0576 & 0.166\\
TabICLv2 & 0.526 / 0.054 & 0.277 / 0.014 & 0.5165 / 0.0073 & 0.077\\
\bottomrule\end{tabular}
\end{table}

Tables~\ref{tab:conservative-comparisons} and~\ref{tab:conservative-harm} report the comparisons and harm rates. The specified harm-reduction criterion is met (four backbones); the random-fallback mechanism criterion and positive-CBKNN-gain criterion, each requiring at least two, are both unmet (one each). The risk-classifier extension is secondary: on TabPFN v2 it is worse than basic M3 by $-0.0080$ [$-0.0128,-0.0039$], and it does not consistently establish gains over CBKNN. Reduced switching alone must not be interpreted as successful risk identification.

\subsection{Interpretive checks and unresolved claims}
\paragraph{Metrics and aggregation.}
A descriptive algorithm-selection summary uses the development-fixed reference, $\mathrm{SBS}_{\rm dev}$, and query-wise Oracle, VBS. Gap closure divides the dataset-averaged gain by the dataset-averaged $L(\mathrm{SBS}_{\rm dev})-L(\mathrm{VBS})$, not the mean of ratios. This is not the raw reference-slot headroom or bank-mean selection-gain denominator. Saved predictions also give accuracy, multiclass Brier (sum over classes), and 15-bin top-label ECE. ECE is first computed per seed and then averaged; a later pooled-query sensitivity is distinct because ECE is nonlinear. At pool 128, P2/CBKNN comparisons for TabICL v1 have 23 datasets due to missing formal selections, while other post-bank methods have 35; full-support metric summaries there use the 22 fresh/formal datasets. Pool 1,024 has 22 datasets/53 units per model. These are descriptive metric comparisons, not additional independent replications.

\paragraph{Optimism, noise, and multiplicity.}
Best-fixed selection loses 34--57\% of its in-sample advantage on held-out queries, and the top 10\% of queries carry 39--44\% of headroom. Hindsight headroom therefore overstates what even a perfectly chosen fixed rule would deliver on new queries.

The Holm correction across 24 additional contrasts retains averaging--canonical E64 on all four backbones, additional-CC18 P2--random on both TabICL backbones, and PC--CRUMB on TabICLv2. It does not establish broad full-support--averaging or learned-switch--averaging superiority. Other unmet criteria include PC--CRUMB on every additional/high-dimensional backbone; the high-dimensional family ordering and small PC--average increments; a smaller old-model PC--CRUMB gain at larger budget; a learned-switch increment below 0.005 on every model (TabPFN v2 point estimate $+0.0077$, interval crossing zero). The newer router's interaction-count criterion, its targeted repetition, conservative switching's mechanism criterion, and the stronger large-budget fixed-rule criterion are likewise not supported as specified. These failures restrict the scientific claim and are retained alongside favorable results.

\FloatBarrier
\section{Feature-Dimension Context Construction}\label{app:icrm}
\subsection{Motivation, construction, and implementation}
Under MCAR15, 15\% of query predictor cells are masked and imputed from source-fit medians (numeric) or modes (categorical) before inference; support rows are unmasked. In the supplementary input-condition study (Appendix~\ref{app:conditional}), the same queries were also predicted without the added mask. On those caches (twelve datasets, three seeds, two original backbones, pool 128), the added mask increases full-support NLL by 0.028 (TabICL v1) and 0.038 (TabPFN v2) on average, with five or six of twelve datasets above 0.02 and splice reaching 0.18. This descriptive analysis prompted the study below.

For query $q$ with masked set $M_q$, ICRM replaces the support values in columns $M_q$ by the imputation constants of those columns, which equal the query's own imputed values. Queries sharing a mask share one forward pass with four estimators. Under 15\% independent masking almost every query has its own mask, so the number of forward passes is close to the number of queries. In the TabPFN releases used here, a preprocessing step removes features that are constant in the context, so ICRM is exactly inference on the query's observed features. TabICL has no such step; the neutralized columns remain constant. A CPU test of a cheaper variant that groups masks and neutralizes the union of each group's masked columns showed that, with 16 or 32 groups, it would discard 63\% or 41\% of observed cells; it was not run.

\subsection{Comparators}
All arms run in one process with one predictor and model seed; repeated full-support runs reproduce cached predictions exactly. \emph{Full} uses the complete pool with four estimators; \emph{Full-16} uses sixteen. \emph{MASKAUG} masks support cells with a label-free 15\% hash and imputes them as in the query; it is not specific to the query. \emph{NaN-mask} uses the same support mask but writes NaN in masked support and query cells, so TabPFN's native missing-value indicator can be learned in context. \emph{NaN-query} writes NaN only in query cells. \emph{Clean} predicts queries without the added mask and is a non-deployable reference.

\subsection{Chronology and data}
ICRM was designed on two development units (Diabetes130US and students-dropout, pool 3,072). Its prespecified pilot rule required gains on both units and failed because one unit had no recoverable loss. Validation then used the eleven remaining datasets of the larger-budget study (second seed first, later the first seed), pool 1,024, with rules fixed before ICRM outcomes for each thread were evaluated. The earlier pool-128 analysis of MCAR damage had included three of these datasets (coil2000, NATICUSdroid, Bank Customer Churn); all eleven were included by a fixed rule. A prespecified mixture of ICRM and full support was specified after the second-seed results were known and tested on the first seed: it was worse than ICRM by $-0.016$ [$-0.031,-0.003$] (TabPFN v2). The NaN-mask control was specified after the main validation, with an equivalence margin of $\pm0.01$ NLL fixed before its outcomes were evaluated.

\subsection{Results}
\begin{table}[t]\centering\small
\caption{Feature-dimension context construction under MCAR15 (pool 1,024; eleven datasets; seeds averaged within dataset; pointwise 95\% dataset-bootstrap intervals). Positive gains favor ICRM. Recovery divides the summed NLL gain over full support by the summed increase in full-support NLL from masking the queries (masked minus unmasked). GPU ratio is the median over units of ICRM to full-support GPU time. NaN-masking requires a native missing-value indicator and was run on the TabPFN backbones only.}\label{tab:icrm-main}
\setlength{\tabcolsep}{4pt}
\begin{tabular}{lccccc}\toprule
Backbone (seeds) & ICRM $-$ full & ICRM $-$ MASKAUG & ICRM $-$ NaN-mask & Recov. & GPU\\\midrule
TabPFN v2 (2) & \shortstack{$+0.048$\\{}[$+0.015$, $+0.090$]} & \shortstack{$+0.032$\\{}[$+0.016$, $+0.052$]} & \shortstack{$+0.030$\\{}[$+0.014$, $+0.050$]} & 0.80 & 16$\times$\\
\addlinespace[3pt]
TabPFN-3.5 (2) & \shortstack{$+0.056$\\{}[$+0.018$, $+0.112$]} & \shortstack{$+0.038$\\{}[$+0.018$, $+0.067$]} & \shortstack{$+0.013$\\{}[$+0.004$, $+0.025$]} & 0.81 & 32$\times$\\
\addlinespace[3pt]
TabICL v1 (2) & \shortstack{$+0.048$\\{}[$+0.017$, $+0.093$]} & \shortstack{$+0.033$\\{}[$+0.015$, $+0.055$]} & -- & 0.82 & 31$\times$\\
\addlinespace[3pt]
TabICLv2 (1) & \shortstack{$+0.052$\\{}[$+0.021$, $+0.092$]} & \shortstack{$+0.034$\\{}[$+0.015$, $+0.058$]} & -- & 0.84 & 55$\times$\\
\bottomrule\end{tabular}
\end{table}

Table~\ref{tab:icrm-main} reports per-backbone results and Table~\ref{tab:icrm-datasets} per-dataset effects. Averaging all seven model--seed runs within dataset gives ICRM $-$ full $= +0.051$ [$+0.018,+0.096$] (nine of eleven datasets improve), ICRM $-$ MASKAUG $= +0.034$ [$+0.017,+0.055$], and an unconditional recovery of 0.81 of the total MCAR loss ($+0.063$ [$+0.030,+0.105$]). Leaving out one dataset at a time gives means from $+0.032$ (without pendigits) to $+0.056$. On TabPFN v2, NaN-query is worse than full on both seeds ($-0.012$ and $-0.020$), as expected when the indicator never appears in context. On the two TabPFN backbones, NaN-mask improves on full by $+0.031$ [$+0.004,+0.070$] and on MASKAUG by $+0.014$ [$+0.006,+0.023$]; ICRM improves on NaN-mask by $+0.021$ [$+0.010,+0.034$] (90\% interval [$+0.012,+0.032$]), on both backbones separately and on nine of eleven datasets (two ties). NaN-mask recovers 47\% of the MCAR loss and ICRM 81\%.

\begin{table}[htbp]\centering\small
\caption{Per-dataset effects, averaged over model--seed runs (seven for ICRM and full; four TabPFN runs for NaN-mask). Harm and help are shares of queries worse or better than full by more than 0.01 NLL.}\label{tab:icrm-datasets}
\begin{tabular}{lccccc}\toprule
Dataset & ICRM $-$ full & Clean $-$ full & ICRM $-$ NaN-mask & Harmed & Helped\\\midrule
pendigits & $+0.243$ & $+0.244$ & $+0.060$ & 0.03 & 0.59\\
optdigits & $+0.086$ & $+0.092$ & $+0.031$ & 0.05 & 0.37\\
GesturePhaseSegmentation & $+0.075$ & $+0.079$ & $+0.056$ & 0.35 & 0.61\\
nomao & $+0.062$ & $+0.065$ & $+0.014$ & 0.10 & 0.42\\
NATICUSdroid & $+0.036$ & $+0.052$ & $+0.011$ & 0.16 & 0.32\\
churn & $+0.032$ & $+0.063$ & $+0.021$ & 0.25 & 0.38\\
connect-4 & $+0.011$ & $+0.056$ & $+0.032$ & 0.45 & 0.45\\
Bank Customer Churn & $+0.010$ & $+0.028$ & $+0.001$ & 0.34 & 0.24\\
jm1 & $+0.010$ & $+0.012$ & $+0.009$ & 0.29 & 0.52\\
numerai28.6 & $-0.000$ & $-0.001$ & $+0.001$ & 0.25 & 0.24\\
coil2000 & $-0.002$ & $-0.001$ & $-0.000$ & 0.25 & 0.17\\
\bottomrule\end{tabular}
\end{table}

\paragraph{Mechanism checks (descriptive).} On the second seed of TabPFN v2 and TabICL v1, the per-query ICRM gain is positively rank-correlated with the number of masked cells in 8 and 10 of 11 datasets; the quarter of queries with the most masked cells gains $+0.080$/$+0.086$ NLL, against $+0.025$/$+0.016$ for the quarter with the fewest. A descriptive check at pool 3,072 (TabPFN v2, five fixed-order datasets) gives ICRM $-$ full $= +0.078$ (four of five improve) and a total MCAR loss of $+0.097$, compared with $+0.056$ and $+0.071$ on the same datasets at pool 1,024.

\subsection{Follow-up controls: correspondence, matched cost, longer contexts}
Three further analyses, specified after the validation above and before their own outcomes were evaluated, reuse the validation datasets and are not independent holdouts.

\paragraph{Mismatched-column control.} For query $i$, the context neutralizes the columns masked in query $i-1$ (cyclically), while the query keeps its own imputed values. Forward passes, whole-column structure, and dataset-level column-deletion frequencies equal those of ICRM, but the number of columns dropped for an individual query can change, and the mismatched context both removes columns the query observes and keeps columns it lacks. The comparison therefore contrasts matched with mismatched construction; it does not decompose ICRM's gain over full support into separate causes. On TabPFN v2 and TabICL v1 (two seeds, eleven datasets; four runs averaged within dataset), the mismatched construction is worse than full support, $-0.014$ [$-0.027,-0.007$] (ten of eleven datasets worse), and ICRM is better than it by $+0.063$ [$+0.024,+0.117$] (eleven of eleven), with $+0.065$ and $+0.060$ on the two backbones separately. In a post-hoc check restricted to the 14\% of queries whose own and borrowed masks have the same number of columns, ICRM remains better by $+0.050$ [$+0.019,+0.094$] (ten of eleven datasets, one tie); it is $+0.055$ and $+0.074$ when the borrowed mask drops more or fewer columns. Repeated full-support predictions differ from the cached ones by at most $1.4\times10^{-4}$ in probability because four processes shared the GPU.

\paragraph{Cost-matched comparison.} On the second seed, alternatives were given approximately ICRM's measured GPU time. For TabPFN v2 (median seconds per unit: ICRM 105), full support with 64 estimators (79) and an average of sixteen NaN-masked contexts (94) were run; for TabPFN-3.5 (ICRM 170), 128 estimators (112) and thirty-two NaN-masked contexts (140). More estimators improve full support by $+0.002$ on both backbones. ICRM improves on the NaN-masked ensemble by $+0.020$ [$+0.008,+0.036$] on TabPFN v2 and by $+0.010$ [$-0.0002,+0.021$] (90\% interval [$+0.001,+0.019$]) on TabPFN-3.5, where the prespecified rule returns no decision: the difference is not established, and the interval exceeds the $\pm0.01$ equivalence margin. The stronger control was chosen after seeing mean NLL, which favors the control.

\paragraph{Contexts of 10,240 rows (descriptive).} For the six larger-budget datasets with enough rows (second seed), TabICLv2 and TabPFN-3.5 were run with a 10,240-row support, with ICRM on the first 64 queries only. Table~\ref{tab:icrm-big} reports dataset means. The loss from query masking is larger than at 1,024 rows, ICRM recovers most of it on the evaluated queries, and single-pass masking controls recover more than they do at 1,024 rows. Full support does not improve on averaging four disjoint 2,560-row quarters of the same support under masked queries, mainly because of pendigits. With six datasets, one of them a development dataset without recoverable loss, these are observations rather than tests.

\begin{table}[htbp]\centering\small
\caption{Support of 10,240 rows, six datasets, second seed; mean NLL differences (positive favors the first-named method). ICRM rows use the first 64 queries; NaN-mask needs a native missing-value indicator.}\label{tab:icrm-big}
\begin{tabular}{lcc}\toprule
Quantity & TabICLv2 & TabPFN-3.5\\\midrule
Clean $-$ full (total MCAR loss) & $+0.091$ & $+0.098$\\
Full $-$ average of four quarters & $-0.010$ & $-0.005$\\
MASKAUG $-$ full & $+0.053$ & $+0.067$\\
NaN-mask $-$ full & -- & $+0.079$\\
ICRM $-$ full (64 queries) & $+0.082$ & $+0.086$\\
Clean $-$ full (same 64 queries) & $+0.091$ & $+0.098$\\
\bottomrule\end{tabular}
\end{table}

\subsection{Cost and unresolved questions}
Median ICRM-to-full GPU-time ratios are 16$\times$, 32$\times$, 31$\times$, and 55$\times$ for TabPFN v2, TabPFN-3.5, TabICL v1, and TabICLv2 (median 152 versus 5.5 seconds per unit on TabPFN); NaN-mask costs the same as full. Whether ICRM beats a cost-matched NaN-masked ensemble is unresolved on TabPFN-3.5 and untested on the TabICL backbones, which have no missing-value indicator. Missingness in this study is synthetic MCAR; the confirmation in Appendix~\ref{app:icrm-confirm} covers MAR, MNAR, masked supports, and native missingness.

\subsection{Confirmation on new datasets and native missingness}\label{app:icrm-confirm}
We specified and dated the confirmation study before evaluation. We chose the datasets before running any model on the new data and finalized the evaluation code before accessing query labels. It uses TabPFN-3.5 and TabICLv2 and compares ICRM with four cheaper ways of handling missing values: median/mode imputation (the default in the classification experiments), the same with missingness indicators, iterative imputation, and the backbone's native NaN handling. Each control was ensembled until its measured GPU time reached at least 0.75 of ICRM's (at most 128 members); 26 of 208 controls, mostly on TabICLv2, did not reach that level and are kept, which favors ICRM. Queries are drawn only from rows with at least one missing value.

\paragraph{Primary test: native missingness, support as is.} Thirteen OpenML tables with native missing values, two seeds, 2,048 support rows sampled with their natural missingness, and 256 queries per seed (Table~\ref{tab:icrm-h1}). Every point estimate favors the cheaper control. The prespecified decision is that cheap handling suffices on both backbones (non-inferiority within $+0.01$ at Bonferroni-corrected level: all four controls on TabPFN-3.5, two on TabICLv2); ICRM is not established to be worse.

\begin{table}[htbp]\centering\small
\caption{Native missingness, cost-matched: NLL(control) $-$ NLL(ICRM), positive favors ICRM; 95\% dataset-bootstrap intervals; datasets favoring ICRM out of 13.}\label{tab:icrm-h1}
\begin{tabular}{lcc}\toprule
Control & TabPFN-3.5 & TabICLv2\\\midrule
Median/mode & $-0.014$ [$-0.028$, $+0.000$], 4 & $-0.008$ [$-0.026$, $+0.009$], 3\\
With indicators & $-0.019$ [$-0.039$, $+0.001$], 4 & $-0.014$ [$-0.035$, $+0.006$], 4\\
Iterative & $-0.011$ [$-0.027$, $+0.005$], 5 & $-0.005$ [$-0.021$, $+0.010$], 3\\
Native NaN & $-0.017$ [$-0.036$, $+0.001$], 2 & $-0.014$ [$-0.033$, $+0.005$], 2\\
\bottomrule\end{tabular}
\end{table}

\paragraph{Secondary analyses.} With supports restricted to complete rows (eight tables with enough of them), the comparison is inconclusive on both backbones (for example $+0.001$ [$-0.009,+0.012$] and $+0.002$ [$-0.012,+0.017$] against median imputation). For each dataset and seed, we chose the largest available support size among 4,096, 8,192, 16,384, and 32,768 rows for which a single pass with native NaN handling took no longer than ICRM. Three dataset--seed combinations on TabPFN-3.5 had no feasible size. The NLL difference (larger support minus ICRM) was $-0.035$ [$-0.065,-0.006$] on TabPFN-3.5 (eleven tables) and $-0.040$ [$-0.074,-0.006$] on TabICLv2 (twelve tables).

\paragraph{Synthetic masking on complete tables (descriptive).} Ten tables without native missing values (tables produced by synthetic data generators were excluded before any run), TabPFN-3.5, one seed (Table~\ref{tab:icrm-partb}). With complete supports and masked queries, point estimates favor ICRM over the cost-matched native-NaN control under every mechanism, although the MAR interval includes zero. Against a stronger control that also inserts NaNs into the support at the query's missing rate, the four differences are $+0.003$ to $+0.022$, with the MCAR 5\% and MAR intervals crossing zero. When we masked both support and query, the interval included zero.

\begin{table}[htbp]\centering\small
\caption{Synthetic masking, TabPFN-3.5: NLL(control) $-$ NLL(ICRM) against cost-matched native NaN handling and against median imputation; datasets favoring ICRM. The MAR mechanism produced no missing value on one dataset.}\label{tab:icrm-partb}
\begin{tabular}{lccc}\toprule
Condition & Native NaN & ICRM better & Median\\\midrule
Query only, MCAR 5\% & $+0.010$ [$+0.003$, $+0.017$] & 8/10 & $+0.122$\\
Query only, MCAR 30\% & $+0.039$ [$+0.009$, $+0.069$] & 9/10 & $+0.305$\\
Query only, MAR 15\% & $+0.030$ [$-0.001$, $+0.060$] & 7/9 & $+0.252$\\
Query only, MNAR 15\% & $+0.019$ [$+0.004$, $+0.035$] & 10/10 & $+0.384$\\
Support and query, MCAR 15\% & $+0.002$ [$-0.009$, $+0.012$] & 5/10 & $+0.018$\\
\bottomrule\end{tabular}
\end{table}

The pattern depends on whether the support contains missing values rather than on the mechanism. A plausible but untested explanation is that a support with missing values lets the model learn in context what a missing entry implies, information ICRM removes along with the column.

\FloatBarrier
\section{Large Pools and Tuned Trees}\label{app:scale}
\subsection{Protocol and chronology}
Both studies were designed after the main results, the larger-budget study, and the feature-dimension study were known. We specified and dated each study before its own runs. The evaluation code accessed query labels only after the predictions were saved. Earlier comparisons had already used outcomes for the reused queries.

\paragraph{Large pools.} For each eligible dataset, we used its first two seeds. The datasets were bank-marketing, nomao, adult, numerai28.6, connect-4, kick, Click\_prediction\_small, okcupid-stem, customer satisfaction in airlines, Diabetes130US, and HR analytics at 16,384 rows; numerai28.6, connect-4, kick, customer satisfaction in airlines, and Diabetes130US at 65,536 rows. Source rows, queries, the MCAR15 mask, and the source-fit preprocessing are those of the existing unit; the additional support rows are the next rows of the unit's original random order, and the source, query, and existing support features were checked to be identical before any run. Contexts have $K=1{,}024$ rows at both pools so that only the pool changes. Arms: the sixteen-candidate bank, Oracle, uniform random choice, the reference policy, P1--P3, PC, averaging, CBKNN (fixed in advance as the strong rule), CRUMB at 16,384 rows only, and full support (all rows in one context, four estimators). All 64 planned evaluations were completed. Table~\ref{tab:scale-main} reports the prespecified comparisons. Runs shared one GPU with other jobs, so times are not reported as costs.

\paragraph{Tuned trees.} LightGBM 4.7.0, XGBoost 3.4.1, and CatBoost 1.2.10 were run on CPUs with native categorical handling (CatBoost without feature combinations, \texttt{max\_ctr\_complexity}$=1$, because its default made the search infeasible). For each training set and learner, the default fit and the best of 30 random configurations (one fixed sampler seed; learning rate, number of trees, depth or leaves, minimum child size, row and column subsampling, and L1/L2 regularization) were fit; configurations were chosen by stratified 5-fold cross-validated log loss on the training rows (3 folds above 10,000 rows) and refit on all of them. The ``best tree'' is the tuned learner with the lowest cross-validated loss. Training rows are the TFMs' labeled support; queries are the same queries, imputed exactly as the TFMs saw them, except for the native-missingness tables, where trees use their own missing-value handling. TFM numbers are reused from saved predictions; no TFM was rerun.

\subsection{Complete large-pool results}
\begin{table}[htbp]\centering\small
\caption{NLL differences for Figures~\ref{fig:scale} and~\ref{fig:trees}, with equal dataset weights and pointwise 95\% dataset-bootstrap intervals. Positive values favor the second method. A compares 1,024-row contexts at pools of 16,384 and 65,536 (11 and 5 datasets, two seeds). B uses the tree chosen by training-set cross-validation. The first five rows cover 34, 22, 13, 11 and 5 datasets, respectively, with native missingness at 2,048 rows. The last two use the same five additional tables and 200 queries per table. At 128 and 1,024 rows, $K=64$ and $256$, respectively.}\label{tab:scale-main}
\setlength{\tabcolsep}{2pt}\footnotesize
\nicetable
\renewcommand{\ci}[3]{\shortstack{$#1$\\{\scriptsize\color{FigMuted}$[#2,#3]$}}}
\renewcommand{\cis}[3]{\shortstack{$\mathbf{#1}$\\{\scriptsize\color{FigInk}$[#2,#3]$}}}
\renewcommand{\arraystretch}{1.45}
\begin{tabular*}{\textwidth}{@{\extracolsep{\fill}}lcccc@{}}\toprule
\thead\multicolumn{5}{l}{\textbf{A. NLL differences at large pools}}\\
\tband Difference & TabPFN-3.5, 16k & TabICLv2, 16k & TabPFN-3.5, 65k & TabICLv2, 65k\\\midrule\addlinespace[3pt]
Random $-$ P2 & \ci{-0.001}{-0.015}{+0.013} & \ci{+0.000}{-0.015}{+0.016} & \ci{+0.002}{-0.017}{+0.031} & \ci{+0.006}{-0.011}{+0.031}\\
CBKNN $-$ P2 & \ci{+0.0005}{-0.0008}{+0.0019} & \ci{+0.0009}{-0.0006}{+0.0027} & \ci{+0.0001}{-0.0024}{+0.0018} & \ci{+0.0008}{-0.0020}{+0.0046}\\
Reference $-$ CBKNN & \cis{-0.015}{-0.027}{-0.002} & \ci{-0.001}{-0.017}{+0.015} & \ci{-0.011}{-0.033}{+0.016} & \ci{+0.004}{-0.015}{+0.037}\\
Average $-$ PC & \cis{+0.0007}{+0.0001}{+0.0012} & \ci{-0.0004}{-0.0013}{+0.0008} & \ci{+0.0006}{-0.0007}{+0.0024} & \ci{-0.0004}{-0.0028}{+0.0023}\\
Average $-$ full & \ci{-0.001}{-0.020}{+0.012} & \ci{-0.004}{-0.015}{+0.004} & \ci{-0.017}{-0.081}{+0.027} & \ci{-0.017}{-0.065}{+0.013}\\
Reference $-$ Oracle & $0.145$ & $0.184$ & $0.155$ & $0.210$\\
\midrule
\thead\multicolumn{5}{l}{\textbf{B. Best tuned tree minus TFM arm (positive favors the TFM)}}\\
\tband Pool & Full, TabPFN-3.5 & Full, TabICLv2 & Average, TabPFN-3.5 & Average, TabICLv2\\\midrule\addlinespace[3pt]
128 & \cis{+0.041}{+0.027}{+0.057} & \ci{+0.021}{-0.000}{+0.043} & \cis{+0.029}{+0.016}{+0.042} & \cis{+0.029}{+0.013}{+0.046}\\
1,024 & \cis{+0.025}{+0.011}{+0.041} & \cis{+0.015}{+0.001}{+0.031} & \ci{+0.003}{-0.020}{+0.028} & \ci{+0.007}{-0.020}{+0.031}\\
2,048, native NaN & \cis{+0.025}{+0.006}{+0.053} & \cis{+0.009}{+0.001}{+0.020} & -- & --\\
16,384 & \ci{-0.008}{-0.031}{+0.007} & \cis{-0.014}{-0.029}{-0.003} & \ci{-0.006}{-0.016}{+0.001} & \cis{-0.010}{-0.020}{-0.002}\\
65,536 & \ci{-0.014}{-0.085}{+0.038} & \ci{-0.014}{-0.064}{+0.020} & \ci{+0.003}{-0.004}{+0.011} & \ci{+0.002}{-0.001}{+0.006}\\
16,384, other five & \cis{+0.007}{+0.001}{+0.014} & \ci{+0.003}{-0.012}{+0.013} & -- & --\\
65,536, other five & \cis{+0.013}{+0.007}{+0.021} & \ci{+0.002}{-0.003}{+0.008} & -- & --\\
\bottomrule\end{tabular*}
\end{table}

\begin{table}[htbp]\centering\small
\caption{Large pools: dataset-equal mean NLL per arm. The best fixed rule chosen on these outcomes (descriptive only, never used in a verdict) is SINGLETON\_MMD at 16,384 rows and RAW\_KNN at 65,536. Recovered share is (reference $-$ arm)/(reference $-$ Oracle) of the dataset means.}\label{tab:scale-full}
\begin{tabular}{lcccc}\toprule
Arm & TabPFN-3.5, 16k & TabICLv2, 16k & TabPFN-3.5, 65k & TabICLv2, 65k\\\midrule
Full support & 0.4031 & 0.4097 & 0.4581 & 0.4587\\
Averaging & 0.4018 & 0.4056 & 0.4414 & 0.4420\\
PC & 0.4011 & 0.4060 & 0.4408 & 0.4424\\
P1 & 0.4031 & 0.4138 & 0.4448 & 0.4535\\
P2 & 0.4169 & 0.4244 & 0.4590 & 0.4627\\
P3 & 0.4169 & 0.4245 & 0.4590 & 0.4629\\
CBKNN & 0.4174 & 0.4253 & 0.4591 & 0.4635\\
Reference & 0.4025 & 0.4242 & 0.4482 & 0.4679\\
Random choice & 0.4161 & 0.4245 & 0.4611 & 0.4689\\
CRUMB & 0.4106 & 0.4175 & -- & --\\
Oracle & 0.2579 & 0.2400 & 0.2931 & 0.2583\\
Best tuned tree & 0.3955 & 0.3955 & 0.4442 & 0.4442\\
\midrule
Recovered, averaging & 0.5\% & 10.1\% & 4.4\% & 12.4\%\\
Recovered, PC & 1.0\% & 9.9\% & 4.8\% & 12.2\%\\
\bottomrule\end{tabular}
\end{table}

\paragraph{Full support by dataset (post hoc, descriptive).} Full support has lower NLL than averaging in 8 of 11, 7 of 11, 3 of 5, and 2 of 5 datasets for TabPFN-3.5 and TabICLv2 at 16,384 and 65,536 rows. The mean is dominated by customer satisfaction in airlines, where full support is much worse than averaging and worsens with the pool: 0.334 versus 0.250 (16,384) and 0.378 versus 0.242 (65,536) on TabPFN-3.5, and 0.299 versus 0.247 and 0.345 versus 0.235 on TabICLv2. This reading was not planned and is not a test.

\subsection{Trees by learner}
Tuning matters: at pool 1,024 the default LightGBM and XGBoost reach 0.549 and 0.557 NLL and the tuned versions 0.408 and 0.410; CatBoost is strongest by default (0.401) and after tuning (0.393), and cross-validation selects it on 33 of 53 units. At large pools (Table~\ref{tab:trees-learner}), single tuned learners can beat full support where the cross-validated choice does not, notably LightGBM at 65,536 rows; because that comparison picks a learner after the fact, the main text reports only the cross-validated choice.

\begin{table}[htbp]\centering\small
\caption{Tuned learner minus full support at large pools (positive favors full support); pointwise 95\% dataset-bootstrap intervals.}\label{tab:trees-learner}
\setlength{\tabcolsep}{3pt}
\resizebox{\textwidth}{!}{\begin{tabular}{lcccc}\toprule
Learner & TabPFN-3.5, 16k & TabICLv2, 16k & TabPFN-3.5, 65k & TabICLv2, 65k\\\midrule
LightGBM & $-0.002$ {\scriptsize[$-0.026$, $+0.014$]} & $-0.009$ {\scriptsize[$-0.025$, $+0.004$]} & $-0.028$ {\scriptsize[$-0.078$, $-0.001$]} & $-0.028$ {\scriptsize[$-0.065$, $-0.002$]}\\
XGBoost & $-0.006$ {\scriptsize[$-0.031$, $+0.010$]} & $-0.013$ {\scriptsize[$-0.029$, $-0.000$]} & $-0.013$ {\scriptsize[$-0.083$, $+0.038$]} & $-0.013$ {\scriptsize[$-0.063$, $+0.021$]}\\
CatBoost & $-0.004$ {\scriptsize[$-0.025$, $+0.009$]} & $-0.011$ {\scriptsize[$-0.023$, $-0.002$]} & $-0.007$ {\scriptsize[$-0.051$, $+0.026$]} & $-0.007$ {\scriptsize[$-0.032$, $+0.010$]}\\
CV-chosen & $-0.008$ {\scriptsize[$-0.031$, $+0.007$]} & $-0.014$ {\scriptsize[$-0.029$, $-0.003$]} & $-0.014$ {\scriptsize[$-0.085$, $+0.038$]} & $-0.014$ {\scriptsize[$-0.064$, $+0.020$]}\\
\bottomrule\end{tabular}}
\end{table}

\subsection{Five large tables at 131,072 and 262,144 rows}\label{app:scale-r24}
\paragraph{Design.} This post hoc, descriptive extension followed the 16,384- and 65,536-row comparisons on the same five tables (Table~\ref{tab:scale-main}, last two rows). The tables are Folktables ACSIncome (California, 2018; 195,665 rows), Census-Income-KDD (199,523), ATLAS Higgs (818,238), hcdr\_main (307,511), and Credit\_Score\_Classification\_downsampled (164,309). We reused the 200 queries per table from the smaller pools, so their labels were already known. We specified the methods and reporting rules, including how to handle failures, before generating new predictions. The pool is extended along each table's original random order to 131,072 rows on all five tables and to 262,144 rows on ATLAS Higgs and hcdr\_main, the only two with enough rows. Full support places all pool rows in one context (four estimators; within TabPFN-3.5's checkpoint limit of 1,000,000 samples). Retrieval gives each query the 1,024 nearest pool rows (z-scored numeric distance plus the number of categorical mismatches); as at the smaller pools, when all 1,024 rows have one class the model is not called and that class gets probability one. The trees are the tuned learners above, fit on each pool. All 48 GPU evaluations and 21 tree fits finished. Repeating full support and retrieval at 65,536 rows reproduced the earlier predictions (largest absolute probability difference $7.8\times10^{-7}$; NLL differences below $10^{-7}$). With five tables, bootstrap counts have only 126 possible configurations. We therefore interpret the intervals descriptively using the rule in Table~\ref{tab:scale-r24}.

\begin{table}[htbp]\centering\small
\caption{Five large tables, 200 queries each: NLL differences, positive favoring the second-named arm. At 131,072 rows: mean over the five tables, 95\% percentile interval over 10,000 resamples of the tables, and the number of tables sharing the sign of the mean; $^{\ast}$ marks a difference read as ahead (interval excludes zero and at least four tables share its sign); every other 131,072-row difference is not established. At 262,144 rows: ATLAS Higgs / hcdr\_main, descriptive. Retrieval uses the 1,024 nearest pool rows per query; ``called only'' leaves out the queries whose retrieved rows all had one class.}\label{tab:scale-r24}
\setlength{\tabcolsep}{1.5pt}
\nicetable\resizebox{\textwidth}{!}{\begin{tabular}{lcccc}\toprule
\thead Difference & \shortstack{\rule{0pt}{10pt}TabPFN-3.5\\131,072} & \shortstack{TabICLv2\\131,072} & \shortstack{TabPFN-3.5\\262,144} & \shortstack{TabICLv2\\262,144}\\\midrule
Best tree $-$ full & $+0.012$ {\scriptsize[$+0.008$, $+0.017$]} 5/5$^{\ast}$ & $-0.001$ {\scriptsize[$-0.006$, $+0.006$]} 3/5 & $-0.002$ / $+0.003$ & $-0.017$ / $+0.004$\\
LightGBM $-$ full & $+0.011$ {\scriptsize[$+0.007$, $+0.015$]} 5/5$^{\ast}$ & $-0.002$ {\scriptsize[$-0.008$, $+0.005$]} 3/5 & $-0.002$ / $+0.004$ & $-0.017$ / $+0.005$\\
XGBoost $-$ full & $+0.011$ {\scriptsize[$+0.007$, $+0.017$]} 5/5$^{\ast}$ & $-0.002$ {\scriptsize[$-0.009$, $+0.005$]} 3/5 & $-0.007$ / $+0.004$ & $-0.022$ / $+0.006$\\
CatBoost $-$ full & $+0.009$ {\scriptsize[$+0.003$, $+0.016$]} 4/5$^{\ast}$ & $-0.004$ {\scriptsize[$-0.014$, $+0.006$]} 3/5 & $+0.002$ / $+0.003$ & $-0.013$ / $+0.004$\\
Full, 65,536 rows $-$ full & $+0.004$ {\scriptsize[$-0.000$, $+0.009$]} 4/5 & $+0.001$ {\scriptsize[$-0.002$, $+0.005$]} 2/5 & $-0.004$ / $+0.004$ & $-0.006$ / $+0.003$\\
Retrieval $-$ full & $+0.010$ {\scriptsize[$+0.003$, $+0.015$]} 4/5$^{\ast}$ & $-0.000$ {\scriptsize[$-0.009$, $+0.009$]} 3/5 & $+0.025$ / $+0.013$ & $+0.010$ / $+0.013$\\
Retrieval $-$ full, called only & $+0.009$ {\scriptsize[$+0.002$, $+0.015$]} 4/5$^{\ast}$ & $-0.001$ {\scriptsize[$-0.011$, $+0.009$]} 3/5 & $+0.025$ / $+0.013$ & $+0.010$ / $+0.013$\\
Best tree $-$ retrieval & $+0.003$ {\scriptsize[$-0.003$, $+0.007$]} 4/5 & $-0.001$ {\scriptsize[$-0.007$, $+0.005$]} 2/5 & $-0.027$ / $-0.010$ & $-0.027$ / $-0.009$\\
\bottomrule\end{tabular}}
\end{table}

\paragraph{Results.} At 131,072 rows, full support on TabPFN-3.5 beat the best tree on all five tables and retrieval on four. It also beat each tuned learner on average. Neither comparison was conclusive for TabICLv2. Doubling the pool from 65,536 gave no clear gain for either backbone. Per-table accuracy differences (second minus first, tables in the order listed above) are, for best tree minus full support, $+0.005$, $-0.010$, $+0.030$, $-0.005$, $+0.035$ on TabPFN-3.5 and $+0.010$, $-0.005$, $+0.005$, $-0.005$, $-0.005$ on TabICLv2; for retrieval minus full support, $-0.015$, $-0.005$, $+0.040$, $+0.000$, $+0.065$ and $-0.005$, $-0.005$, $+0.020$, $-0.005$, $+0.025$. Accuracy enters no reading. At 262,144 rows the best tree is better than full support on ATLAS Higgs ($0.002$ on TabPFN-3.5, $0.017$ on TabICLv2) and worse on hcdr\_main ($0.003$ and $0.004$), and retrieval is behind full support on both tables and backbones.

\paragraph{Retrieval at every pool.} On the same tables and queries at smaller pools (earlier runs), retrieval minus full support is $0.000$, $-0.001$, $+0.006$, $+0.011$ for TabPFN-3.5 at 1,024, 4,096, 16,384, and 65,536 rows (sign shared by 4, 1, 4, 5 of 5 tables) and $0.000$, $-0.002$, $+0.001$, $+0.007$ for TabICLv2 (4, 4, 2, 3 of 5); at 1,024 rows both arms see the same rows. On Census-Income-KDD, 52 queries at 65,536 rows and 56 at 131,072 rows had 1,024 retrieved rows of one class. All of these one-class predictions were correct, so they add no loss, and leaving them out changes no reading.

\paragraph{Cost.} Each GPU cell ran alone on one NVIDIA RTX 6000D (85,651 MiB) that other jobs could share, so times are wall times, not costs. With TabPFN-3.5, full support took 35--37 minutes per table at 131,072 rows and 137--142 minutes at 262,144 rows (peak memory 9--12 GiB); with TabICLv2, 9--11 and 35--38 minutes (peak up to 80 and 81 GiB, on hcdr\_main). Retrieval took 1--6 minutes per table at every pool. Each tree job (one learner: defaults and the 30-configuration search) took 0.1--1.2 hours on four CPU threads. Because every arm ran on every table, the common-set version of each comparison equals the one shown.

\subsection{Group differences (descriptive)}
For adult (sex; race White and Black, the other group having fewer than 30 pooled queries) and Diabetes130US (gender, with Unknown/Invalid excluded; race Caucasian, AfricanAmerican, Other), group labels were read from the raw data rows of the queries, pooled over the two seeds. Table~\ref{tab:fairness} gives the worst-group NLL gap (largest minus smallest group NLL). On Diabetes130US all four arms make the same hard predictions on these queries (identical accuracies), so only NLL differs. No arm has a consistently smaller gap; full support has the smallest race gap on adult for both backbones. No interval or test is attached.

\begin{table}[htbp]\centering\small
\caption{Worst-group NLL gap: full support / averaging / PC / reference.}\label{tab:fairness}
\setlength{\tabcolsep}{3pt}
\begin{tabular}{llcc}\toprule
Dataset, attribute & Pool & TabPFN-3.5 & TabICLv2\\\midrule
adult, sex (171/341) & 16,384 & .070 / .085 / .088 / .067 & .073 / .090 / .089 / .105\\
adult, race (446/47) & 16,384 & .124 / .135 / .136 / .153 & .146 / .156 / .156 / .169\\
Diabetes130US, gender (272/240) & 1,024 & .015 / .020 / .020 / .012 & .007 / .016 / .017 / .026\\
 & 16,384 & .003 / .006 / .007 / .008 & .010 / .003 / .002 / .026\\
 & 65,536 & .004 / .008 / .009 / .002 & .005 / .001 / .000 / .013\\
Diabetes130US, race (376/99/37) & 1,024 & .160 / .147 / .149 / .158 & .182 / .158 / .164 / .169\\
 & 16,384 & .143 / .142 / .143 / .136 & .155 / .151 / .155 / .179\\
 & 65,536 & .138 / .146 / .149 / .151 & .156 / .148 / .152 / .160\\
\bottomrule\end{tabular}
\end{table}

\FloatBarrier
\section{Regression (OpenML-CTR23)}\label{app:regression}
\paragraph{Design.} After seeing the classification results, we specified this study before downloading all 35 OpenML-CTR23 datasets \citep{fischer2023openmlctr23}. We saved predictions and finalized the evaluation code before accessing the 200 new query targets per dataset. A dataset needed enough rows for the pool plus 200 queries. Thus 26 datasets had at least 1,224 rows for pool 1,024, 20 qualified at 4,096 and 12 at 16,384. Each dataset has one random split (200 queries; the pool is the next $N$ rows of the same order, so smaller pools are prefixes of larger ones), nominal features are integer-coded and passed as categorical, and missing values are left to each model. Targets are standardized with the mean and standard deviation of the first 1,024 pool rows, so every loss is in units of the target's standard deviation. Both backbones (four estimators, the same seed rule as the classification studies) return the predictive mean and the 99 quantiles at $0.01,\ldots,0.99$. Arms: full support (all $N$ rows in one context); a bank of 16 contexts ($K=256$ at 1,024 rows, $K=1{,}024$ above): eight random subsets, a target-stratified random subset and a greedy coverage subset shared by all queries, and per query the raw and standardized nearest rows (the latter is the reference and, at 4,096 and 16,384 rows, the retrieval arm), target-stratified nearest rows, half nearest and half random rows, farthest-first rows within the $4K$ nearest, and $K$ rows drawn from the $4K$ nearest. Averaging is the equal-weight mixture of the 16 predictive distributions; PC selects the candidate whose quantile points are closest, in mean 1-Wasserstein distance, to the other 15; Oracle picks the best candidate per query in hindsight. CRPS is computed exactly for the empirical distribution of the quantile points (pooled points for averaging). Tuned LightGBM, XGBoost and CatBoost regressors follow the protocol of Appendix~\ref{app:scale} with cross-validated RMSE. The analysis includes all 232 GPU evaluations and 174 tree fits. Intervals are pointwise 95\% dataset-bootstrap intervals (10,000 draws); ``equivalent'' requires the 90\% interval of averaging minus PC to lie within $\pm2\%$ of averaging's mean CRPS.

\begin{table}[htbp]\centering\small
\caption{Regression: differences in CRPS (first three columns) and RMSE (last column), positive favoring the second-named arm; number of datasets in parentheses. Readings: eq.\ equivalent; n.e.\ not established; full: full support ahead.}\label{tab:regression-contrasts}
\setlength{\tabcolsep}{2pt}\footnotesize
\nicetable\renewcommand{\arraystretch}{1.4}\resizebox{\textwidth}{!}{\begin{tabular}{lcccc}\toprule
\thead Backbone, pool & Averaging $-$ PC & KNN $-$ full & Averaging $-$ full & Best tree $-$ full (RMSE)\\\midrule\addlinespace[3pt]
TabPFN-3.5, 1,024 (26) & \shortstack{$+0.0002$ eq.\\{\scriptsize [$-0.0014$, $+0.0016$]}} & -- & \shortstack{$+0.0134$ full\\{\scriptsize [$+0.0087$, $+0.0185$]}} & \shortstack{$+0.0578$\\{\scriptsize [$+0.0380$, $+0.0781$]}}\\
TabPFN-3.5, 4,096 (20) & \shortstack{$+0.0001$ eq.\\{\scriptsize [$-0.0022$, $+0.0019$]}} & \shortstack{$+0.0016$ n.e.\\{\scriptsize [$-0.0002$, $+0.0035$]}} & \shortstack{$+0.0071$ full\\{\scriptsize [$+0.0031$, $+0.0121$]}} & \shortstack{$+0.0373$\\{\scriptsize [$+0.0208$, $+0.0548$]}}\\
TabPFN-3.5, 16,384 (12) & \shortstack{$+0.0001$ eq.\\{\scriptsize [$-0.0005$, $+0.0008$]}} & \shortstack{$+0.0029$ full\\{\scriptsize [$+0.0007$, $+0.0054$]}} & \shortstack{$+0.0105$ full\\{\scriptsize [$+0.0058$, $+0.0159$]}} & \shortstack{$+0.0204$\\{\scriptsize [$+0.0092$, $+0.0326$]}}\\
\addlinespace[2pt]\tband TabICLv2, 1,024 (26) & \shortstack{$+0.0003$ eq.\\{\scriptsize [$-0.0014$, $+0.0019$]}} & -- & \shortstack{$+0.0126$ full\\{\scriptsize [$+0.0085$, $+0.0171$]}} & \shortstack{$+0.0577$\\{\scriptsize [$+0.0401$, $+0.0790$]}}\\
\tband TabICLv2, 4,096 (20) & \shortstack{$+0.0000$ eq.\\{\scriptsize [$-0.0016$, $+0.0015$]}} & \shortstack{$+0.0013$ n.e.\\{\scriptsize [$-0.0007$, $+0.0037$]}} & \shortstack{$+0.0052$ full\\{\scriptsize [$+0.0020$, $+0.0094$]}} & \shortstack{$+0.0307$\\{\scriptsize [$+0.0196$, $+0.0424$]}}\\
\tband TabICLv2, 16,384 (12) & \shortstack{$-0.0000$ eq.\\{\scriptsize [$-0.0010$, $+0.0010$]}} & \shortstack{$+0.0035$ n.e.\\{\scriptsize [$-0.0014$, $+0.0108$]}} & \shortstack{$+0.0103$ full\\{\scriptsize [$+0.0045$, $+0.0173$]}} & \shortstack{$+0.0115$\\{\scriptsize [$-0.0011$, $+0.0243$]}}\\
\bottomrule\end{tabular}}
\end{table}

\begin{table}[htbp]\centering\small
\caption{Regression means across datasets. We report CRPS, headroom $H$ (reference minus Oracle), fixed-rule share $G/H$, recovery by averaging, and seconds per query for full support (one pass divided by 200), nearest neighbors and the entire bank. Up to three evaluations shared a GPU.}\label{tab:regression-arms}
\setlength{\tabcolsep}{2pt}
\nicetable\resizebox{\textwidth}{!}{\begin{tabular}{lcccccccccccc}\toprule
\thead Backbone, pool & Full & KNN & Ref. & Avg. & PC & Random & Oracle & Best fixed & $H$ & $G/H$ & Rec.\ avg. & s/query\\\midrule
TabPFN-3.5, 1,024 & 0.1589 & -- & 0.1645 & 0.1723 & 0.1721 & 0.1873 & 0.1022 & 0.1619 & 0.062 & 4\% & -12\% & 0.008 / 0.70 / 4.2\\
TabPFN-3.5, 4,096 & 0.1321 & 0.1338 & 0.1338 & 0.1393 & 0.1391 & 0.1492 & 0.0916 & 0.1319 & 0.042 & 4\% & -13\% & 0.011 / 0.65 / 3.9\\
TabPFN-3.5, 16,384 & 0.1188 & 0.1217 & 0.1217 & 0.1293 & 0.1292 & 0.1416 & 0.0803 & 0.1190 & 0.041 & 6\% & -18\% & 0.041 / 0.67 / 4.0\\
\tband TabICLv2, 1,024 & 0.1642 & -- & 0.1723 & 0.1768 & 0.1765 & 0.1941 & 0.1015 & 0.1662 & 0.071 & 9\% & -6\% & 0.008 / 0.77 / 4.7\\
\tband TabICLv2, 4,096 & 0.1383 & 0.1396 & 0.1396 & 0.1435 & 0.1434 & 0.1542 & 0.0927 & 0.1366 & 0.047 & 6\% & -8\% & 0.008 / 0.73 / 4.4\\
\tband TabICLv2, 16,384 & 0.1228 & 0.1263 & 0.1263 & 0.1331 & 0.1331 & 0.1468 & 0.0805 & 0.1228 & 0.046 & 8\% & -15\% & 0.017 / 0.74 / 4.5\\
\bottomrule\end{tabular}}
\end{table}

\paragraph{Reading.} The 90\% intervals for averaging minus PC were within the equivalence margin in all six cells. Unlike classification at large pools, full support was ahead of averaging in all six cells, and per-query retrieval of the 1,024 nearest rows was never ahead of it (behind it on TabPFN-3.5 at 16,384 rows). The hindsight gap stayed large (31--41\% of the reference's CRPS), but only 4--9\% of it was a fixed-rule preference; neither averaging nor PC recovered any of it, since both were worse than the standardized nearest-neighbor reference. Tuned trees had higher RMSE than full support in every cell (the interval includes zero only for TabICLv2 at 16,384 rows). On RMSE, a secondary metric, PC was slightly better than averaging at 1,024 rows (TabPFN-3.5 $+0.0056$ {\scriptsize[$+0.0016$, $+0.0104$]}; TabICLv2 $+0.0042$ {\scriptsize[$+0.0012$, $+0.0071$]}).

\paragraph{Cost.} For 200 queries, one full-support pass averaged 1.7, 2.2, and 8.2 seconds on TabPFN-3.5 at 1,024, 4,096, and 16,384 rows, and 1.6, 1.6, and 3.5 seconds on TabICLv2; one nearest-neighbor context took 0.65--0.77 seconds. Full support is therefore cheaper once about 2--3 queries share the pool at 1,024 rows, 2--4 at 4,096, and about 12 (TabPFN-3.5) or 5 (TabICLv2) at 16,384.

\clearpage
\section{What Explains the Gain in the Cluster-Based Bank?}\label{app:distance-ablation}
The positive control in Appendix~\ref{app:postbank} leaves two questions open. Do distances to cluster centers help the selector once it has seen all sixteen predictions? How much of its gain over averaging depends on including the cluster contexts in the average? We examined both questions in a post hoc analysis of the same predictions. The datasets had already informed our interpretation of the positive control.

\paragraph{Isolating the information in distances.}
We retained all 22 datasets, 53 dataset--seed combinations and 256 queries per combination for each backbone. Each pool of 1,024 rows supplied eight cluster contexts and eight stratified random contexts of 64 rows each. We fit the same gradient-boosted selector as in Appendix~\ref{app:postbank}, holding out one entire dataset at a time. All variants used the candidate predictions, candidate identities and dataset descriptors. The original selector also used the distance from the query to each cluster center, standardized across the eight centers for that query, and its rank.

We first omitted both distance features. In a second control, we randomly reassigned whole distance and rank vectors between queries within each dataset and seed. This preserves the joint distribution of the distance features and their association with candidate identities while disrupting their correspondence with individual queries. We applied this reassignment in both training and testing, refit the selector for each of five independent permutations, and averaged the resulting losses. The predictions and outcomes remained paired throughout.

\begin{table}[!htbp]\centering\small
\caption{NLL gains in the cluster-based bank. Positive values favor the method named first. The upper panel compares the original selector with two refitted controls. The lower panel compares the average of the eight stratified random predictions (Random-8) with the average of all sixteen (All-16), then compares the original selector with Random-8. Brackets give pointwise 95\% paired dataset-bootstrap intervals.}\label{tab:distance-ablation}
\setlength{\tabcolsep}{5pt}
\nicetable
\begin{tabular}{lcc}\toprule
\thead Backbone & Selector vs.\ no distance & Selector vs.\ shuffled distance\\\midrule
TabPFN v2 & $+0.01214$\,{\scriptsize $[+0.00004,+0.03104]$} & $+0.00915$\,{\scriptsize $[-0.00147,+0.02263]$}\\
\tband TabPFN-3.5 & $+0.00443$\,{\scriptsize $[-0.00118,+0.01071]$} & $+0.01403$\,{\scriptsize $[-0.00021,+0.03897]$}\\
TabICL v1 & $+0.00989$\,{\scriptsize $[-0.00132,+0.02281]$} & $+0.00354$\,{\scriptsize $[-0.00256,+0.01182]$}\\
\tband TabICLv2 & $-0.00207$\,{\scriptsize $[-0.00800,+0.00325]$} & $+0.00191$\,{\scriptsize $[-0.00676,+0.01172]$}\\
\midrule
\thead Backbone & Random-8 vs.\ All-16 & Selector vs.\ Random-8\\\midrule
TabPFN v2 & $+0.04776$\,{\scriptsize $[+0.02394,+0.07700]$} & $+0.01155$\,{\scriptsize $[-0.01878,+0.05208]$}\\
\tband TabPFN-3.5 & $+0.05081$\,{\scriptsize $[+0.02611,+0.08037]$} & $-0.00345$\,{\scriptsize $[-0.02387,+0.02208]$}\\
TabICL v1 & $+0.05505$\,{\scriptsize $[+0.02761,+0.08941]$} & $+0.00774$\,{\scriptsize $[-0.02953,+0.05280]$}\\
\tband TabICLv2 & $+0.05446$\,{\scriptsize $[+0.02676,+0.08818]$} & $-0.02899$\,{\scriptsize $[-0.05099,-0.00955]$}\\
\bottomrule
\end{tabular}
\end{table}

We averaged paired query losses within each dataset and seed, then averaged seeds within datasets and gave each dataset equal weight. We used 10,000 paired dataset-bootstrap draws (seed 20260918). These intervals summarize variation across datasets conditional on the fitted predictions and the five shuffles. The same training datasets contribute to multiple fits.

\paragraph{What the distance features add.}
Adding distances changed the selected context for 51.9--55.7\% of queries on average across datasets, depending on the backbone. Only TabPFN v2 had a pointwise interval above zero against the selector without distances (lower endpoint $+0.00004$ NLL). Against shuffled distances, all four mean gains were positive, but all four intervals included zero. In a Bonferroni sensitivity analysis across the eight distance contrasts, all 99.375\% intervals included zero. These data leave the incremental benefit of matching distances to queries unresolved. They do not establish equivalence between the selectors.

\paragraph{Which average matters?}
Averaging only the eight stratified random predictions reduced NLL by 0.0478--0.0551 relative to averaging all sixteen on the four backbones (Table~\ref{tab:distance-ablation}). Against this smaller average, the selector's intervals included zero on three backbones and favored the average on TabICLv2. Thus, a selector can outperform the average of a heterogeneous bank even when a simple subset of that bank offers a competitive prediction. This comparison concerns the particular mixture of contexts we evaluated.


\begin{thebibliography}{60}
\providecommand{\natexlab}[1]{#1}
\providecommand{\url}[1]{\texttt{#1}}
\expandafter\ifx\csname urlstyle\endcsname\relax
  \providecommand{\doi}[1]{doi: #1}\else
  \providecommand{\doi}{doi: \begingroup \urlstyle{rm}\Url}\fi

\bibitem[Abdullah(2026)]{abdullah2026understanding}
Mohammed Abdullah.
\newblock \href{https://doi.org/10.48550/arXiv.2607.26628}{Understanding
  context sampling in {TabPFN} on small tabular datasets}.
\newblock arXiv preprint arXiv:2607.26628, 2026.

\bibitem[Andrews et~al.(2024)Andrews, Kitagawa, and
  McCloskey]{andrews2024inference}
Isaiah Andrews, Toru Kitagawa, and Adam McCloskey.
\newblock \href{https://doi.org/10.1093/qje/qjad043}{Inference on winners}.
\newblock \emph{The Quarterly Journal of Economics}, 139\penalty0 (1):\penalty0
  305--358, 2024.
\newblock \doi{10.1093/qje/qjad043}.

\bibitem[Becker \& Kohavi(1996)Becker and Kohavi]{uci_adult_1996}
Barry Becker and Ronny Kohavi.
\newblock \href{https://doi.org/10.24432/C5XW20}{Adult}.
\newblock UCI Machine Learning Repository, 1996.

\bibitem[Bischl et~al.(2016)Bischl, Kerschke, Kotthoff, Lindauer, Malitsky,
  Fr{\'e}chette, Hoos, Hutter, Leyton-Brown, Tierney, and
  Vanschoren]{bischl2016aslib}
Bernd Bischl, Pascal Kerschke, Lars Kotthoff, Marius Lindauer, Yuri Malitsky,
  Alexandre Fr{\'e}chette, Holger Hoos, Frank Hutter, Kevin Leyton-Brown, Kevin
  Tierney, and Joaquin Vanschoren.
\newblock \href{https://doi.org/10.1016/j.artint.2016.04.003}{{ASlib}: A
  benchmark library for algorithm selection}.
\newblock \emph{Artificial Intelligence}, 237:\penalty0 41--58, 2016.
\newblock \doi{10.1016/j.artint.2016.04.003}.

\bibitem[Bischl et~al.(2021)Bischl, Casalicchio, Feurer, Gijsbers, Hutter,
  Lang, Mantovani, van Rijn, and Vanschoren]{bischl2021openml}
Bernd Bischl, Giuseppe Casalicchio, Matthias Feurer, Pieter Gijsbers, Frank
  Hutter, Michel Lang, Rafael~G. Mantovani, Jan~N. van Rijn, and Joaquin
  Vanschoren.
\newblock \href{https://arxiv.org/abs/1708.03731}{{OpenML} benchmarking
  suites}.
\newblock In \emph{Proceedings of the Neural Information Processing Systems
  Track on Datasets and Benchmarks}, 2021.

\bibitem[Blackard(1998)]{uci_covertype_1998}
Jock Blackard.
\newblock \href{https://doi.org/10.24432/C50K5N}{Covertype}.
\newblock UCI Machine Learning Repository, 1998.

\bibitem[Bock(2004)]{uci_magic_gamma_2004}
R.~Bock.
\newblock \href{https://doi.org/10.24432/C52C8B}{{MAGIC} gamma telescope}.
\newblock UCI Machine Learning Repository, 2004.

\bibitem[Cai(2026)]{cai2026missingness}
Siyu Cai.
\newblock \href{https://doi.org/10.2139/ssrn.7545720}{Where missingness occurs
  matters: Context-query asymmetry in tabular foundation models}.
\newblock SSRN preprint, 2026.

\bibitem[Cawley \& Talbot(2010)Cawley and Talbot]{cawley2010overfitting}
Gavin~C. Cawley and Nicola L.~C. Talbot.
\newblock \href{https://jmlr.org/papers/v11/cawley10a.html}{On over-fitting in
  model selection and subsequent selection bias in performance evaluation}.
\newblock \emph{Journal of Machine Learning Research}, 11\penalty0
  (70):\penalty0 2079--2107, 2010.

\bibitem[Chen \& Guestrin(2016)Chen and Guestrin]{chen2016xgboost}
Tianqi Chen and Carlos Guestrin.
\newblock {XGBoost}: A scalable tree boosting system.
\newblock In \emph{Proceedings of the 22nd ACM SIGKDD International Conference
  on Knowledge Discovery and Data Mining}, pp.\  785--794, 2016.

\bibitem[Chen et~al.(2026)Chen, Ding, and Akoglu]{chen2026vipcop}
Yilong Chen, Xueying Ding, and Leman Akoglu.
\newblock \href{https://doi.org/10.48550/arXiv.2605.12904}{{VIP-COP}: Context
  optimization for tabular foundation models}.
\newblock arXiv preprint arXiv:2605.12904, 2026.

\bibitem[Cinar \& Koklu(2019)Cinar and Koklu]{uci_rice_cammeo_osmancik_2019}
Ilkay Cinar and M.~Koklu.
\newblock \href{https://doi.org/10.24432/C5MW4Z}{Rice ({Cammeo} and
  {Osmancik})}.
\newblock UCI Machine Learning Repository, 2019.

\bibitem[Cinar et~al.(2020)Cinar, Koklu, and Tasdemir]{uci_raisin_850}
Ilkay Cinar, Murat Koklu, and Sakir Tasdemir.
\newblock \href{https://doi.org/10.24432/C5660T}{Raisin}.
\newblock UCI Machine Learning Repository, 2020.

\bibitem[Cortez et~al.(2009)Cortez, Cerdeira, Almeida, Matos, and
  Reis]{uci_wine_quality_2009}
Paulo Cortez, Ant{\'o}nio Cerdeira, Fernando Almeida, Telmo Matos, and Jos{\'e}
  Reis.
\newblock \href{https://doi.org/10.24432/C56S3T}{Wine quality}.
\newblock UCI Machine Learning Repository, 2009.

\bibitem[Erickson et~al.(2025)Erickson, Purucker, Tschalzev, Holzm{\"u}ller,
  Desai, Salinas, and Hutter]{erickson2025tabarena}
Nick Erickson, Lennart Purucker, Andrej Tschalzev, David Holzm{\"u}ller,
  Prateek~Mutalik Desai, David Salinas, and Frank Hutter.
\newblock \href{https://arxiv.org/abs/2506.16791}{{TabArena}: A living
  benchmark for machine learning on tabular data}.
\newblock In \emph{Advances in Neural Information Processing Systems, Datasets
  and Benchmarks Track}, 2025.

\bibitem[Feuer et~al.(2024)Feuer, Schirrmeister, Cherepanova, Hegde, Hutter,
  Goldblum, Cohen, and White]{feuer2024tunetables}
Benjamin Feuer, Robin~Tibor Schirrmeister, Valeriia Cherepanova, Chinmay Hegde,
  Frank Hutter, Micah Goldblum, Niv Cohen, and Colin White.
\newblock \href{https://doi.org/10.52202/079017-2654}{{TuneTables}: Context
  optimization for scalable prior-data fitted networks}.
\newblock In \emph{Advances in Neural Information Processing Systems},
  volume~37, 2024.
\newblock \doi{10.52202/079017-2654}.

\bibitem[Fischer et~al.(2023)Fischer, Harutyunyan, Feurer, and
  Bischl]{fischer2023openmlctr23}
Sebastian~Felix Fischer, Liana Harutyunyan, Matthias Feurer, and Bernd Bischl.
\newblock {OpenML-CTR23} -- a curated tabular regression benchmarking suite.
\newblock In \emph{AutoML Conference 2023 (Workshop)}, 2023.

\bibitem[Geifman \& El-Yaniv(2017)Geifman and El-Yaniv]{geifman2017selective}
Yonatan Geifman and Ran El-Yaniv.
\newblock \href{https://arxiv.org/abs/1705.08500}{Selective classification for
  deep neural networks}.
\newblock In \emph{Advances in Neural Information Processing Systems},
  volume~30, 2017.

\bibitem[Geifman \& El-Yaniv(2019)Geifman and
  El-Yaniv]{geifman2019selectivenet}
Yonatan Geifman and Ran El-Yaniv.
\newblock \href{https://arxiv.org/abs/1901.09192}{{SelectiveNet}: A deep neural
  network with an integrated reject option}.
\newblock In \emph{Proceedings of the 36th International Conference on Machine
  Learning}, volume~97 of \emph{Proceedings of Machine Learning Research}, pp.\
   2151--2159. PMLR, 2019.

\bibitem[Grinsztajn et~al.(2022)Grinsztajn, Oyallon, and
  Varoquaux]{grinsztajn2022why}
L{\'e}o Grinsztajn, Edouard Oyallon, and Ga{\"e}l Varoquaux.
\newblock Why do tree-based models still outperform deep learning on typical
  tabular data?
\newblock In \emph{Advances in Neural Information Processing Systems, Datasets
  and Benchmarks Track}, volume~35, 2022.

\bibitem[Guta(2026)]{guta2026localized}
Beimnet~Bekele Guta.
\newblock \href{https://openreview.net/forum?id=ddITrUyMTB}{Localized
  {TabICLv2}: Scaling tabular in-context learning through k-{NN}}.
\newblock In \emph{2nd ICML Workshop on Foundation Models for Structured Data},
  2026.

\bibitem[Helli et~al.(2024)Helli, Schnurr, Hollmann, M{\"u}ller, and
  Hutter]{helli2024drift}
Kai Helli, David Schnurr, Noah Hollmann, Samuel M{\"u}ller, and Frank Hutter.
\newblock \href{https://doi.org/10.52202/079017-3134}{Drift-resilient {TabPFN}:
  In-context learning temporal distribution shifts on tabular data}.
\newblock In \emph{Advances in Neural Information Processing Systems},
  volume~37, 2024.
\newblock \doi{10.52202/079017-3134}.

\bibitem[Heredge et~al.(2026)Heredge, Villani, Deshpande, Seshadri, and
  Kumar]{heredge2026crumb}
Jamie Heredge, Mattia~J. Villani, Pranav Deshpande, Akshay Seshadri, and Niraj
  Kumar.
\newblock \href{https://doi.org/10.48550/arXiv.2606.11473}{{CRUMB}: Efficient
  prior fitted network inference via distributionally matched context
  batching}.
\newblock arXiv preprint arXiv:2606.11473, 2026.

\bibitem[Hollmann et~al.(2025)Hollmann, M{\"u}ller, Purucker, Krishnakumar,
  K{\"o}rfer, Hoo, Schirrmeister, and Hutter]{hollmann2025accurate}
Noah Hollmann, Samuel M{\"u}ller, Lennart Purucker, Arjun Krishnakumar, Max
  K{\"o}rfer, Shi~Bin Hoo, Robin~Tibor Schirrmeister, and Frank Hutter.
\newblock \href{https://doi.org/10.1038/s41586-024-08328-6}{Accurate
  predictions on small data with a tabular foundation model}.
\newblock \emph{Nature}, 637:\penalty0 319--326, 2025.
\newblock \doi{10.1038/s41586-024-08328-6}.

\bibitem[Hopkins et~al.(1999)Hopkins, Reeber, Forman, and
  Suermondt]{uci_spambase_1999}
Mark Hopkins, Erik Reeber, George Forman, and Jaap Suermondt.
\newblock \href{https://doi.org/10.24432/C53G6X}{Spambase}.
\newblock UCI Machine Learning Repository, 1999.

\bibitem[Ipas et~al.(2026)Ipas, Gomez-Trenado, Romero-Zaliz, and
  Triguero]{ipas2026lucos}
Oroel Ipas, Guillermo Gomez-Trenado, Roc{\'i}o Romero-Zaliz, and Isaac
  Triguero.
\newblock \href{https://doi.org/10.48550/arXiv.2605.27254}{{LUCoS}: Latent
  unsupervised context selection for tabular foundation models}.
\newblock arXiv preprint arXiv:2605.27254, 2026.

\bibitem[Jadid et~al.(2026)Jadid, Garkani, and Mousavi]{jadid2026baps}
Mahboobe Jadid, Melika~Rezaye Garkani, and Ali Mousavi.
\newblock \href{https://doi.org/10.48550/arXiv.2608.12989}{Balanced adaptive
  prototype selection for scalable {TabPFN} inference on large-scale tabular
  data}.
\newblock arXiv preprint arXiv:2608.12989, 2026.

\bibitem[J{\"a}ger et~al.(2026)]{jager2026tabpfn35}
Benjamin J{\"a}ger, Nick Erickson, L{\'e}o Grinsztajn, Felix Birkel, Klemens Fl{\"o}ge, Oscar Key, et~al.
\newblock \href{https://arxiv.org/abs/2609.17895}{{TabPFN-3.5}: Technical report}.
\newblock arXiv preprint arXiv:2609.17895, 2026.

\bibitem[Janosi et~al.(1989)Janosi, Steinbrunn, Pfisterer, and
  Detrano]{uci_heart_disease_45}
Andras Janosi, William Steinbrunn, Matthias Pfisterer, and Robert Detrano.
\newblock \href{https://doi.org/10.24432/C52P4X}{Heart disease}.
\newblock UCI Machine Learning Repository, 1989.

\bibitem[Ke et~al.(2017)Ke, Meng, Finley, Wang, Chen, Ma, Ye, and
  Liu]{ke2017lightgbm}
Guolin Ke, Qi~Meng, Thomas Finley, Taifeng Wang, Wei Chen, Weidong Ma, Qiwei
  Ye, and Tie-Yan Liu.
\newblock {LightGBM}: A highly efficient gradient boosting decision tree.
\newblock In \emph{Advances in Neural Information Processing Systems},
  volume~30, 2017.

\bibitem[Kerschke et~al.(2019)Kerschke, Hoos, Neumann, and
  Trautmann]{kerschke2019automated}
Pascal Kerschke, Holger~H. Hoos, Frank Neumann, and Heike Trautmann.
\newblock \href{https://doi.org/10.1162/evco_a_00242}{Automated algorithm
  selection: Survey and perspectives}.
\newblock \emph{Evolutionary Computation}, 27\penalty0 (1):\penalty0 3--45,
  2019.
\newblock \doi{10.1162/evco_a_00242}.

\bibitem[Koklu \& {\"O}zkan(2020)Koklu and {\"O}zkan]{uci_dry_bean_2020}
M.~Koklu and Ilker~Ali {\"O}zkan.
\newblock \href{https://doi.org/10.24432/C50S4B}{Dry bean}.
\newblock UCI Machine Learning Repository, 2020.

\bibitem[Koshil et~al.(2024)Koshil, Nagler, Feurer, and
  Eggensperger]{koshil2024towards}
Mykhailo Koshil, Thomas Nagler, Matthias Feurer, and Katharina Eggensperger.
\newblock \href{https://openreview.net/forum?id=LFyQyV5HxQ}{Towards
  localization via data embedding for {TabPFN}}.
\newblock In \emph{Third Table Representation Learning Workshop at NeurIPS
  2024}, 2024.

\bibitem[Kumar \& Saminathan(2026)Kumar and Saminathan]{kumar2026routing}
Kiran~N. Kumar and Santhosh~K. Saminathan.
\newblock \href{https://arxiv.org/abs/2608.14641}{Task- and session-level model
  routing: A common-interface hybrid evaluation of four open-source routers
  across four benchmarks}.
\newblock arXiv preprint arXiv:2608.14641, 2026.

\bibitem[Lee et~al.(2026)Lee, Choi, Choi, and Yoo]{lee2026bounded}
Jinmo Lee, Doyun Choi, Moongi Choi, and Jaemin Yoo.
\newblock \href{https://openreview.net/forum?id=L94GfndIir}{Bounded context
  management for tabular foundation models on stream learning}.
\newblock In \emph{2nd ICML Workshop on Foundation Models for Structured Data},
  2026.

\bibitem[Lee(2026)]{lee2026distpfn}
Seunghan Lee.
\newblock \href{https://proceedings.mlr.press/v306/lee26aw.html}{Mitigating
  label shift in tabular in-context learning via test-time posterior
  adjustment}.
\newblock In \emph{Proceedings of the 43rd International Conference on Machine
  Learning}, volume 306 of \emph{Proceedings of Machine Learning Research},
  pp.\  64764--64788. PMLR, 2026.

\bibitem[Li et~al.(2026)Li, Zhang, Xu, Xu, and Cui]{li2026task}
Jiansheng Li, Xingxuan Zhang, Jiawei Xu, Renzhe Xu, and Peng Cui.
\newblock \href{https://openreview.net/forum?id=qBMNsGiE3u}{Task-aligned
  attention retrieval for scaling tabular foundation models}.
\newblock OpenReview; submitted to ICLR 2026, 2026.

\bibitem[Li et~al.(2025)Li, McCarthy, Zhang, and Young]{li2025oligoicp}
Jie Li, Andrew McCarthy, Zhizhuo Zhang, and Stephen Young.
\newblock \href{https://arxiv.org/abs/2510.02476}{Uncertainty-guided model
  selection for tabular foundation models in biomolecule efficacy prediction}.
\newblock In \emph{2nd Workshop on Multi-modal Foundation Models and Large
  Language Models for Life Sciences at NeurIPS 2025}, 2025.

\bibitem[Lin \& Li(2026)Lin and Li]{lin2026context}
Yijun Lin and Sai Li.
\newblock \href{https://doi.org/10.48550/arXiv.2607.04809}{Context-constrained
  transfer learning for tabular foundation models via data distillation}.
\newblock arXiv preprint arXiv:2607.04809, 2026.

\bibitem[Lohweg(2012)]{uci_banknote_authentication_267}
Volker Lohweg.
\newblock \href{https://doi.org/10.24432/C55P57}{Banknote authentication}.
\newblock UCI Machine Learning Repository, 2012.

\bibitem[Lyon(2015)]{uci_htru2_372}
Robert Lyon.
\newblock \href{https://doi.org/10.24432/C5DK6R}{{HTRU2}}.
\newblock UCI Machine Learning Repository, 2015.

\bibitem[Ma et~al.(2025)Ma, Thomas, Hosseinzadeh, Labach, Kamkari, Cresswell,
  Golestan, Yu, Caterini, and Volkovs]{ma2025tabdpt}
Junwei Ma, Valentin Thomas, Rasa Hosseinzadeh, Alex Labach, Hamidreza Kamkari,
  Jesse~C. Cresswell, Keyvan Golestan, Guangwei Yu, Anthony~L. Caterini, and
  Maksims Volkovs.
\newblock \href{https://arxiv.org/abs/2410.18164}{{TabDPT}: Scaling tabular
  foundation models on real data}.
\newblock In \emph{Advances in Neural Information Processing Systems},
  volume~38, 2025.

\bibitem[Mohammad \& McCluskey(2012)Mohammad and
  McCluskey]{uci_phishing_websites_327}
Rami Mohammad and Lee McCluskey.
\newblock \href{https://doi.org/10.24432/C51W2X}{Phishing websites}.
\newblock UCI Machine Learning Repository, 2012.

\bibitem[Moro et~al.(2014)Moro, Rita, and Cortez]{uci_bank_marketing_2014}
S{\'e}rgio Moro, Paulo Rita, and Paulo Cortez.
\newblock \href{https://doi.org/10.24432/C5K306}{Bank marketing}.
\newblock UCI Machine Learning Repository, 2014.

\bibitem[Prokhorenkova et~al.(2018)Prokhorenkova, Gusev, Vorobev, Dorogush, and
  Gulin]{prokhorenkova2018catboost}
Liudmila Prokhorenkova, Gleb Gusev, Aleksandr Vorobev, Anna~Veronika Dorogush,
  and Andrey Gulin.
\newblock {CatBoost}: Unbiased boosting with categorical features.
\newblock In \emph{Advances in Neural Information Processing Systems},
  volume~31, 2018.

\bibitem[Qu et~al.(2025)Qu, Holzm{\"u}ller, Varoquaux, and
  Le~Morvan]{qu2025tabicl}
Jingang Qu, David Holzm{\"u}ller, Ga{\"e}l Varoquaux, and Marine Le~Morvan.
\newblock \href{https://arxiv.org/abs/2502.05564}{{TabICL}: A tabular
  foundation model for in-context learning on large data}.
\newblock In \emph{Proceedings of the 42nd International Conference on Machine
  Learning}, volume 267 of \emph{Proceedings of Machine Learning Research},
  pp.\  50817--50847, 2025.

\bibitem[Qu et~al.(2026)Qu, Holzm{\"u}ller, Varoquaux, and Le~Morvan]{qu2026tabiclv2}
Jingang Qu, David Holzm{\"u}ller, Ga{\"e}l Varoquaux, and Marine Le~Morvan.
\newblock \href{https://arxiv.org/abs/2602.11139}{{TabICLv2}: A better, faster, scalable, and open tabular foundation model}.
\newblock arXiv preprint arXiv:2602.11139, 2026.

\bibitem[Realinho et~al.(2021)Realinho, Vieira~Martins, Machado, and
  Baptista]{uci_student_dropout_697}
Valentim Realinho, M{\'o}nica Vieira~Martins, Jorge Machado, and Lu{\'i}s
  Baptista.
\newblock \href{https://doi.org/10.24432/C5MC89}{Predict students' dropout and
  academic success}.
\newblock UCI Machine Learning Repository, 2021.

\bibitem[Saar-Tsechansky \& Provost(2007)Saar-Tsechansky and
  Provost]{saartsechansky2007handling}
Maytal Saar-Tsechansky and Foster Provost.
\newblock \href{https://jmlr.org/papers/v8/saar-tsechansky07a.html}{Handling
  missing values when applying classification models}.
\newblock \emph{Journal of Machine Learning Research}, 8:\penalty0 1623--1657,
  2007.

\bibitem[Sakar \& Kastro(2018)Sakar and Kastro]{uci_online_shoppers_2018}
C.~Sakar and Yomi Kastro.
\newblock \href{https://doi.org/10.24432/C5F88Q}{Online shoppers purchasing
  intention dataset}.
\newblock UCI Machine Learning Repository, 2018.

\bibitem[Schlimmer(1981)]{uci_mushroom_1981}
Jeffrey Schlimmer.
\newblock \href{https://doi.org/10.24432/C5959T}{Mushroom}.
\newblock UCI Machine Learning Repository, 1981.

\bibitem[Shihab et~al.(2026)Shihab, Al~Ahsan, and
  Swaqeeb]{shihab2026opportunity}
Ibne~Farabi Shihab, Abu Sa-Adat Mohamed Moon-Im Al~Ahsan, and Md~Najmus
  Swaqeeb.
\newblock \href{https://arxiv.org/abs/2608.08265}{Opportunity is not
  realizability: Selection-valid diagnostics for multi-{LLM} routing}.
\newblock arXiv preprint arXiv:2608.08265, 2026.

\bibitem[Slate(1991)]{uci_letter_recognition_1991}
David Slate.
\newblock \href{https://doi.org/10.24432/C5ZP40}{Letter recognition}.
\newblock UCI Machine Learning Repository, 1991.

\bibitem[Srinivasan(1993)]{uci_statlog_landsat_146}
Ashwin Srinivasan.
\newblock \href{https://doi.org/10.24432/C55887}{Statlog (landsat satellite)}.
\newblock UCI Machine Learning Repository, 1993.

\bibitem[Thomas et~al.(2024)Thomas, Ma, Hosseinzadeh, Golestan, Yu, Volkovs,
  and Caterini]{thomas2024localpfn}
Valentin Thomas, Junwei Ma, Rasa Hosseinzadeh, Keyvan Golestan, Guangwei Yu,
  Maksims Volkovs, and Anthony~L. Caterini.
\newblock \href{https://doi.org/10.52202/079017-3442}{Retrieval \& fine-tuning
  for in-context tabular models}.
\newblock In \emph{Advances in Neural Information Processing Systems},
  volume~37, 2024.
\newblock \doi{10.52202/079017-3442}.

\bibitem[Tibshirani \& Tibshirani(2009)Tibshirani and
  Tibshirani]{tibshirani2009bias}
Ryan~J. Tibshirani and Robert Tibshirani.
\newblock \href{https://doi.org/10.1214/08-AOAS224}{A bias correction for the
  minimum error rate in cross-validation}.
\newblock \emph{The Annals of Applied Statistics}, 3\penalty0 (2):\penalty0
  822--829, 2009.
\newblock \doi{10.1214/08-AOAS224}.

\bibitem[Treerath \& Pittorino(2026)Treerath and Pittorino]{treerath2026active}
Wilailuck Treerath and Fabrizio Pittorino.
\newblock \href{https://doi.org/10.48550/arXiv.2603.27385}{Active in-context
  learning for tabular foundation models}.
\newblock arXiv preprint arXiv:2603.27385, 2026.

\bibitem[Wolberg et~al.(1993)Wolberg, Mangasarian, Street, and
  Street]{uci_breast_cancer_diagnostic_17}
William Wolberg, Olvi Mangasarian, Nick Street, and W.~Street.
\newblock \href{https://doi.org/10.24432/C5DW2B}{Breast cancer wisconsin
  (diagnostic)}.
\newblock UCI Machine Learning Repository, 1993.

\bibitem[Yeh(2009)]{uci_credit_default_2009}
I-Cheng Yeh.
\newblock \href{https://doi.org/10.24432/C55S3H}{Default of credit card
  clients}.
\newblock UCI Machine Learning Repository, 2009.

\bibitem[Zhou et~al.(2023)Zhou, Balakrishnan, and Lipton]{zhou2023missingness}
Helen Zhou, Sivaraman Balakrishnan, and Zachary~C. Lipton.
\newblock \href{https://proceedings.mlr.press/v206/zhou23b.html}{Domain
  adaptation under missingness shift}.
\newblock In \emph{Proceedings of the 26th International Conference on
  Artificial Intelligence and Statistics}, volume 206 of \emph{Proceedings of
  Machine Learning Research}, pp. 9577--9606, 2023.

\end{thebibliography}
\end{document}